\documentclass[10pt,twocolumn,letterpaper]{article}
\usepackage[T1]{fontenc}

\usepackage[pagenumbers]{cvpr} %

\usepackage{anyfontsize}

\usepackage{microtype}

\usepackage{lipsum}

\newcommand{\emphScore}[1]{{\color{teal}#1}}

\usepackage{xargs}

\newcommand{\aka}{\emph{a.k.a.}\xspace}
\newcommand{\iif}{\emph{iif}\xspace}
\newcommand{\perse}{\emph{per se}\xspace}

\newcommand{\first}{1\textsuperscript{st}\xspace}
\newcommand{\second}{2\textsuperscript{nd}\xspace}
\newcommand{\third}{3\textsuperscript{rd}\xspace}

\usepackage{multicol}
\usepackage{longtable}
\usepackage{rotating}
\usepackage{multirow}
\usepackage{nicefrac}
\usepackage{amsthm}
\usepackage{xargs}[2008/03/08]
\usepackage{pifont}

\usepackage{thmtools}
\newtheorem{theorem}{Theorem}
\newtheorem{corollary}{Corollary}

\newtheorem{definition}{Definition}

\newtheorem{example}{Example}
\newtheorem{lemma}{Lemma}
\newtheorem{proposition}{Proposition}

\newtheorem*{question*}{Question}

\usepackage{xcolor}
\usepackage{wasysym}
\usepackage{stmaryrd} %

\usepackage{ifthen}
\usepackage{comment}
\newboolean{mythings}
\setboolean{mythings}{false} %

\ifthenelse{
    \boolean{mythings}
}{

}{
    
    \excludecomment{mynote}
    \excludecomment{mywarning}
    \excludecomment{myquestion}
    \excludecomment{mytodo}
    \excludecomment{myexample}
    \excludecomment{myidea}

}

\usepackage{soul}

\ExplSyntaxOn
\clist_const:Nn \l_soul_protect_clist { cite , citep , ref , eqref }
\NewDocumentCommand{\robusthl}{m}{
  \tl_set:Nn \l_tmpa_tl { #1 }
  \clist_map_inline:Nn \l_soul_protect_clist {
    \regex_replace_all:nnN { (\c{##1}[^{}]*\{[^{}]*\}) } %
                           { \c{mbox}\{\1\} } \l_tmpa_tl
  }
  \hl\l_tmpa_tl
}
\ExplSyntaxOff

\usepackage{titletoc}

\definecolor{cvprblue}{rgb}{0.21,0.49,0.74}
\usepackage[pagebackref,breaklinks,colorlinks,allcolors=cvprblue]{hyperref}

\def\confName{CVPR}
\def\confYear{2027}

\title{Skill Scores Tailored to Application-Specific Preferences}

\author{
    S\'ebastien Pi\'erard, 
    Adrien Deli\`ege, 
    Ana\"is Halin, 
    Anthony Cioppa, 
    and Marc Van Droogenbroeck\\
Montefiore Institute, University of Li\`ege, Li\`ege, Belgium\\
{\tt\small \{
    S.Pierard,
    Adrien.Deliege,
    Anais.Halin,
    Anthony.Cioppa,
    M.VanDroogenbroeck
\}@uliege.be}
}

\begin{document}

\global\long\def\sampleSpace{\Omega}%
\global\long\def\aSample{\omega}%
\global\long\def\eventSpace{\Sigma}%
\global\long\def\anEvent{E}%
\global\long\def\measurableSpace{(\sampleSpace,\eventSpace)}%
\global\long\def\expectedValueSymbol{\mathbf{E}}%

\global\long\def\aPerformance{P}%
\global\long\def\allPerformances{\mathbb{\aPerformance}_{\measurableSpace}}%
\global\long\def\aSetOfPerformances{\Pi}%
\global\long\def\randVarSatisfaction{S}%
\global\long\def\aScore{X}%
\global\long\def\allScores{\mathbb{\aScore}_{\measurableSpace}}%
\newcommandx\domainOfScore[1][usedefault, addprefix=\global, 1=\aScore]{\mathrm{dom}(#1)}%
\global\long\def\evaluation{\mathrm{eval}}%
\global\long\def\opFilter{\mathrm{filter}_\randVarImportance}%
\global\long\def\opNoSkill{\mathrm{no\text{\textendash{}}skill}}%
\global\long\def\opPriorShift{\mathrm{shift}_{\pi\rightarrow\pi'}}%
\global\long\def\opChangePredictedClass{\mathrm{change}_{\randVarPredictedClass}}%
\global\long\def\opChangeGroundtruthClass{\mathrm{change}_{\randVarGroundtruthClass}}%
\global\long\def\opSwapGroundtruthAndPredictedClasses{\mathrm{swap}_{\randVarGroundtruthClass\leftrightarrow\randVarPredictedClass}}%
\global\long\def\opSwapClasses{\mathrm{swap}_{\classNeg\leftrightarrow\classPos}}%
\global\long\def\allWorstPerformances{\frownie}
\global\long\def\allBestPerformances{\smiley}

\global\long\def\randVarGroundtruthClass{Y}%
\global\long\def\randVarPredictedClass{\hat{Y}}%
\global\long\def\allClasses{\mathbb{C}}%
\global\long\def\aClass{c}%
\global\long\def\classNeg{c_-}%
\global\long\def\classPos{c_+}%
\global\long\def\sampleTN{tn}%
\global\long\def\sampleFP{fp}%
\global\long\def\sampleFN{fn}%
\global\long\def\sampleTP{tp}%
\global\long\def\eventTN{\{\sampleTN\}}%
\global\long\def\eventFP{\{\sampleFP\}}%
\global\long\def\eventFN{\{\sampleFN\}}%
\global\long\def\eventTP{\{\sampleTP\}}%
\global\long\def\scorePTN{PTN}%
\global\long\def\scorePFP{PFP}%
\global\long\def\scorePFN{PFN}%
\global\long\def\scorePTP{PTP}%
\global\long\def\scoreAccuracy{A}%
\global\long\def\scoreExpectedSatisfaction{\aScore_{\randVarSatisfaction}}%
\global\long\def\scoreTNR{TNR}%
\global\long\def\scoreFPR{FPR}%
\global\long\def\scoreTPR{TPR}%
\global\long\def\scoreFNR{FNR}%
\global\long\def\scoreNPV{NPV}%
\global\long\def\scoreFOR{FOR}%
\global\long\def\scorePPV{PPV}%
\global\long\def\scorePrecision{\scorePPV}%
\global\long\def\scoreFDR{FDR}%
\global\long\def\scoreJaccardNeg{J_-}%
\global\long\def\scoreJaccardPos{J_+}%
\global\long\def\scoreCohenKappa{\kappa}%
\global\long\def\scoreScottPi{\pi}%
\global\long\def\scoreFleissKappa{\kappa}%
\global\long\def\scoreBalancedAccuracy{BA}%
\global\long\def\scoreWeightedAccuracy{WA}%
\global\long\def\scoreYoudenJ{J_Y}
\global\long\def\scorePLR{PLR}%
\global\long\def\scoreNLR{NLR}%
\global\long\def\scoreOR{OR}%
\global\long\def\scoreSNPV{SNPV}%
\global\long\def\scoreSPPV{SPPV}%
\global\long\def\scoreACP{ACP}%
\global\long\def\scoreFOne{F_{1}}%
\newcommandx\scoreFBeta[1][usedefault, addprefix=\global, 1=\beta]{F_{#1}}%
\global\long\def\scoreFOne{\scoreFBeta[1]}%
\global\long\def\priorpos{\pi_+}%
\global\long\def\priorneg{\pi_-}%
\global\long\def\scoreBiasIndex{BI}%
\global\long\def\ratepos{\tau_+}%
\global\long\def\rateneg{\tau_-}%
\global\long\def\scoreACP{ACP}%
\global\long\def\scorePFour{P_4}%
\global\long\def\normalizedConfusionMatrix{C}%
\global\long\def\scoreConfusionMatrixDeterminant{|\normalizedConfusionMatrix|}

\global\long\def\allEntities{\mathbb{E}}%
\global\long\def\entitiesToRank{\mathbb{E}}%
\global\long\def\anEntity{\epsilon}%
\global\long\def\randVarImportance{I}%
\global\long\def\randVarCanonicalImportance{\randVarImportance_{a,b}}
\global\long\def\canonicalRankingScore{\rankingScore[\randVarCanonicalImportance]}
\newcommandx\rankingScore[1][usedefault, addprefix=\global, 1=\randVarImportance]{R_{#1}}%
\global\long\def\canonicalRankingScore{\rankingScore[\randVarImportance_{a,b}]}
\global\long\def\scoreVUT{VUT}%
\global\long\def\tileCurvePriors{\gamma_\pi}
\global\long\def\tileCurveRates{\gamma_\tau}
\global\long\def\relWorseOrEquivalent{\lesssim}%
\global\long\def\relBetterOrEquivalent{\gtrsim}%
\global\long\def\relEquivalent{\sim}%
\global\long\def\relBetter{>}%
\global\long\def\relWorse{<}%
\global\long\def\relIncomparable{\not\lesseqqgtr}%
\global\long\def\rank{\mathrm{rank}_\entitiesToRank}%
\global\long\def\ordering{\relWorseOrEquivalent}%
\global\long\def\invertedOrdering{\relBetterOrEquivalent}%

\global\long\def\LScityscapes{\ding{171}}%
\global\long\def\LSade{\ding{170}}%
\global\long\def\LSvoc{\ding{169}}%
\global\long\def\LScoco{\ding{168}}%

\global\long\def\indicatorSymbol{\mathbf{1}}%
\global\long\def\realNumbers{\mathbb{R}}%
\global\long\def\aRelation{\mathcal{R}}%
\global\long\def\achievableByCombinations{\Phi}%
\global\long\def\allConvexCombinations{\mathrm{conv}}%
\newcommand{\indep}{\perp \!\!\! \perp}

\global\long\def\cityscapes{\LScityscapes{}~Cityscapes}
\global\long\def\ade{\LSade{}~ADE20K}
\global\long\def\voc{\LSvoc{}~Pascal VOC 2012}
\global\long\def\coco{\LScoco{}~COCO-Stuff 164k}

\newcommand{\MethodDesigner}{Bernadette}
\newcommand{\Benchmarker}{Leonard}
\newcommand{\AppDeveloper}{Howard}
\newcommand{\TheoreticalAnalyst}{Sheldon}

\newcommand{\tile}{Tile\xspace}
\newcommand{\tiles}{Tiles\xspace}
\newcommand{\valueTile}{Value Tile\xspace}
\newcommand{\valueTiles}{Value Tiles\xspace}
\newcommand{\baselineTile}{Baseline Value Tile\xspace}
\newcommand{\baselineTiles}{Baseline Value Tiles\xspace}
\newcommand{\SOTATile}{State-of-the-Art Value Tile\xspace}
\newcommand{\SOTATiles}{State-of-the-Art Value Tiles\xspace}
\newcommand{\noSkillTile}{No-Skill Tile\xspace}
\newcommand{\noSkillTiles}{No-Skill Tiles\xspace}
\newcommand{\skillTile}{Relative-Skill Tile\xspace}
\newcommand{\skillTiles}{Relative-Skill Tiles\xspace}
\newcommand{\correlationTile}{Correlation Tile\xspace}
\newcommand{\correlationTiles}{Correlation Tiles\xspace}
\newcommand{\rankingTile}{Ranking Tile\xspace}
\newcommand{\rankingTiles}{Ranking Tiles\xspace}
\newcommand{\entityTile}{Entity Tile\xspace}
\newcommand{\entityTiles}{Entity Tiles\xspace}

\global\long\def\aNonSkilledPerformance{\aPerformance_{\indep}}%
\global\long\def\allNonSkilledPerformances{\mathbb{\aPerformance}^{\randVarGroundtruthClass\indep\randVarPredictedClass}_{\measurableSpace}}%

\global\long\def\allPriorFixedPerformances{\mathbb{\aPerformance}^{\priorpos}_{\measurableSpace}}%

\newcommand{\comma}{\,,}
\newcommand{\point}{\,.}

\newcommandx\unconditionalProbabilisticScore[1]{\aScore_{#1}^{U}}%
\global\long\def\formulaPTN{\unconditionalProbabilisticScore{\eventTN}}%
\global\long\def\formulaPFP{\unconditionalProbabilisticScore{\eventFP}}%
\global\long\def\formulaPFN{\unconditionalProbabilisticScore{\eventFN}}%
\global\long\def\formulaPTP{\unconditionalProbabilisticScore{\eventTP}}%
\global\long\def\formulapriorneg{\unconditionalProbabilisticScore{\{\sampleTN,\sampleFP\}}}%
\global\long\def\formulapriorpos{\unconditionalProbabilisticScore{\{\sampleFN,\sampleTP\}}}%
\global\long\def\formularateneg{\unconditionalProbabilisticScore{\{\sampleTN,\sampleFN\}}}%
\global\long\def\formularatepos{\unconditionalProbabilisticScore{\{\sampleFP,\sampleTP\}}}%
\global\long\def\formulaAccuracy{\unconditionalProbabilisticScore{\{\sampleTN,\sampleTP\}}}%

\newcommandx\conditionalProbabilisticScore[2]{\aScore_{#1 \vert #2}^{C}}%
\global\long\def\formulaTNR{\conditionalProbabilisticScore{\{\sampleTN\}}{\{\sampleTN,\sampleFP\}}}%
\global\long\def\formulaTPR{\conditionalProbabilisticScore{\{\sampleTP\}}{\{\sampleFN,\sampleTP\}}}%
\global\long\def\formulaNPV{\conditionalProbabilisticScore{\{\sampleTN\}}{\{\sampleTN,\sampleFN\}}}%
\global\long\def\formulaPPV{\conditionalProbabilisticScore{\{\sampleTP\}}{\{\sampleFP,\sampleTP\}}}%
\global\long\def\formulaJaccardNeg{\conditionalProbabilisticScore{\{\sampleTN\}}{\{\sampleTN,\sampleFP,\sampleFN\}}}%
\global\long\def\formulaJaccardPos{\conditionalProbabilisticScore{\{\sampleTP\}}{\{\sampleFP,\sampleFN,\sampleTP\}}}%

\global\long\def\scoreBennettS{S_B}

\global\long\def\numClasses{|\allClasses|}%
\global\long\def\theGroundtruthClass{y}%
\global\long\def\thePredictedClass{\hat{y}}%

\global\long\def\referenceValue{v}

\global\long\def\pointInSatisfyingSimplex{\mathbf{a}}
\global\long\def\pointInUnsatisfyingSimplex{\mathbf{b}}

\newcommandx\skillScore[1][usedefault, addprefix=\global, 1=\randVarImportance]{Skill_{#1}}%

\global\long\def\allTrivialPerformances{\aSetOfPerformances_{trivial}}%
\global\long\def\allNonInformativePerformances{\aSetOfPerformances_{non-inform.}}%
\global\long\def\allFixedClassPriorsPerfomances{\aSetOfPerformances_{fixed-priors}}%
\global\long\def\allNonInformativeFixedClassPriorsPerfomances{\aSetOfPerformances_{non-inform.}^{fixed-priors}}%

\newcommandx\performanceOfClassifierAlwaysPredictingClass[1][usedefault, addprefix=\global, 1=\aClass]{\aPerformance^{(#1)}}%

\long\def\scoreMatthewsCorrelationCoefficient{MCC}
\long\def\scoreGilbert{GSS}

\global\long\def\opNoSkillCohen{\mathrm{Cohen\text{\textendash{}}no\text{\textendash{}}skill}}%

\newcommandx\priorClass[1][usedefault, addprefix=\global, 1=\aClass]{\pi^{(#1)}}%
\newcommandx\rateClass[1][usedefault, addprefix=\global, 1=\aClass]{\tau^{(#1)}}%

\global\long\def\ourSkillScoreToReplaceCohenAndGilbert{\varkappa}%
\global\long\def\ourSkillScoreToReplaceIoUAndFOne{\varphi}%
\global\long\def\ourSkillScoreToReplaceAccuracy{\alpha}%
\global\long\def\ourSkillScoreToReplaceBalancedAccuracy{\beta}%

\global\long\def\scoreIoU{IoU}%
\global\long\def\scoreIoUPos{\scoreIoU^{+}}%
\global\long\def\scoreIoUNeg{\scoreIoU^{-}}%
\global\long\def\scoreFBetaPos{\scoreFBeta^{+}}%
\global\long\def\scoreFBetaNeg{\scoreFBeta^{-}}%

\global\long\def\scorePrecision{Pr}%
\global\long\def\scoreRecall{Re}%

\global\long\def\scorePrecisionClass{\scorePrecision^{(\aClass)}}%
\global\long\def\scoreRecallClass{\scoreRecall^{(\aClass)}}%
\global\long\def\scoreIoUClass{\scoreIoU^{(\aClass)}}%
\global\long\def\scoreFBetaClass{\scoreFBeta^{(\aClass)}}%

\newcommand{\randVarAgreement}{W}
\newcommand{\randVarDisagreement}{V}
\global\long\def\scoreCohenWeightedKappaAgreement{\kappa^{\textrm{(agr.)}}_\randVarAgreement}%
\global\long\def\scoreCohenWeightedKappaDisagreement{\kappa^{\textrm{(dis.)}}_\randVarDisagreement}%
\newcommand{\xCohen}{x_\kappa(\randVarDisagreement)}
\newcommand{\yCohen}{y_\kappa(\randVarDisagreement)}

\newcommand{\vtn}{\randVarDisagreement(\sampleTN)}
\newcommand{\vfp}{\randVarDisagreement(\sampleFP)}
\newcommand{\vfn}{\randVarDisagreement(\sampleFN)}
\newcommand{\vtp}{\randVarDisagreement(\sampleTP)}

\global\long\def\paramAllA{a}
\global\long\def\paramAllB{b}
\global\long\def\paramPriorsA{a^{(\pi)}}
\global\long\def\paramPriorsB{b^{(\pi)}}

\newcommand{\itn}{\randVarImportance(\sampleTN)}
\newcommand{\ifp}{\randVarImportance(\sampleFP)}
\newcommand{\ifn}{\randVarImportance(\sampleFN)}
\newcommand{\itp}{\randVarImportance(\sampleTP)}

\newcommand{\ptn}{\aPerformance_{\sampleTN}}
\newcommand{\pfp}{\aPerformance_{\sampleFP}}
\newcommand{\pfn}{\aPerformance_{\sampleFN}}
\newcommand{\ptp}{\aPerformance_{\sampleTP}}

\maketitle

\begin{abstract}
The methodology for evaluating algorithms, models, and methods forms the shoulders on which many scientific communities stand, particularly those of computer vision and pattern recognition.
Countless scores (also known as metrics) have been proposed in the literature. Yet, they are often chosen arbitrarily or by imitation, without sufficient knowledge about what conclusions one can safely draw from them. In this work, we focus on scores that enable three often necessary things. (i) To compare performances and determine which is worse than or equivalent to another, and thus to establish rankings. (ii) To have a crystal-clear understanding of the application-specific preferences corresponding to these established rankings. (iii) To interpret the value taken by the score as the skill relative to some given set of performances considered as trivially achievable, \eg, by pure chance or through baseline solutions.
We start by adopting a framework derived from the foundations of performance-based ranking.
Based on it, we conduct a critical analysis of common scores, namely Cohen’s kappa and its weighted variants. For classification, these scores are often presented as skill scores obtained by applying a linear correction to the accuracy to subtract the component attributable to chance. We demonstrate that this view is incorrect and also that the weighted kappas have many drawbacks.
Next, we propose a new and generic approach for applying a nonlinear correction to ranking scores (recently introduced families of scores that can be defined for any task and that are known to lead to meaningful rankings), to obtain skill scores tailored to application-specific preferences. Our approach is generic in the sense that it can be applied to any task. 
In the specific case of two-class classification, our skill scores form a two-dimensional continuum that can be mapped on the tile, a graphical tool used in recent computer vision challenges for the analysis of the submitted results.
\end{abstract}

\section{Introduction}
\label{sec:intro}

In computer vision, it is common practice to report score (\aka metric, indicator, \ldots) values for the developed methods. However, these values are often difficult to interpret: a value of $0.99$ for a score ranging from $0$ to $1$ does not mean anything on its own. Without additional information, it is impossible to tell whether the result is disappointing, good, or excellent. To address this issue, one has first to understand that there are at least three reasons for it.

The first reason is from the point of view of rankings. Scores are often chosen arbitrarily without taking care of checking that their mathematical properties make them suitable to establish meaningful rankings. In particular, it is extremely rare to justify why a method can be considered better than another when the value for the first is greater than the value for the second. Significant progress in this regard was made with the introduction of foundations for the performance-based ranking theory at CVPR 2025~\cite{Pierard2025Foundations}.

The second reason is from the applications' perspective. Most methods are developed and evaluated independently of any specific intended application. However, a given method may end up being used in various applications with different preferences. For example, the different types of errors are more or less important depending on the application~\cite{Zakharova2026Event-arxiv}. But it is rare to have a crystal-clear understanding of the score behavior and to be sure that it is aligned with the applicative preferences.

And the third reason is from the point of view of the values \perse. Even if the lowest and highest values are achieved respectively by the worst and best methods, most scores do not reflect the level of skill. This problem triggered any number of articles %
outside computer vision. In particular, the fact that the accuracy is misleading (it is possible to obtain a high value by pure chance) in classification has been the subject of much discussion ever since Sergeant Finley chose, in the late XIX\textsuperscript{th} century, to summarize the accuracy of $2 \times 2$ confusion matrices %
\cite{Finley1884Tornado}, known as the \emph{Finley affair}~\cite{Murphy1996TheFinley}. Similar issues exist with scores common in computer vision. For example, the F-score $\scoreFOne$ (which is often chosen as the objective in detection challenges) can also be misleading: it is possible to obtain high values by predicting everything as positive. If someone looks only at $\scoreFOne$ values, he or she may be misled into believing that a method is good when it is actually no better than making decisions at random. Worse still, when all participants have methods that are highly uninformative (very close to the raising diagonal in the ROC space), $\scoreFOne$ can give the illusion of very pronounced differences between the methods, assigning a low value to methods that predict few positives and a high value to those that predict many. This has been, for instance, observed for the \emph{Illegal Waste Dumping Detection (IWDD)} contest at WACV 2026~\cite{Bouwmans2026Illegal}.

Although most research on skill scores has focused on classification, our goal in this paper is to propose a generic approach to address the following question.
\begin{question*}
    For a given task (such as a classification) and some well-defined application-specific preferences, how can we define a score that allows us to rank methods and to quantify their skill \wrt these preferences?
\end{question*}

Two different paths have been taken in the literature. On the one hand, some authors have attempted to develop ``skill scores'' from scratch~\cite{Peirce1884TheNumerical,Hanssen1965Relationship,Youden1950Index,Yule1900OnTheAssociation,Stephenson2000UseOf,Clayton1934Rating}, but without verifying that they can be used for ranking and without linking them in any way to application preferences. For example, it was shown in~\cite{Pierard2025Foundations} that \emph{Matthews Correlation Coefficient} ($\scoreMatthewsCorrelationCoefficient$)~\cite{Matthews1975Comparison} does not possess the properties required to induce meaningful rankings. On the other hand, other authors have preferred to attempt to correct scores with well-defined application-specific preferences (importances) to obtain skill scores~\cite{Gilbert1884Finley,Heidke1926Berechnung,Bennett1954Communications,Scott1955Reliability,Fleiss1971Measuring,Cohen1960ACoefficient,Cohen1968Weighted,Hyvarinen2014AProbabilistic,Appleman1960AFallacy}. Unfortunately, it was often done in a very clumsy way.

As a first example, \citet{Gilbert1884Finley} was a pioneer for the second path. Following a discussion on the importances to consider, he defined two scores (now known as the \emph{Intersection over Union} $\scoreIoUPos$ and its inverse $\scoreIoUNeg$, or as Jaccard index $\scoreJaccardPos$ and its inverse $\scoreJaccardNeg$) that he attempted to correct for chance. By correcting only the amounts of true negatives and true positives, without correcting at all the amounts of false positives and false negatives, the two corrected scores became equal. While this was certainly viewed as beneficial at that time, it should serve as a warning: since the two original scores induce different rankings, it is clear that the proposed correction breaks the rankings. The resulting skill score no longer corresponds to the application-specific preferences associated with the initial scores.

As a second example, $76$ years later, \citet{Cohen1960ACoefficient} proposed a chance-correction for the accuracy $\scoreAccuracy$ that is also known to break the rankings \cite{Appleman1960AFallacy}. The resulting skill score, known as Cohen's kappa, $\scoreCohenKappa$, is nothing else than some monotonic, increasing transformation of Gilbert's skill score. Although \citet{Appleman1960AFallacy} clearly explained the problem with kappa in the year it was introduced, the scientific community largely ignored the warning and began to use kappa extensively.

The virtually nonexistent literature on skill scores outside of classification tasks and the issues with some past works on skill scores do not mean the situation is hopeless. %
Our main contributions are fivefold.

First, we show that the probabilistic framework and the theoretical foundations introduced by \citet{Pierard2025Foundations} are not limited to the design of meaningful rankings but can also serve to obtain meaningful values. 

Second, in \cref{sec:Cohen-kappa}, we use this framework to conduct a detailed analysis of the mechanism proposed by Cohen, which led to the kappa \cite{Cohen1960ACoefficient} and weighted kappa \cite{Cohen1968Weighted} scores, widely used these days. We clearly demonstrate that that mechanism is problematic and that proper solutions are needed.

Third, in \cref{sec:our-skill-scores}, we propose a generic mechanism for designing, for any task and any application-specific preferences, a score that yields meaningful rankings and whose values can be interpreted as the degree of skill (on $[-1,1]$) regarding any arbitrarily chosen set of performances considered trivially achievable, from baseline methods to performances achievable by pure chance. To validate our generic mechanism, we study its particularization to tasks where one distinguishes only between completely unsatisfactory and fully satisfactory results, then to multi-class classifications, and finally to two-class classifications. This last particularization allows us to validate our mechanism by comparing it to the literature.

Fourth, as particular cases of our skill scores, we introduce $\ourSkillScoreToReplaceAccuracy$ to use in place of the accuracy $\scoreAccuracy$ (see \cref{def:ourSkillScoreToReplaceAccuracy}), $\ourSkillScoreToReplaceBalancedAccuracy$ to use in place of the balanced accuracy $\scoreBalancedAccuracy$ (see \cref{def:ourSkillScoreToReplaceBalancedAccuracy}), 
$\ourSkillScoreToReplaceCohenAndGilbert$ to use in place of\footnote{
    We chose the symbol $\varkappa$ as it is a variant of $\kappa$ for the Greek letter kappa.
} $\scoreCohenKappa$ (see \cref{def:ourSkillScoreToReplaceCohenAndGilbert}), and $\ourSkillScoreToReplaceIoUAndFOne$ to use in place of $\scoreIoU$ and $\scoreFOne$ (see \cref{def:ourSkillScoreToReplaceIoUAndFOne}). With $\ourSkillScoreToReplaceAccuracy$, $\ourSkillScoreToReplaceBalancedAccuracy$, and $\ourSkillScoreToReplaceIoUAndFOne$, we propose nonlinear corrections for chance that do not affect the rankings. With $\ourSkillScoreToReplaceCohenAndGilbert$, we go a step further by defining a skill score that yields the same ranking as the two-class $\scoreCohenKappa$ and that, regardless of the number of classes, always results in a meaningful ranking, unlike $\scoreCohenKappa$.

Finally, we develop a graphical tool for two-class classification that is complementary to traditional tools~\cite{Prati2011Survey} and that allows to visualize how a method's skill varies depending on the application-specific preferences. We call it the ``skill tile'' as it is an adaptation of the ``tile'' \cite{Pierard2024TheTile-arxiv,Halin2024AHitchhikers-arxiv,Pierard2025Sorbetto-zenodo} in which we replace the ranking score values by our skill score values.

\section{Related Work}
\label{sec:related-work}

The term \emph{skill score} has been used for over $70$ years. But, to the best of our knowledge, no mathematically rigorous definition of this term has been proposed yet. We nevertheless assume that all skill scores should be equal to $1$ for the perfect (fully skilled) methods and that a purely random or trivial method (not skilled) should be associated with a skill of at most $0$. Over the years, several scores have been renamed to emphasize that they are considered as skill scores. We distinguish between those that were designed from scratch and those obtained by correcting an initial score.

Among those designed from scratch, there is the \emphScore{odds ratio skill score}, equal to \emphScore{Yule's Q} \cite{Yule1900OnTheAssociation} and to \emphScore{Stephenson skill score}~\cite{Stephenson2000UseOf}. There is also \emphScore{Clayton skill score}~\cite{Clayton1934Rating}, which is twice the macro-precision minus one, and \emphScore{Peirce skill score}~\cite{Peirce1884TheNumerical} which is twice the macro-recall minus one, \aka{} the \emphScore{Kuipers skill score}, \emphScore{Hanssen–Kuipers discriminant}~\cite{Hanssen1965Relationship}, \emphScore{true skill statistic}, and \emphScore{Youden's index J}~\cite{Youden1950Index}.

The skill scores obtained with corrections are of greater interest for us. Three elements must be discussed: the type of correction, the initial score, and what is trivially achievable. We denote by $\referenceValue$ be the reference value assumed to be achievable with no skill.

For a positive score $\aScore$ that should be minimized (like a mean absolute error or a mean squared error), it is common to define a skill score as $1-\nicefrac{\aScore}{\referenceValue}$. This leads, for example, to the \emphScore{mean squared error skill score}~\cite{Murphy1988Skill} in regression and to the \emphScore{Brier skill score}~\cite{Wilks2010Sampling} for probabilistic predictions.

For a score $\aScore \le 1$ to maximize, it is common to derive a skill score as proposed by \citet{Heidke1926Berechnung}:
\begin{equation}
    Skill_\text{Heidke} = \frac{
        \aScore - \referenceValue
    }{
        1 - \referenceValue
    }
    \point
    \label{eq:chance-correction-Heidke}
\end{equation}
This two-point correction ($\aScore=1 \mapsto Skill_\text{Heidke}=1$ and $\aScore=\referenceValue \mapsto Skill_\text{Heidke}=0$) is linear only when $\referenceValue$ is constant, or in other words, when it is not adapted to the performance feeding the score. In classification, \citet{Vernon1953ANew} proposed to use Heidke's principle when the classes are on an ordinal scale (for the definition of different types of scales, see \cite{Stevens1946OnTheTheory} and \cite{Velleman1993Nominal}). For a nominal scale, several corrections to the accuracy have also been proposed following this principle. When the only knowledge is the number of classes, one can consider the trivial classifier drawing the predicted class at random with equal probabilities, leading to \emphScore{Bennett's S} \cite{Bennett1954Communications}. When the class priors are known, one can consider the trivial classifier drawing the predicted class at random with probabilities corresponding to the priors. This was the idea of \citet{Scott1955Reliability} extended later by \citet{Fleiss1971Measuring}. Moreover, when the prediction rates are also known, one can consider the trivial classifier drawing the predicted class at random with probabilities corresponding to these rates. This was done by Cohen and led to \emphScore{kappa} $\scoreCohenKappa$~\cite{Cohen1960ACoefficient} and \emphScore{weighted kappa}~\cite{Cohen1968Weighted,Vanbelle2016ANew}. Nowadays, Cohen's kappa is unfortunately also known as \emphScore{Heidke skill score}, even though kappa is merely a special case of it. Kappa was criticized by \citet{Appleman1960AFallacy} and its multi-class generalization is questioned by the existence of various alternatives \cite{Powers2020Evaluation-arxiv,Hyvarinen2014AProbabilistic}.

Furthermore, these are not the only types of corrections that are imaginable. \citet{Gilbert1884Finley} proposed a chance-correction for the IoU and its inverse. The IoU became a standard for the pixel-based evaluation of segmentation since the introduction of the PASCAL %
VOC challenge 2008~\cite{Everingham2010PascalVOC}, while being a synonym of Jaccard Index~\cite{Jaccard1908Nouvelles}. Gilbert subtracted the products of the class priors and prediction rates from the probabilities of true negatives and of true positives, leaving the probabilities of false positives and false negatives uncorrected. The result of these corrections  is known as \emphScore{Gilbert skill score} ($\scoreGilbert$), that is a monotonic increasing transformation of Cohen's kappa ($\scoreGilbert = \frac{\scoreCohenKappa }{ 2 - \scoreCohenKappa}$).

\section{Framework}
\label{sec:framework}

We adopt the %
mathematical framework of the performance-based ranking \cite{Pierard2025Foundations}, based on the probability and order theories. We keep the same vocabulary and notations, provide a reminder of the principal notions, and explain how we particularize it to different cases.

\subsection{In General, for Any Task}

To be rigorous, the use of the probability theory requires a measurable space $\measurableSpace$. We consider a finite sample space (\aka universe) $\sampleSpace$ and we choose the most expressive event space (a $\sigma$-algebra on $\sampleSpace$) for it, that is $\eventSpace=2^\sampleSpace$. We consider that the samples $\aSample\in\sampleSpace$ are the possible results (outcomes) for some random test (experiment) performed to evaluate a method. When the task is well defined, it is possible to specify a degree of satisfaction for each result. %
In other words, a task is modeled by a random variable called \emph{satisfaction} and denoted by $\randVarSatisfaction$. Following \cite{Pierard2025Foundations}, performances are probability measures on $\sampleSpace$, and scores are real functions defined on the set $\allPerformances$ of all possible performances or some subset of it. The ranking scores are given by
\begin{equation}
    \rankingScore(\aPerformance) = \frac{
        \expectedValueSymbol_\aPerformance[\randVarSatisfaction \randVarImportance]
    }{
        \expectedValueSymbol_\aPerformance[\randVarImportance]
    }
    = \frac{
        \sum_{\aSample\in\sampleSpace} \aPerformance(\{\aSample\}) \, \randVarSatisfaction(\aSample) \, \randVarImportance(\aSample)
    }{
        \sum_{\aSample\in\sampleSpace} \aPerformance(\{\aSample\}) \, \randVarImportance(\aSample)
    }
    \comma
\end{equation}
where 
$\expectedValueSymbol_\aPerformance[\cdot]$ denotes the expected value of random variables for the performance $\aPerformance$ 
and $\randVarImportance$ is a positive random variable called \emph{importance} that can be used to specify some application-specific preferences. For any given evaluation (measurable space) and any task (satisfaction), \citet{Pierard2025Foundations} showed that these scores (as well as all their strictly increasing transformations) lead to meaningful rankings (a reminder of the explanation is provided in suppl. mat.). But unfortunately, they are not chance-corrected.

\begin{definition}
    \label{def:worst-best-performances}
    A performance $\aPerformance$ belongs to the worst performances \iif $\aPerformance(\randVarSatisfaction=s_{min})=1$ with $s_{min}=\min_{\aSample\in\sampleSpace}\randVarSatisfaction(\aSample)$ (it implies that $\rankingScore(\aPerformance)=s_{min}\,\forall\randVarImportance$). Similarly, $\aPerformance$ belongs to the best performances \iif $\aPerformance(\randVarSatisfaction=s_{max})=1$ with $s_{max}=\max_{\aSample\in\sampleSpace}\randVarSatisfaction(\aSample)$ (it implies that $\rankingScore(\aPerformance)=s_{max}\,\forall\randVarImportance$).
\end{definition}

\begin{table*}
    \centering
    \small
    \begin{tabular}{l|l|l}
        Score
        & Application-Specific Preferences
        & Classical Formula \\
        \hline
        Precision of class $\aClass$, $\scorePrecisionClass$ %
        & $\randVarImportance = \indicatorSymbol_{\randVarPredictedClass = \aClass}$ %
        & $\scorePrecisionClass = \aPerformance(\randVarSatisfaction = 1|\randVarPredictedClass = \aClass)$ \\ %
        Recall of class $\aClass$, $\scoreRecallClass$ %
        & $\randVarImportance = \indicatorSymbol_{\randVarGroundtruthClass = \aClass}$ %
        & $\scoreRecallClass = \aPerformance(\randVarSatisfaction = 1|\randVarGroundtruthClass = \aClass)$ \\ %
        Intersection-over-Union of class $\aClass$, $\scoreIoUClass$%
        & $\randVarImportance = \max( \indicatorSymbol_{\randVarGroundtruthClass = \aClass}, \indicatorSymbol_{\randVarPredictedClass = \aClass})$ %
        & $\scoreIoUClass(\aPerformance) = \aPerformance(\randVarSatisfaction = 1|\randVarGroundtruthClass = \aClass\vee\randVarPredictedClass = c)$ \\ %
        F-score of class $\aClass$, $\scoreFBetaClass$ %
        & $\randVarImportance = \frac{1}{1+\beta^2} \indicatorSymbol_{\randVarPredictedClass = \aClass} + \frac{\beta^2}{1+\beta^2} \indicatorSymbol_{\randVarGroundtruthClass = \aClass}$ %
        & $\frac{1}{\scoreFBetaClass(\aPerformance)} = \frac{1}{1+\beta^2} \frac{1}{\scorePrecisionClass(\aPerformance)} + \frac{\beta^2}{1+\beta^2} \frac{1}{\scoreRecallClass(\aPerformance)}$ \\ %
        Accuracy, $\scoreAccuracy$ %
        & $\randVarImportance = 1$ %
        & $\scoreAccuracy(\aPerformance) = \aPerformance(\randVarSatisfaction = 1) = \expectedValueSymbol_\aPerformance[\randVarSatisfaction]$ \\ %
        Balanced accuracy, $\scoreBalancedAccuracy$ %
        & $\randVarImportance = \frac{1}{\priorClass[\randVarGroundtruthClass]}$ %
        & $\scoreBalancedAccuracy(\aPerformance) = \frac{1}{\numClasses}\sum_{\aClass\in\allClasses}\scoreRecallClass(\aPerformance)$\\ %
        \textbf{Our new alternatives} to $\scoreCohenKappa$ (see \cref{thm:our-kappa-like-ranking-scores}) %
        & $\randVarImportance = k_0 \, \indicatorSymbol_{\randVarGroundtruthClass\ne\randVarPredictedClass} + k_1 \, \frac{1-\priorClass[\randVarGroundtruthClass]}{\priorClass[\randVarGroundtruthClass]} \, \indicatorSymbol_{\randVarGroundtruthClass=\randVarPredictedClass}$%
        & --- \\ %
    \end{tabular}
    \caption{Examples of ranking scores for multiclass crisp classification when the satisfaction is binary (nominal classes).}
    \label{tab:ranking-scores-multiclass}
\end{table*}

\subsection{For Tasks Modeled by a Binary Satisfaction}

Let us now particularize the framework to the very common case in which the satisfaction is binary. This occurs, \eg, when the result of the evaluation experiment is either incorrect ($\randVarSatisfaction=0$) or correct ($\randVarSatisfaction=1$). The performance ordering induced by a ranking score is then insensitive to the uniform scaling of the importance given to the unsatisfying ($\randVarSatisfaction^{-1}(0)$) or to the satisfying ($\randVarSatisfaction^{-1}(1)$) samples \cite{Pierard2025Foundations}. In other words, the ordering depends only on the relative importance given to the satisfying outcomes (a point $\pointInSatisfyingSimplex(\randVarImportance)$ in the $\Delta^{|\randVarSatisfaction^{-1}(1)|-1}$ simplex) and on the relative importance given to the unsatisfying outcomes (a point $\pointInUnsatisfyingSimplex(\randVarImportance)$ in the $\Delta^{|\randVarSatisfaction^{-1}(0)|-1}$ simplex).

\subsection{For Multi-Class Crisp Classification}

In classification, the focus in on the agreement between the ground-truth and predicted classes. We introduce the set $\allClasses$ of classes, the sample space $\sampleSpace=\allClasses^2$, as well as the ground-truth and predicted classes given respectively by the random variables $\randVarGroundtruthClass:\sampleSpace\rightarrow\allClasses$ and $\randVarPredictedClass:\sampleSpace\rightarrow\allClasses$ such that $\aSample=(\randVarGroundtruthClass(\aSample),\randVarPredictedClass(\aSample)) \, \forall\aSample\in\sampleSpace$. The class priors are $\priorClass=\aPerformance(\randVarGroundtruthClass=\aClass)$ and the prediction rates are $\rateClass=\aPerformance(\randVarPredictedClass=\aClass)$. We assume that all class priors are strictly positive. In classification, some performances are achievable by pure chance. We call them \emph{non-informative}.
\begin{definition}
    \label{def:non-informative}
    A performance $\aPerformance$ is \emph{non-informative} %
    \iif the mutual information~\cite{Shannon1948AMathematical} between $\randVarGroundtruthClass$ and $\randVarPredictedClass$ is zero or, in other words, \iif $\randVarGroundtruthClass$ and $\randVarPredictedClass$ are independent: $\randVarGroundtruthClass\indep_\aPerformance\randVarPredictedClass$, or even $\aPerformance(\randVarGroundtruthClass=\theGroundtruthClass,\randVarPredictedClass=\thePredictedClass)=\priorClass[\theGroundtruthClass]\rateClass[\thePredictedClass]\,\forall\theGroundtruthClass\in\allClasses,\forall\thePredictedClass\in\allClasses$.
\end{definition}

For given priors, some ranking scores put all non-informative performances on an equal footing. Their set is $\allNonInformativeFixedClassPriorsPerfomances = \allNonInformativePerformances \cap \allFixedClassPriorsPerfomances$ with $\allNonInformativePerformances = \{ \aPerformance : \randVarGroundtruthClass\indep_\aPerformance\randVarPredictedClass \}$ and $\allFixedClassPriorsPerfomances = \{ \aPerformance : \aPerformance(\randVarGroundtruthClass=\aClass)=\priorClass\,\forall\aClass\in\allClasses \}$. 
Denoting the convex combination by $\allConvexCombinations$ and the performance of the classifier predicting always the class $\aClass$ by $\performanceOfClassifierAlwaysPredictingClass$,
\begin{equation}
    \allNonInformativeFixedClassPriorsPerfomances = \allConvexCombinations \left( \left\{ \performanceOfClassifierAlwaysPredictingClass \vert \aClass\in\allClasses \right\} \right)
    \point
\end{equation}
Thanks to the properties \cite{Pierard2025Foundations} of ranking scores, the largest value of $\rankingScore$ achievable by a performance in $\allNonInformativeFixedClassPriorsPerfomances$ is equal to the largest value for the performances $\performanceOfClassifierAlwaysPredictingClass$. Instead of an infinite set, we can thus consider a finite set.

There are several types of classifications, depending on how one can compare two classes. In the common case of nominal classes, it is only possible to tell if two classes are equal or not~\cite{Stevens1946OnTheTheory}, meaning that there is, \eg, no order, distance, or hierarchy between them. With nominal classes, the classifications become particular cases of tasks with a binary satisfaction: $\randVarSatisfaction=\indicatorSymbol_{\randVarGroundtruthClass=\randVarPredictedClass}$. %
Examples of ranking scores for multi-class crisp classification are provided in \cref{tab:ranking-scores-multiclass}.

\begin{theorem}
    \label{thm:gamma-pi}
    With a binary satisfaction, a ranking score $\rankingScore$ puts all non-informative performances corresponding to some given class priors $\pi$ on an equal footing \iif
    \begin{equation}
        \sum_{\theGroundtruthClass \in \allClasses}
        \left|\begin{array}{cc}
            \randVarImportance((\theGroundtruthClass,\aClass_j)) \, \priorClass[\theGroundtruthClass]
            & \randVarImportance((\theGroundtruthClass,\aClass_i)) \, \priorClass[\theGroundtruthClass] \\
            \randVarImportance((\aClass_j,\aClass_j)) \, \priorClass[\aClass_j]
            & \randVarImportance((\aClass_i,\aClass_i)) \, \priorClass[\aClass_i] \\
        \end{array}\right|
        = 0
        \, \forall \aClass_i, \aClass_j \in \allClasses
        \point
        \label{eq:gamma-pi}
    \end{equation}
\end{theorem}

It follows that the practitioner can arbitrarily define the $\numClasses^2$ importance values corresponding to its target application, and has also the possibility to determine the values to use when some global properties are wanted.
\begin{theorem}
    \label{thm:our-kappa-like-ranking-scores}
    With a binary satisfaction, the ranking scores $\rankingScore$ for which the same importance is given to all erroneous outcomes and that put all non-informative performances corresponding to some given class priors on an equal footing are those such that 
    $\randVarImportance((\aClass_i,\aClass_j))=k_0 \, \forall \aClass_i \ne \aClass_j$ and $\randVarImportance((\aClass,\aClass))=k_1 \, \frac{1 - \priorClass}{\priorClass} \, \forall \aClass\in\allClasses$ , for some positive constants $k_0$ and $k_1$. They induce the same performance ordering. %
\end{theorem}

\begin{figure*}
    \centering
    \small
    \hfill
    \begin{minipage}[b][1\totalheight][c]{0.43\linewidth}%
        \includegraphics[width=\linewidth]{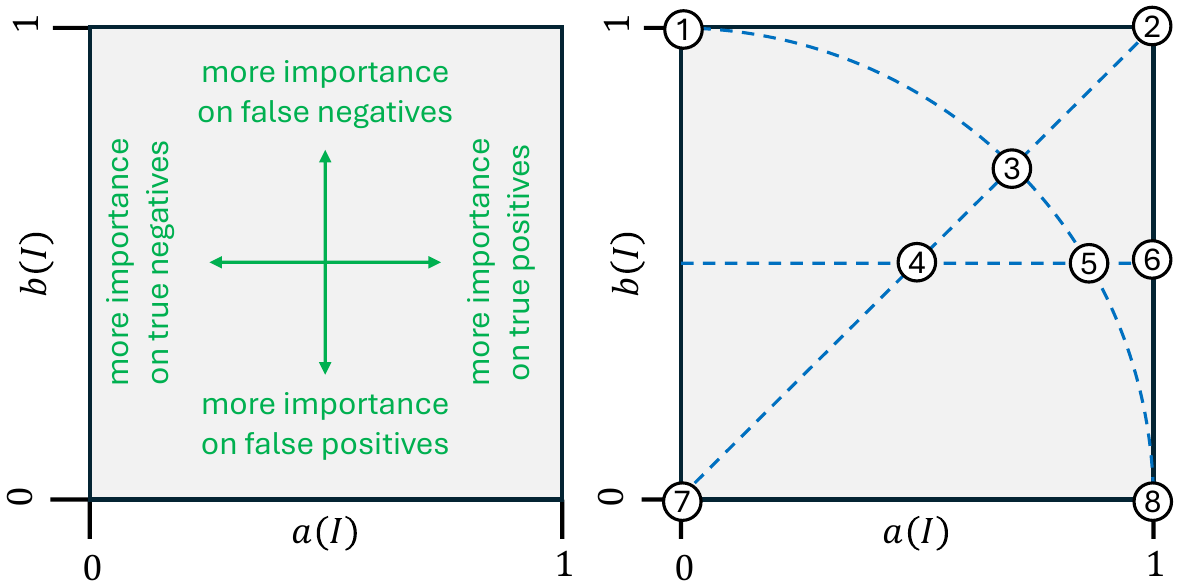}
    \end{minipage}
    \hfill
    \begin{minipage}[b][1\totalheight][c]{0.55\linewidth}%
        \begin{flushright}
        \begin{tabular}{ccccc}
             & $\paramAllA(\randVarImportance)$ & $\paramAllB(\randVarImportance)$ & ranking scores ($\rankingScore$) & skill score ($\skillScore$) \tabularnewline
            \cline{2-5}
            \textcircled{1} & $0$ & $1$ & $\scoreNPV$, $\scoreSNPV$ & $2\,\scoreSNPV-1$ \tabularnewline
            \textcircled{2} & $1$ & $1$ & $\scoreTPR$ & $-1$ \tabularnewline
            \textcircled{3} & $\priorneg$ & $\priorneg$ & $\scoreBalancedAccuracy$ & $\ourSkillScoreToReplaceBalancedAccuracy$ (see \cref{def:ourSkillScoreToReplaceBalancedAccuracy}) \tabularnewline
            \textcircled{4} & $\frac12$ & $\frac12$ & $\scoreAccuracy$ & $\ourSkillScoreToReplaceAccuracy$ (see \cref{def:ourSkillScoreToReplaceAccuracy}) \tabularnewline
            \textcircled{5} & $\frac{\priorneg^2}{\priorneg^2+\priorpos^2}$ & $\frac12$ & $(\priorneg^{2}+\priorpos^{2})\scoreCohenKappa+2\priorneg\priorpos$ & $\ourSkillScoreToReplaceCohenAndGilbert$ (see \cref{def:ourSkillScoreToReplaceCohenAndGilbert}) \tabularnewline
            \textcircled{6} & $1$ & $\frac12$ & $\scoreFOne$, $\scoreIoU$ & $\ourSkillScoreToReplaceIoUAndFOne$ (see \cref{def:ourSkillScoreToReplaceIoUAndFOne}) \tabularnewline
            \textcircled{7} & $0$ & $0$ & $\scoreTNR$ & $-1$ \tabularnewline
            \textcircled{8} & $0$ & $1$ & $\scorePPV$, $\scoreSPPV$ & $2\,\scoreSPPV-1$ \tabularnewline
        \end{tabular}%
        \par\end{flushright}%
    \end{minipage}
    \hfill
    
    \caption{
        In the particular case of two-class classification, the performance orderings induced by the ranking scores form a bi-dimensional manifold that can can be mapped onto the unit square called \emph{the Tile}~\cite{Pierard2024TheTile-arxiv,Pierard2025Multidomain-arxiv,Pierard2025Sorbetto-zenodo,Halin2024AHitchhikers-arxiv,Pierard2025AMethodology,Bouwmans2026Illegal,Zakharova2026Event-arxiv} with the parameterization $(\paramAllA(\randVarImportance),\paramAllB(\randVarImportance))$ given in \cref{eq:default-parameterization}. All the performance orderings along the curve (\cref{coro:gamma-pi}) passing through the orderings \textcircled{1}-\textcircled{3}-\textcircled{5}-\textcircled{8} put all non-informative (\cref{def:non-informative}) performances corresponding to some given class priors ($\priorpos\simeq0.3$ on this drawing) on an equal footing. In each point, there is an infinity of ranking scores but only one skill score (see \cref{thm:unique-skill-score}).
        \label{fig:the-Tile}
    }
    
\end{figure*}

\subsection{For Two-Class Crisp Classification}

With two classes, one class is called \emph{negative} ($\classNeg$) and the other \emph{positive} ($\classPos$). The set of classes is thus $\allClasses=\{\classNeg,\classPos\}$, and the universe is $\sampleSpace=\{\sampleTN,\sampleFP,\sampleFN,\sampleTP\}$, with $\sampleTN=(\classNeg,\classNeg)$, $\sampleFP=(\classNeg,\classPos)$, $\sampleFN=(\classPos,\classNeg)$, and $\sampleTP=(\classPos,\classPos)$ generally referred to as \emph{true negative}, \emph{false positive}, \emph{false negative}, and \emph{true positive}, respectively. The class priors corresponding to a performance $\aPerformance$ are $\priorneg=\aPerformance(\{\sampleTN,\sampleFP\})$ and $\priorpos=\aPerformance(\{\sampleFN,\sampleTP\})$. For the sake of conciseness, the elementary probabilities will be written as $\aPerformance_\aSample$ in place of $\aPerformance(\{\aSample\})$, $\forall\aSample\in\sampleSpace$. The ranking scores become
\begin{equation}
    \rankingScore(\aPerformance) = \frac{
        \ptn \itn + \ptp \itp
    }{
        \ptn \itn + \pfp \ifp + \pfn \ifn + \ptp \itp
    }
    \point
\end{equation}

Note that two ranking scores $(\rankingScore[\randVarImportance_1],\rankingScore[\randVarImportance_2])$ induce the same ordering when $\paramAllA(\randVarImportance_1)=\paramAllA(\randVarImportance_2)$ and $\paramAllB(\randVarImportance_1)=\paramAllB(\randVarImportance_2)$ with 
\begin{align}
    \label{eq:default-parameterization}
    \paramAllA(\randVarImportance) & = \frac{\itp}{\itn+\itp} \comma
    & \paramAllB(\randVarImportance) & = \frac{\ifn}{\ifp+\ifn} \point
\end{align}
This allows one to map the performance orderings induced by the ranking scores on the unit square $(\paramAllA,\paramAllB)\in[0,1]^2$. This is a cornerstone for the design of graphical tools to display ranking-related quantities, such as \emph{the tile}\footnote{For more information on it, see \cite{Pierard2024TheTile-arxiv,Pierard2025Multidomain-arxiv} for the theory, \cite{Pierard2025Sorbetto-zenodo} for an open-source implementation, and \cite{Halin2024AHitchhikers-arxiv,Pierard2025AMethodology,Bouwmans2026Illegal,Zakharova2026Event-arxiv} for some uses of it.} (see \cref{fig:the-Tile}).

\begin{corollary}[Particularization of \cref{thm:gamma-pi}.]
    \label{coro:gamma-pi}
    \label{eq:curve-gamma-pi-a-b}
    A ranking score $\rankingScore$ puts all non-informative performances corresponding to some given class priors $(\priorneg,\priorpos)$ on an equal footing \iif 
    $\priorpos^2 \itp \ifn = \priorneg^2 \itn \ifp$, which can also be written as $\priorpos^2 \paramAllA(\randVarImportance) \paramAllB(\randVarImportance) = \priorneg^2 [1-\paramAllA(\randVarImportance)] [1-\paramAllB(\randVarImportance)]$ \cite{Pierard2024TheTile-arxiv}.
\end{corollary}

\begin{corollary}[Particularization of \cref{thm:our-kappa-like-ranking-scores}.]
    \label{coro:kappa-two-classes}
    The ranking scores $\rankingScore$ for which $\randVarImportance(\sampleFP)=\randVarImportance(\sampleFN)$ and that put all non-informative performances corresponding to some given class priors on an equal footing are those such that $(\paramAllA(\randVarImportance),\paramAllB(\randVarImportance))=(\frac{\priorneg^2}{\priorneg^2+\priorpos^2},\frac12)$ \cite{Pierard2024TheTile-arxiv}.
\end{corollary}

\section{A Critical Analysis of Cohen's kappa}
\label{sec:Cohen-kappa}

We use the framework described above to revisit, in classification, the (previously hypothesized) chance-correction mechanism that Cohen applied to the accuracy.

In a first paper, \citet{Cohen1960ACoefficient} gave a coefficient of agreement for nominal scales %
which became wildly used in the scientific literature and was often misinterpreted  as a correction of the accuracy $\scoreAccuracy$ for chance and as a skill score. It is 
$%
    \scoreCohenKappa = \frac{
        \scoreAccuracy - \referenceValue
    }{
        1 - \referenceValue
    }
    \textrm{ with }
    \referenceValue = \scoreAccuracy\circ\opNoSkillCohen
    \comma
$%
where $\circ$ is the function composition operator and $\opNoSkillCohen$ is the operation that transforms a performance $\aPerformance$ into the non-informative performance $\aPerformance'$ such that $\aPerformance'(\randVarGroundtruthClass,\randVarPredictedClass)=\aPerformance(\randVarGroundtruthClass)\aPerformance(\randVarPredictedClass)$. It is worth underlying that 
$\scoreCohenKappa$ is \emph{not} a linear transformation of $\scoreAccuracy$ as $\referenceValue$ is not a constant but a score. In fact, it is not even a monotonic transformation, even when the priors are fixed.

\begin{theorem}
    \label{thm:twoclass-Cohen-kappa-suitable}
    When $\numClasses=2$ and the priors are fixed, $\scoreCohenKappa$ %
    induces the same performance ordering as the ranking scores $\rankingScore$ for which $\randVarImportance(\sampleFP)=\randVarImportance(\sampleFN)$ and that put the non-informative performances on an equal footing (see \cref{coro:kappa-two-classes}). Thus, unless $\priorneg=\priorpos$, the performance orderings induced by $\scoreAccuracy$ and $\scoreCohenKappa$ differ: the preferences are broken.%
\end{theorem}

\begin{theorem}
    \label{thm:multiclass-Cohen-kappa-unsuitable}
    When $\numClasses>2$, the ordering induced by $\scoreCohenKappa$ does not satisfy the axioms of \cite{Pierard2025Foundations}, even with fixed priors.
\end{theorem}

If one looks for a multi-class generalization of the two-class kappa, then it is worth considering \cref{thm:our-kappa-like-ranking-scores}.

Now, let us study the possibility of applying Cohen's principle to other ranking scores than $\scoreAccuracy$. We define
\begin{equation}
    \scoreCohenKappa_\randVarImportance = \frac{
        \rankingScore - \referenceValue
    }{
        1 - \referenceValue
    }
    \textrm{ with }
    \referenceValue = \rankingScore\circ\opNoSkillCohen
    \point
\end{equation}

\begin{theorem}
    \label{thm:two-class-Cohen-kappa-generalized}
    When $\numClasses=2$ and the priors are fixed, $\scoreCohenKappa_\randVarImportance$ induces the same performance ordering as the ranking scores $\rankingScore[\randVarImportance']$ for which $\paramAllB(\randVarImportance')=\paramAllB(\randVarImportance)$ and that put the non-informative performances on an equal footing. Thus, Cohen's mechanism does not allow to obtain a chance-corrected score for any application-specific preferences that one needs.
\end{theorem}

In particular, the correction of the accuracy, of the F-score $\scoreFOne$, of its inverse, of the IoU, and of its inverse lead to the same ordering as $\scoreCohenKappa$. We come back to the same issue that we already underlined with the correction of \citet{Gilbert1884Finley}.

In a subsequent paper, \citet{Cohen1968Weighted} introduced two ways to weight his kappa, that differ from $\scoreCohenKappa_\randVarImportance$. In his first way, $\scoreCohenWeightedKappaDisagreement$ is based on a positive random variable $\randVarDisagreement$ specifying the degree of disagreement. In his second way, $\scoreCohenWeightedKappaAgreement$, the positive random variable $\randVarAgreement$ specifies the degree of agreement. As long as $\randVarAgreement=1-\randVarDisagreement$, $\scoreCohenWeightedKappaAgreement=\scoreCohenWeightedKappaDisagreement$. So, it suffices to study $\scoreCohenWeightedKappaDisagreement$:
$%
    \scoreCohenWeightedKappaDisagreement ( \aPerformance ) = 1 - \frac{
        \expectedValueSymbol_\aPerformance [\randVarDisagreement]
    }{
        \expectedValueSymbol_{\opNoSkillCohen(\aPerformance)} [\randVarDisagreement]
    }
    \point
$%

\begin{theorem}
    \label{thm:two-class-Cohen-weighted-kappa}
    For given priors $(\priorneg,\priorpos)$, $\scoreCohenWeightedKappaDisagreement$ induces the same performance ordering as all ranking scores $\rankingScore$ s.t.
    \begin{equation}
        \left(\begin{array}{c}
            \priorpos \, \itp \\
            \priorneg \, \itn \\
        \end{array}\right)
        \propto
        \left(\begin{array}{c}
            \priorneg \, \ifp \\
            \priorpos \, \ifn \\
        \end{array}\right)
        \propto
        \left(\begin{array}{c}
            \xCohen \\
            \yCohen \\
        \end{array}\right)
        \comma
    \end{equation}
    where $\propto$ means "proportional to", and with
    \begin{equation}
        \left(\begin{array}{c}
            \xCohen \\
            \yCohen \\
        \end{array}\right)
        =\left(\begin{array}{cc}
            \vtp & \vfp\\
            \vfn & \vtn\\
        \end{array}\right)
        \left(\begin{array}{c}
            \priorpos \\
            \priorneg \\
        \end{array}\right)
        \point
    \end{equation}
\end{theorem}

\begin{corollary}
    \label{coro:two-class-Cohen-weighted-kappa}
    For given priors $(\priorneg,\priorpos)$, an ordering is induced by $\scoreCohenWeightedKappaDisagreement$ \iif it is induced by a ranking score $\rankingScore$ that puts on an equal footing all the non-informative performances corresponding to $(\priorneg,\priorpos)$. They are given by \cref{eq:curve-gamma-pi-a-b}
    with
    \begin{align}
        \paramAllA(\randVarImportance)
        & = \frac{
            \priorneg \, \xCohen
        }{
            \priorneg \, \xCohen + \priorpos \, \yCohen
        }
        \in [0,1]
        \comma\\
        \paramAllB(\randVarImportance)
        & = \frac{
            \priorneg \, \yCohen
        }{
            \priorneg \, \yCohen + \priorpos \, \xCohen
        }
        \in [0,1]
        \point
    \end{align}
\end{corollary}

This shows that, when $\numClasses=2$ and the priors are fixed, the weighted kappas lead to a small subset of the rankings that can be induced by the ranking scores. The weighted kappas do not offer the flexibility to find disagreement weights for any application-specific preferences.

\section{The New Family of Skill Scores}
\label{sec:our-skill-scores}

In the previous section, we highlighted some issues with the kappa and its weighted variants. Now, we present our solution. We follow the same flow as in \cref{sec:framework}. We begin with a solution applicable to any task, then we progressively narrow it down to arrive at a two-class classification. This allows us to graphically represent our solution (on tiles) and to compare it with the standard ``skill scores'' of the literature.

\subsection{In General, for Any Task}

Our skill scores $\skillScore$, tailored to application-specific preferences $\randVarImportance$, are the following homographic corrections applied to the ranking scores $\rankingScore$:
\begin{equation}
    \label{eq:our-3-points-correction}
    \resizebox{\linewidth}{!}{$
        \skillScore = \frac{
            ( s_{max} - \referenceValue ) ( \rankingScore - s_{min} ) - ( \referenceValue - s_{min} ) ( s_{max} - \rankingScore )
        }{
            ( s_{max} - \referenceValue ) ( \rankingScore - s_{min} ) + ( \referenceValue - s_{min} ) ( s_{max} - \rankingScore )
        }
        \comma
    $}
\end{equation}
where $s_{min}$ and $s_{max}$ are the minimal and maximal satisfaction, respectively, and $\referenceValue$ is the reference value used for the correction that is the value achieved by the best(s) performance(s) among those considered as trivially achievable (the set $\allTrivialPerformances$):
\begin{equation}
    \referenceValue = \max_{\aPerformance \in \allTrivialPerformances} \rankingScore(\aPerformance)
    \point
\end{equation}
Unlike Cohen, our reference value is adapted to the applicative preferences and not to the performance on which the score is applied. While most previously published works used linear corrections \cite{Heidke1926Berechnung,Bennett1954Communications} or two-point~\cite{Scott1955Reliability,Cohen1960ACoefficient,Cohen1968Weighted} corrections, this is a three-point correction (
$\rankingScore=s_{max} \mapsto \skillScore=1$,
$\rankingScore=\referenceValue \mapsto \skillScore=0$,
$\rankingScore=s_{min} \mapsto \skillScore=-1$,
).
We have $\skillScore(\aPerformance)\le0 \, \forall\aPerformance\in\allTrivialPerformances$. To the best of our knowledge, such a three-point correction has never been studied. Our skill scores induce the same performance orderings as the ranking scores that we correct.

\begin{theorem}
    \label{thm:skill-scores-vs-ranking-scores}
    The performance ordering induced by $\skillScore$ is the same as the one induced by $\rankingScore$\footnote{
        So, the results of works in which rank correlations %
        between ranking scores have been studied~\cite{Pierard2024TheTile-arxiv,Pierard2026What,Pierard2026TheOptimal-arxiv} also hold for our skill scores.
    } as $\frac{\partial \skillScore}{\partial \rankingScore} > 0$.
\end{theorem}

\begin{definition}
    \label{def:no-skill}
    For some given application-specific preferences $\randVarImportance$, a performance is said no-skill \iif $\skillScore(\aPerformance)=0$.
\end{definition}

\subsection{For Tasks Modeled by a Binary Satisfaction}

As $s_{min}=0$ and $s_{max}=1$, \cref{eq:our-3-points-correction} becomes
\begin{equation}
    \skillScore = \frac{
        ( 1 - \referenceValue ) \rankingScore - \referenceValue ( 1 - \rankingScore )
    }{
        ( 1 - \referenceValue ) \rankingScore + \referenceValue ( 1 - \rankingScore )
    }
    = \frac{
        \rankingScore - \referenceValue
    }{
        (1-2\referenceValue) \rankingScore + \referenceValue
    }
    \point
\end{equation}

The following theorem shows that, among all ranking scores inducing the same performance ordering, no matter which one we choose to correct, we obtain always the same skill score. In fact, the three-point correction of \cref{eq:our-3-points-correction} has been designed to ensure it. With other corrections (like the two-point corrections), this would not be the case.
\begin{theorem}
    \label{thm:unique-skill-score}
    For importances $\randVarImportance_1$ and $\randVarImportance_2$ such that $\pointInSatisfyingSimplex(\randVarImportance_1)=\pointInSatisfyingSimplex(\randVarImportance_2)$ and $\pointInUnsatisfyingSimplex(\randVarImportance_1)=\pointInUnsatisfyingSimplex(\randVarImportance_2)$, we have $\skillScore[\randVarImportance_1]=\skillScore[\randVarImportance_2]$.
\end{theorem}

\begin{figure*}
    \begin{centering}
        \subfloat[With the application-specific preferences $\randVarImportance$ satisfying
        $\itn + \itp  = \ifp + \ifn$ (as in \cite{Halin2024AHitchhikers-arxiv}). Left: the \emph{baseline tile} shows the largest value of $\rankingScore$ achievable by a non-informative classifier (\ie, the reference value $\referenceValue$). Right: the \emph{value tile} shows the value of $\rankingScore$ achieved by the studied classifier $\mathcal{C}$.]{
            \hspace{2mm}
            \includegraphics[scale=0.5]{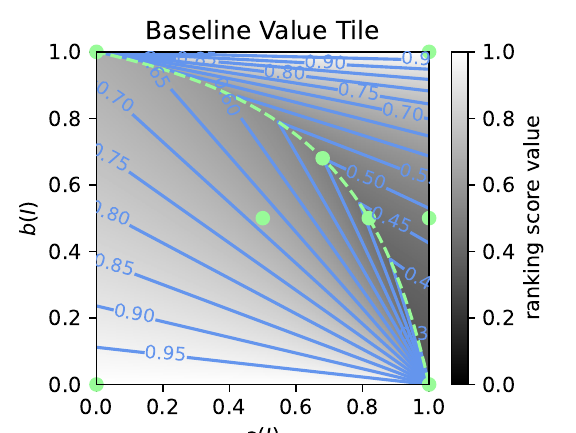}
            \hspace{2mm}
            \hspace{2mm}
            \hspace{2mm}
            \includegraphics[scale=0.5]{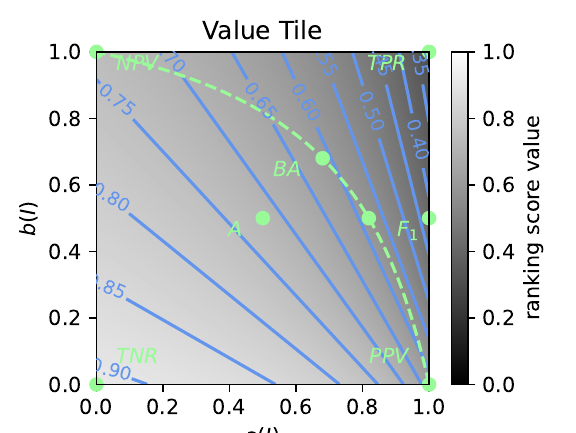}
            \hspace{2mm}
        }
        \hspace{2mm}
        \subfloat[The \emph{skill tile} does not depend on which ranking score $\rankingScore$ is considered at a given position $(\paramAllA(\randVarImportance),\paramAllB(\randVarImportance))$, as stated in \cref{thm:unique-skill-score}.]{
            \hspace{2mm}
            \includegraphics[scale=0.5]{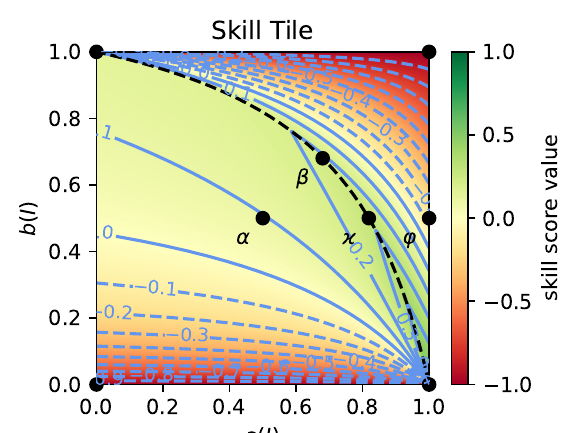}
            \hspace{2mm}
        }
    \par\end{centering}
    \begin{centering}
        \subfloat[With the preferences $\randVarImportance$ satisfying
        $\itn \, \priorneg + \itp \, \priorpos = \ifp \, \priorneg + \ifn \, \priorpos$ (as in \cite{Pierard2026TheOptimal-arxiv}). Left: the \emph{baseline tile} shows the largest value of $\rankingScore$ achievable by a non-informative classifier (\ie, the reference value $\referenceValue$). Right: the \emph{value tile} shows the value of $\rankingScore$ achieved by the studied classifier $\mathcal{C}$.]{
            \hspace{2mm}
            \includegraphics[scale=0.5]{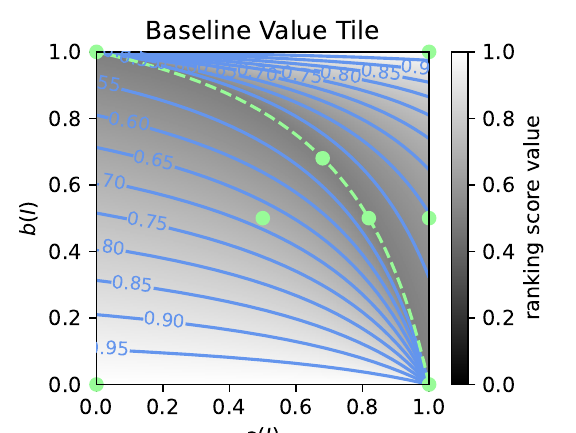}
            \hspace{2mm}
            \hspace{2mm}
            \hspace{2mm}
            \includegraphics[scale=0.5]{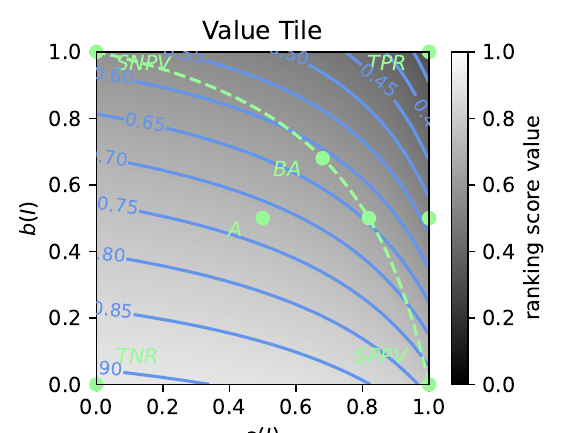}
            \hspace{2mm}
        }
        \hspace{2mm}
        \subfloat[The method that is ranked first is determined by comparing the values of $\rankingScore$ or those of $\skillScore$, for the classifier $\mathcal{C}$ and the trivial $\mathcal{C}_-$ and $\mathcal{C}_+$. ]{
            \hspace{2mm}
            \includegraphics[scale=0.5]{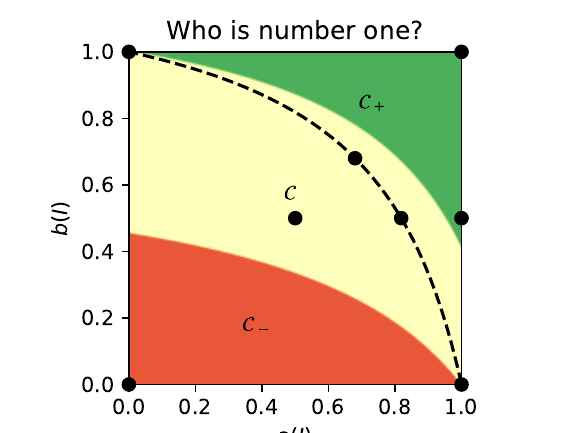}
            \hspace{2mm}
        }
        \par\end{centering}
    \caption{
        Tile-based analysis of the skill of a two-class crisp classifier $\mathcal{C}$ such that $\ptn = 0.62$, $\pfp = 0.06$, $\pfn = 0.22$, and $\ptp = 0.10$. When compared to the trivial classifiers $\mathcal{C}_-$ and $\mathcal{C}_+$, that always predict the negative and positive classes, respectively, we see that the application-specific preferences for which $\mathcal{C}$ is no-skill correspond to the boundaries between $\mathcal{C}$ and $\mathcal{C}_-$ and between $\mathcal{C}$ and $\mathcal{C}_+$ (see \cref{thm:per-class-no-skill}). The eight points highlighted correspond to those in \cref{fig:the-Tile}. The dashed curve indicates the preferences for which all non-informative classifiers (as $\mathcal{C}_-$ and $\mathcal{C}_+$) are put on an equal footing by the ranking scores and our skill scores (see \cref{coro:gamma-pi}). 
        At the middle of the right edge, we see that $\mathcal{C}$ has a negative skill over there: $\mathcal{C}_+$ is better than $\mathcal{C}$ in an application where equal importance is given to $\sampleFP$ and $\sampleFN$, and no importance to $\sampleTN$ (a situation in which one would classically consider the $\scoreIoU$ or at the misleading $\scoreFOne$ score value). Note that we arbitrarily chose, for $\mathcal{C}$, a performance above the raising diagonal in the ROC space; if it was below, we would then observe a negative value everywhere on the skill tile and $\mathcal{C}$ would not appear on the entity tile ``who is number one?''.
    }
    \label{fig:example-toy}
\end{figure*}

\subsection{For Multi-Class Crisp Classification}

From now on, we consider that the class priors are fixed and that %
$\allTrivialPerformances=\allNonInformativeFixedClassPriorsPerfomances$. 
Indeed, the theory presented until now is valid even if one makes another choice for the trivially achievable performances, but all results given from here are specific for this choice. The reference value becomes $\referenceValue = \max_{\aClass\in\allClasses} \rankingScore(\performanceOfClassifierAlwaysPredictingClass)$. So, a performance $\aPerformance$ is no-skill \iif $\rankingScore(\aPerformance)=\max_{\aClass\in\allClasses} \rankingScore(\performanceOfClassifierAlwaysPredictingClass)$. There can be as many groups of applicative preferences $\randVarImportance$ for which a performance is no-skill as there are classes.
\begin{theorem}
    \label{thm:per-class-no-skill}
    A performance is no-skill (see \cref{def:no-skill}) \iif it is no-skill \wrt some class $\aClass$, which is the case when $\rankingScore(\aPerformance)=\rankingScore(\performanceOfClassifierAlwaysPredictingClass)$ and $\rankingScore(\performanceOfClassifierAlwaysPredictingClass)\ge\rankingScore(\performanceOfClassifierAlwaysPredictingClass[\aClass']) \, \forall\aClass'\in\allClasses$.
\end{theorem}

We now give three examples of skill scores that can be used in multi-class classification.

\begin{definition}
    \label{def:ourSkillScoreToReplaceAccuracy}
    $\ourSkillScoreToReplaceAccuracy$ is the skill score for which the same importance is given to all erroneous outcomes ($\randVarSatisfaction^{-1}(0)$), and to all correct outcomes  ($\randVarSatisfaction^{-1}(1)$). It is given by
    \begin{equation}
        \ourSkillScoreToReplaceAccuracy = 2 \min_{\aClass \in \allClasses} \frac{
            (1-\priorClass) \, \scoreAccuracy
        }{
            (1-\priorClass) \, \scoreAccuracy + \priorClass \, (1-\scoreAccuracy)
        } - 1
        \point
    \end{equation}
    It orders performances like the accuracy $\scoreAccuracy$ as $\frac{\partial \ourSkillScoreToReplaceAccuracy}{\partial \scoreAccuracy}>0$. In the particular case of $\numClasses=2$, $\ourSkillScoreToReplaceAccuracy$ induces the same performance ordering as Appleman's skill score~\cite{Appleman1960AFallacy}.
\end{definition}

\begin{definition}
    \label{def:ourSkillScoreToReplaceBalancedAccuracy}
    $\ourSkillScoreToReplaceBalancedAccuracy$ is the skill score for which the importance is inversely proportional to the class priors. It is given by
    \begin{equation}
        \ourSkillScoreToReplaceBalancedAccuracy = 2 \frac{
            (\numClasses-1) \, \scoreBalancedAccuracy
        }{
            (\numClasses-2) \, \scoreBalancedAccuracy + 1
        } - 1
        \point
    \end{equation}
    It orders performances like the balanced accuracy $\scoreBalancedAccuracy$ as $\frac{\partial \ourSkillScoreToReplaceBalancedAccuracy}{\partial \scoreBalancedAccuracy}>0$. In the particular case of $\numClasses=2$, $\ourSkillScoreToReplaceBalancedAccuracy=2\scoreBalancedAccuracy-1$, a score known as the informedness~\cite{Powers2011Evaluation}, Youden's index $J$~\cite{Youden1950Index}, Hanssen-Kuipers discriminant~\cite{Hanssen1965Relationship}, Kuipers skill score, Peirce skill score~\cite{Peirce1884TheNumerical}, and true skill statistic \cite{Armistead2013HLWagner}.
\end{definition}

\begin{definition}
    \label{def:ourSkillScoreToReplaceCohenAndGilbert}
    $\ourSkillScoreToReplaceCohenAndGilbert$ is the skill score for which the same importance is given to all erroneous outcomes and that puts all non-informative performances corresponding to some given class priors on an equal footing. It corresponds to the importances given in \cref{thm:our-kappa-like-ranking-scores} and it is given by%
    \begin{equation}
        \ourSkillScoreToReplaceCohenAndGilbert=\frac{
            J
        }{
            J + 2 ( 1 - \scoreAccuracy )
        }
        \quad
        \textrm{with}
        \quad
        J = \numClasses \, \scoreBalancedAccuracy - 1
        \point
    \end{equation}
\end{definition}

\begin{figure*}
    \centering
    \includegraphics[scale=0.46]{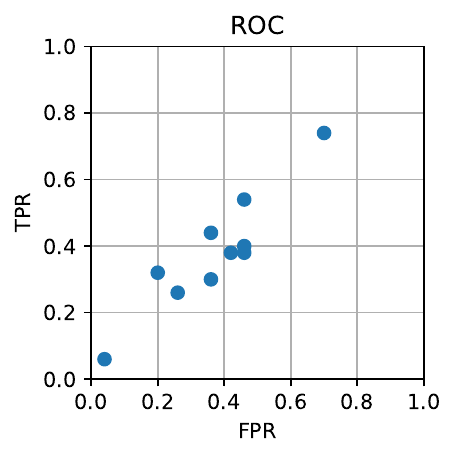}
    \includegraphics[scale=0.46]{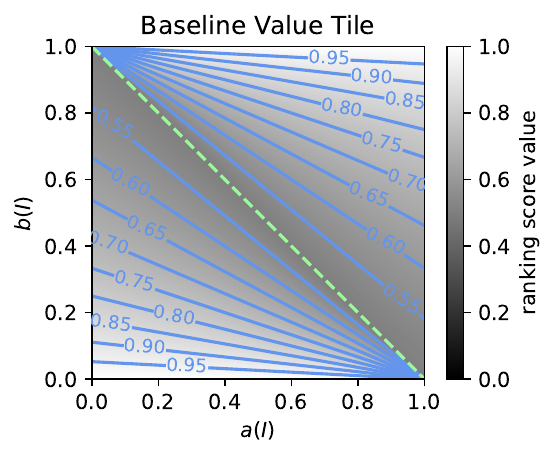}
    \includegraphics[scale=0.46]{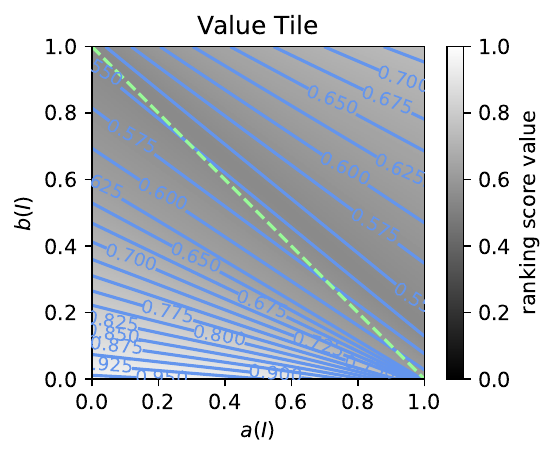}
    \includegraphics[scale=0.46]{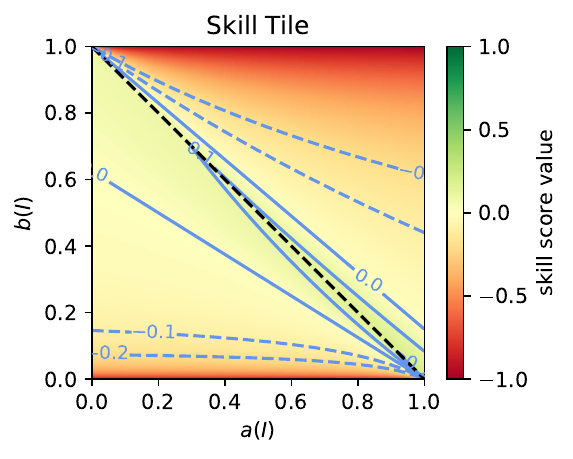}
    \caption{
        Tile-based analysis of the skill of the $10$ methods of the IWDD 2026 challenge~\cite{Bouwmans2026Illegal}. From left to right: 
        (a) the $10$ performances shown in ROC are close to the diagonal where %
        the non-informative classifiers are located;
        (b) the \emph{baseline tile} shows the largest value of $\rankingScore$ (with $\itn + \itp  = \ifp + \ifn$) achievable by a non-informative classifier (\ie, the reference value $\referenceValue$);
        (c) the \emph{(state-of-the-art) value tile} shows the largest value of $\rankingScore$ (also with $\itn + \itp  = \ifp + \ifn$) achieved by the participants;
        (d) the \emph{skill tile} shows the largest skill achieved by the participants. Note the narrow band of application-specific preferences for which it is positive.
        Note that the test set of IWDD 2026 contains the same amount of negative and positive test cases. Thus, $\priorneg=\priorpos$ and the curve where all non-informative classifiers are put on an equal footing becomes a line. In this very particular case, $\ourSkillScoreToReplaceAccuracy=\ourSkillScoreToReplaceBalancedAccuracy=\ourSkillScoreToReplaceCohenAndGilbert$ is read at the center of the skill tile.
    }
    \label{fig:example-IWDD-eval-on-TS}
\end{figure*}

\subsection{For Two-Class Crisp Classification}

\begin{theorem}
    \label{thm:tile-two-parts}
    The curve whose equation is given in \cref{coro:gamma-pi} divides the $(\paramAllA,\paramAllB)$ space (\ie the tile) in two parts. Where $\priorpos^2 \paramAllA(\randVarImportance) \paramAllB(\randVarImportance)$ is less than (greater than) $\priorneg^2 [1-\paramAllA(\randVarImportance)] [1-\paramAllB(\randVarImportance)]$, the lower (higher) $\ratepos$ is the better the non-informative performance is. So, $\referenceValue=\rankingScore(\performanceOfClassifierAlwaysPredictingClass[\classNeg])$ below the curve and $\referenceValue=\rankingScore(\performanceOfClassifierAlwaysPredictingClass[\classPos])$ above it.
\end{theorem}

We now give a practical formula to compute the skill score for the application-specific preferences located at the midpoint on the right border of the tile.

\begin{definition}
    \label{def:ourSkillScoreToReplaceIoUAndFOne}
    $\ourSkillScoreToReplaceIoUAndFOne$ is the skill score for which $\randVarImportance(\sampleFP)=\randVarImportance(\sampleFN)$ and $\randVarImportance(\sampleTN)=0$. It is given by
    \begin{equation}
        \ourSkillScoreToReplaceIoUAndFOne = 2 \frac{
            \priorneg \ptp
        }{
            \priorpos \pfn + \priorpos \pfp +  \priorneg \ptp
        } - 1 \point
    \end{equation}
    It induces the same performance ordering as $\scoreIoU$ and $\scoreFOne$.
\end{definition}

Then, we clarify the relationship that exists between our skill score $\ourSkillScoreToReplaceCohenAndGilbert$ and Cohen's kappa.

\begin{theorem}
    \label{thm:our-kappa-vs-Cohen-kappa}
    For two-class classification, $\kappa$ and $\ourSkillScoreToReplaceCohenAndGilbert$ lead to the same performance ordering as they are related by a strictly increasing relationship. Setting $\eta=( \priorneg-\priorpos )^2$,
    \begin{equation}
        \scoreCohenKappa = \frac{
            (\eta-1) \, \ourSkillScoreToReplaceCohenAndGilbert
        }{
            \eta \, \ourSkillScoreToReplaceCohenAndGilbert - 1
        }
        \Leftrightarrow
        \ourSkillScoreToReplaceCohenAndGilbert = \frac{
            \scoreCohenKappa
        }{
            \eta \, \scoreCohenKappa + (1-\eta)
        }
        \point
    \end{equation}
    Our skill score $\ourSkillScoreToReplaceCohenAndGilbert$ is a smooth and strictly increasing transformation of Cohen's kappa $\scoreCohenKappa$ that maps the $[l,1]$ range of values to $[-1,1]$ where the lower bound of $\scoreCohenKappa$ is given by $l=-\frac{2 \priorneg \priorpos}{\priorneg^2 + \priorpos^2}=\frac{\eta-1}{\eta+1}$. When $\priorneg=\priorpos$, $\eta=0$ and $\ourSkillScoreToReplaceCohenAndGilbert=\scoreCohenKappa$. %
\end{theorem}

We give a new interpretation to the standardized negative ($\scoreSNPV$) and positive ($\scoreSPPV$) predictive values that were defined in \cite{Heston2011Standardizing} as, respectively, the negative and positive predictive values computed after balancing the class priors.
\begin{theorem}
    \label{thm:standardized-predictive-values-reinterpreted}
    The standardized predictive values are skill scores linearly remapped onto the $[0,1]$ range:
    \begin{itemize}
        \item $\scoreSNPV=\frac{1+\skillScore}{2}$ when $\randVarImportance(\sampleFP)=\randVarImportance(\sampleTP)=0$;
        \item $\scoreSPPV=\frac{1+\skillScore}{2}$ when $\randVarImportance(\sampleTN)=\randVarImportance(\sampleFN)=0$.
    \end{itemize}
\end{theorem}

In the hypothetical setting where one would need to report a single value that summarizes all the skill scores, we suggest using the maximum. We have observed that it is given by
$%
    \max_\randVarImportance \skillScore = 2 \, \max ( \scoreSNPV, \scoreSPPV ) - 1
    \point
$%

\section{Experiments}
\label{sec:experiments}

In our experiments, we select two-class classifications as it makes it possible to represent graphically how the skill varies with the applicative preferences. Our results are shown in the $(\paramAllA(\randVarImportance),\paramAllB(\randVarImportance))$ space, or in other words, on tiles~\cite{Halin2024AHitchhikers-arxiv}.

Our first experiment, in \cref{fig:example-toy}, shows this dependence for one given classifier and makes the connections between four types of tiles: the \emph{baseline value tile} shows the reference value $\referenceValue$ , the \emph{value tile} shows the value taken by $\rankingScore$, the \emph{skill tile} shows the chance-corrected value given by $\skillScore$, and the \emph{entity tile} shows the classifier that is the best. The observed tiles are consistent in every respect with our theoretical results. In particular, it is possible to observe the effects described in \cref{thm:unique-skill-score,thm:per-class-no-skill}. We observe that the skill decreases when we move away from the applicative preferences that make all non-informative performances equivalent (dashed curve for \cref{coro:gamma-pi}) for the considered priors. The fact that the skill converges towards $-1$ at the lower-left (ordering induced by $\scoreTNR$) and top-right corners (ordering induced by $\scoreTPR$) is an intuitively expected observation: when it comes to maximize $\scoreTNR$ or $\scoreTPR$, it is impossible to beat the non-informative classifiers that always predict, respectively, $\classNeg$ or $\classPos$.

Our second experiment, in \cref{fig:example-IWDD-eval-on-TS}, validates that the skill tiles do indeed show a skill that is, at most, slightly positive when the performances are close to those of non-informative classifiers, when one chooses these as the reference for the chance correction.

\section{Conclusion}
\label{sec:conclusion}

With the proliferation of methods, establishing reliable rankings has become a critical issue. 
Recent theoretical advances \cite{Pierard2025Foundations} have highlighted conditions that must be satisfied and shown that it is possible to derive meaningful rankings using scores tailored to applicative preferences: the \emph{ranking scores}. A major advantage of this approach is its generality. These scores can be obtained for any task (modeled by the satisfaction $\randVarSatisfaction$) and any application (modeled by the importance $\randVarImportance$). In this work, we have capitalized on these recent advances.

We began by reviewing Cohen's kappa and its weighted variants. We identified major issues with these scores. In particular, they alter the applicative preferences corresponding to the accuracy that they are supposed to correct. Moreover, they give the illusion, through their weights, of offering more flexibility than they actually do, and they only produce meaningful rankings for two classes.

We therefore proposed a mechanism to tailor a \emph{skill score} for any given task and applicative preferences. Our key idea was to start with the ranking scores and apply a well-designed correction to them that does not alter their performance ordering. In classification, four particular skill scores caught our attention: $\ourSkillScoreToReplaceAccuracy$ (that corrects the accuracy $\scoreAccuracy$), $\ourSkillScoreToReplaceBalancedAccuracy$ (that corrects the balanced accuracy $\scoreBalancedAccuracy$), $\ourSkillScoreToReplaceCohenAndGilbert$ (a better alternative to $\scoreCohenKappa$), and $\ourSkillScoreToReplaceIoUAndFOne$ (that corrects $\scoreIoU$ and $\scoreFOne$). For two-class classifications, we graphically represent on a \emph{skill tile} how the skill varies with respect to the applicative preferences.

\section*{LLM Usage Statement}
No LLM or other generative AI tool was used in the research or the writing.

\section*{Acknowledments.}
S. Pi{\'e}rard is funded by grant 2010235 (ARIAC by \href{https://www.digitalwallonia.be/en/}{DigitalWallonia4.ai}) of the SPW EER, Wallonia, Belgium; A.~Deli{\`e}ge is a \href{https://www.frs-fnrs.be}{F.R.S.-FNRS} postdoc researcher.

\newpage
\onecolumn
\appendix
\section{Supplementary Material}
\label{sec:supplementary}

\section*{Contents}%
\startcontents[mytoc]
\printcontents[mytoc]{}{0}{}

\clearpage

\long\def\itn{\randVarImportance(\sampleTN)}
\long\def\ifp{\randVarImportance(\sampleFP)}
\long\def\ifn{\randVarImportance(\sampleFN)}
\long\def\itp{\randVarImportance(\sampleTP)}

\long\def\ptn{\aPerformance(\eventTN)}
\long\def\pfp{\aPerformance(\eventFP)}
\long\def\pfn{\aPerformance(\eventFN)}
\long\def\ptp{\aPerformance(\eventTP)}

\subsection{Supplementary Material About \cref{sec:framework}}

\subsubsection{What is a meaningful ranking? A reminder of the axioms of performance-based ranking.}

As we want perennial conclusions about which methods are better than others (\ie we do not want rankings to be potentially disturbed by the introduction of a new method), it has been proposed (\first axiom of \cite{Pierard2025Foundations}) that the rankings should be derived from a predorder on $\allPerformances$ called \emph{performance ordering}. In this paper, we focus on performance orderings $\ordering_\aScore$ induced by a single score $\aScore$ as follows: for performances $\aPerformance_a$ and $\aPerformance_b$, $\aPerformance_a \relWorseOrEquivalent_\aScore \aPerformance_b$ \iif $\aPerformance_a=\aPerformance_b$ or $\aScore(\aPerformance_a)\le\aScore(\aPerformance_b)$ when both performances are in the domain of $\aScore$. If $\relWorseOrEquivalent$ can be interpreted as \emph{worse or equivalent}, then one can rigorously derive other consistent binary relations that have familiar interpretations like \emph{worse than}, \emph{better than}, \emph{equivalent to}, \emph{incomparable with}, \etc. It has also been proposed to interpret $\relWorseOrEquivalent$ as \emph{worse or equivalent} only when it is compatible with both the task (\second axiom of \cite{Pierard2025Foundations}) and some knowledge one has about the chosen evaluation (\third axiom of \cite{Pierard2025Foundations}).

Clearly, there is no performance better than the performance of a method giving always the maximum satisfaction ($s_{max}$), and no performance worse than the performance of a method giving always the minimum satisfaction ($s_{min}$). More generally, it has been proposed (\second axiom of \cite{Pierard2025Foundations}) that a performance ordering is compatible with the task (modeled by the satisfaction $\randVarSatisfaction$) when one has the guarantee that it never gives the illusion that a first method is better than a second one when the maximum satisfaction achievable with the first is less or equal than the minimum satisfaction achievable with the second.

Clearly also, if just by knowing that some performances $\aSetOfPerformances\subseteq\allPerformances$ are achievable (\eg because one has the methods leading to them) we are able to tell that some performance $\aPerformance\in\allPerformances$ is also achievable (\eg because one can deduce how to adapt, perturb, or combine the methods in order to obtain it), then this performance cannot be better (worse) than the best (worst) of the original performances (\third axiom of \cite{Pierard2025Foundations}). It is often implicitly assumed (see \eg the interpolation of \citeauthor{Fawcett2006AnIntroduction}) that it is possible to achieve all performances in the convex hull of the performances that have been obtained. This happens when the evaluation experiment is linear regarding the evaluated method (which is the case when the method is only used once when a random test is conducted). In this case, it has been demonstrated~\cite{Pierard2025Foundations} that any performance ordering $\ordering_{\rankingScore}$ induced by a \emph{ranking score} $\rankingScore$ is compatible with both the task
and the evaluation. These scores are given by
\begin{equation}
    \rankingScore(\aPerformance) = \frac{
        \expectedValueSymbol_\aPerformance[\randVarSatisfaction \randVarImportance]
    }{
        \expectedValueSymbol_\aPerformance[\randVarImportance]
    }
    = \frac{
        \sum_{\aSample\in\sampleSpace} \aPerformance(\{\aSample\}) \, \randVarSatisfaction(\aSample) \, \randVarImportance(\aSample)
    }{
        \sum_{\aSample\in\sampleSpace} \aPerformance(\{\aSample\}) \, \randVarImportance(\aSample)
    }
    \comma
\end{equation}
where 
$\expectedValueSymbol_\aPerformance[\cdot]$ denotes the expected value of random variables for the performance $\aPerformance$ 
and $\randVarImportance$ is a positive random variable called \emph{importance} that can be used to specify some application-specific preferences.

\subsubsection{A note on the scales involved in the ranking scores}

\begin{itemize}
    \item The performance ordering induced by a ranking score is invariant to increasing linear transformations of the satisfaction as linearly transforming the satisfaction results in the same linear transformation of the ranking score. The satisfaction $\randVarSatisfaction$ is thus on a \emph{interval scale}~\cite{Stevens1946OnTheTheory}.
    \item The ranking scores are invariant to the scaling of the importance. The importance is thus on a \emph{ratio scale}~\cite{Stevens1946OnTheTheory}.
    \item The value taken by a ranking score is suitable to establish a performance ordering. It is therefore on an \emph{ordinal scale}~\cite{Stevens1946OnTheTheory}.
\end{itemize}

\subsubsection{Proof for \cref{thm:gamma-pi}}

\begin{proof}
    We have $\allNonInformativeFixedClassPriorsPerfomances = \allConvexCombinations \left( \left\{ \performanceOfClassifierAlwaysPredictingClass \vert \aClass\in\allClasses \right\} \right)$. Thanks to the known properties of ranking scores~\cite{Pierard2025Foundations}, it follows that
    \begin{equation*}
        \rankingScore(\aPerformance_1) 
        = \rankingScore(\aPerformance_2) 
        \, \forall \aPerformance_1, \aPerformance_2 \in \allNonInformativeFixedClassPriorsPerfomances
        \Leftrightarrow
        \rankingScore(\performanceOfClassifierAlwaysPredictingClass[\aClass_i])
        = \rankingScore(\performanceOfClassifierAlwaysPredictingClass[\aClass_j]) 
        \, \forall \aClass_i, \aClass_j \in \allClasses
        \point
    \end{equation*}
    As
    \begin{equation*}
        \rankingScore(\performanceOfClassifierAlwaysPredictingClass) = \frac{
            \randVarImportance ( (\aClass,\aClass) ) \, \priorClass
        }{
            \sum_{\theGroundtruthClass \in \allClasses}\randVarImportance ( (\theGroundtruthClass,\aClass) ) \, \priorClass[\theGroundtruthClass]
        }
        \comma
    \end{equation*}
    we have
    \begin{align*}
            & \rankingScore(\performanceOfClassifierAlwaysPredictingClass[\aClass_i])
            = \rankingScore(\performanceOfClassifierAlwaysPredictingClass[\aClass_j]) \\
        \Leftrightarrow &
            \frac{
                \randVarImportance ( (\aClass_i,\aClass_i) ) \, \priorClass[\aClass_i]
            }{
                \sum_{\theGroundtruthClass \in \allClasses}\randVarImportance ( (\theGroundtruthClass,\aClass_i) ) \, \priorClass[\theGroundtruthClass]
            }
            = \frac{
                \randVarImportance ( (\aClass_j,\aClass_j) ) \, \priorClass[\aClass_j]
            }{
                \sum_{\theGroundtruthClass \in \allClasses}\randVarImportance ( (\theGroundtruthClass,\aClass_j) ) \, \priorClass[\theGroundtruthClass]
            } \\
        \Leftrightarrow &
            \randVarImportance ( (\aClass_i,\aClass_i) ) \, \priorClass[\aClass_i] \sum_{\theGroundtruthClass \in \allClasses}\randVarImportance ( (\theGroundtruthClass,\aClass_j) ) \, \priorClass[\theGroundtruthClass]
            = \randVarImportance ( (\aClass_j,\aClass_j) ) \, \priorClass[\aClass_j] \sum_{\theGroundtruthClass \in \allClasses}\randVarImportance ( (\theGroundtruthClass,\aClass_i) ) \, \priorClass[\theGroundtruthClass] \\
        \Leftrightarrow &
            \sum_{\theGroundtruthClass \in \allClasses} \randVarImportance ( (\aClass_i,\aClass_i) ) \, \priorClass[\aClass_i] \, \randVarImportance ( (\theGroundtruthClass,\aClass_j) ) \, \priorClass[\theGroundtruthClass]
            = \sum_{\theGroundtruthClass \in \allClasses} \randVarImportance ( (\aClass_j,\aClass_j) ) \, \priorClass[\aClass_j] \, \randVarImportance ( (\theGroundtruthClass,\aClass_i) ) \, \priorClass[\theGroundtruthClass] \\
        \Leftrightarrow &
            \sum_{\theGroundtruthClass \in \allClasses} \left( 
            \randVarImportance ( (\aClass_i,\aClass_i) ) \, \priorClass[\aClass_i] \, \randVarImportance ( (\theGroundtruthClass,\aClass_j) ) \, \priorClass[\theGroundtruthClass]
            - \randVarImportance ( (\aClass_j,\aClass_j) ) \, \priorClass[\aClass_j] \, \randVarImportance ( (\theGroundtruthClass,\aClass_i) ) \, \priorClass[\theGroundtruthClass]
            \right) = 0 \\
        \Leftrightarrow &
            \sum_{\theGroundtruthClass \in \allClasses}
            \left|\begin{array}{cc}
                \randVarImportance((\theGroundtruthClass,\aClass_j)) \, \priorClass[\theGroundtruthClass]
                & \randVarImportance((\theGroundtruthClass,\aClass_i)) \, \priorClass[\theGroundtruthClass] \\
                \randVarImportance((\aClass_j,\aClass_j)) \, \priorClass[\aClass_j]
                & \randVarImportance((\aClass_i,\aClass_i)) \, \priorClass[\aClass_i] \\
            \end{array}\right| = 0
        \point
    \end{align*}
\end{proof}

\subsubsection{Proof for \cref{thm:our-kappa-like-ranking-scores}}

\begin{proof}
    Since $\randVarImportance((\theGroundtruthClass,\thePredictedClass))=k_0 \, \forall \theGroundtruthClass\ne\thePredictedClass$,
    \begin{align*}
        \sum_{\theGroundtruthClass \in \allClasses} \randVarImportance ( (\theGroundtruthClass,\aClass) ) \, \priorClass[\theGroundtruthClass] 
        & = \randVarImportance ( (\aClass,\aClass) ) \, \priorClass
        + \sum_{\theGroundtruthClass \ne \aClass} \randVarImportance ( (\theGroundtruthClass,\aClass) ) \, \priorClass[\theGroundtruthClass] \\
        & = \randVarImportance ( (\aClass,\aClass) ) \, \priorClass
        + \sum_{\theGroundtruthClass \ne \aClass} k_0 \, \priorClass[\theGroundtruthClass] \\
        & = \randVarImportance ( (\aClass,\aClass) ) \, \priorClass
        + k_0 \sum_{\theGroundtruthClass \ne \aClass} \priorClass[\theGroundtruthClass] \\
        & = \randVarImportance ( (\aClass,\aClass) ) \, \priorClass
        + k_0 (1-\priorClass)
        \point
    \end{align*}
    Thus,
    \begin{align*}
            & \rankingScore(\performanceOfClassifierAlwaysPredictingClass[\aClass_i])
            = \rankingScore(\performanceOfClassifierAlwaysPredictingClass[\aClass_j]) \\
        \Leftrightarrow &
            \frac{
                \randVarImportance ( (\aClass_i,\aClass_i) ) \, \priorClass[\aClass_i]
            }{
                \sum_{\theGroundtruthClass \in \allClasses}\randVarImportance ( (\theGroundtruthClass,\aClass_i) ) \, \priorClass[\theGroundtruthClass]
            }
            = \frac{
                \randVarImportance ( (\aClass_j,\aClass_j) ) \, \priorClass[\aClass_j]
            }{
                \sum_{\theGroundtruthClass \in \allClasses}\randVarImportance ( (\theGroundtruthClass,\aClass_j) ) \, \priorClass[\theGroundtruthClass]
            } \\
        \Leftrightarrow &
            \frac{
                \randVarImportance ( (\aClass_i,\aClass_i) ) \, \priorClass[\aClass_i]
            }{
                \randVarImportance ( (\aClass_i,\aClass_i) ) \, \priorClass[\aClass_i] + k_0 (1-\priorClass[\aClass_i])
            }
            = \frac{
                \randVarImportance ( (\aClass_j,\aClass_j) ) \, \priorClass[\aClass_j]
            }{
                \randVarImportance ( (\aClass_j,\aClass_j) ) \, \priorClass[\aClass_j] + k_0 (1-\priorClass[\aClass_j])
            } \\
        \Leftrightarrow &
            \frac{
                \randVarImportance ( (\aClass_i,\aClass_i) ) \, \priorClass[\aClass_i]
            }{
                k_0 (1-\priorClass[\aClass_i])
            }
            = \frac{
                \randVarImportance ( (\aClass_j,\aClass_j) ) \, \priorClass[\aClass_j]
            }{
                k_0 (1-\priorClass[\aClass_j])
            } \\
        \Leftrightarrow &
            \randVarImportance ( (\aClass_i,\aClass_i) ) \frac{
                 \priorClass[\aClass_i]
            }{
                1-\priorClass[\aClass_i]
            }
            = \randVarImportance ( (\aClass_j,\aClass_j) ) \frac{
                \priorClass[\aClass_j]
            }{
                1-\priorClass[\aClass_j]
            }
            \point
    \end{align*}
    Since this should be true for any pair $(\aClass_i,\aClass_j)$ of classes,
    \begin{equation*}
        \randVarImportance ( (\aClass,\aClass) ) 
        \propto \frac{
            1-\priorClass
        }{
            \priorClass
        }
        \point
    \end{equation*}
\end{proof}

\subsubsection{Proof for \cref{coro:gamma-pi}}

\begin{proof}
    Let us take $\aClass_i=\classNeg$ and $\aClass_j=\classPos$. \Cref{eq:gamma-pi} becomes
    \begin{align*}
            & \sum_{\theGroundtruthClass \in \allClasses}
            \left|\begin{array}{cc}
                \randVarImportance((\theGroundtruthClass,\aClass_j)) \, \priorClass[\theGroundtruthClass]
                & \randVarImportance((\theGroundtruthClass,\aClass_i)) \, \priorClass[\theGroundtruthClass] \\
                \randVarImportance((\aClass_j,\aClass_j)) \, \priorClass[\aClass_j]
                & \randVarImportance((\aClass_i,\aClass_i)) \, \priorClass[\aClass_i] \\
            \end{array}\right| = 0 \\
        \Leftrightarrow &
            \sum_{\theGroundtruthClass \in \{\classNeg,\classPos\}}
            \left|\begin{array}{cc}
                \randVarImportance((\theGroundtruthClass,\classPos)) \, \priorClass[\theGroundtruthClass]
                & \randVarImportance((\theGroundtruthClass,\classNeg)) \, \priorClass[\theGroundtruthClass] \\
                \randVarImportance((\classPos,\classPos)) \, \priorClass[\classPos]
                & \randVarImportance((\classNeg,\classNeg)) \, \priorClass[\classNeg] \\
            \end{array}\right| = 0 \\
        \Leftrightarrow &
            \left|\begin{array}{cc}
                \randVarImportance((\classNeg,\classPos)) \, \priorClass[\classNeg]
                & \randVarImportance((\classNeg,\classNeg)) \, \priorClass[\classNeg] \\
                \randVarImportance((\classPos,\classPos)) \, \priorClass[\classPos]
                & \randVarImportance((\classNeg,\classNeg)) \, \priorClass[\classNeg] \\
            \end{array}\right|
            + 
            \left|\begin{array}{cc}
                \randVarImportance((\classPos,\classPos)) \, \priorClass[\classPos]
                & \randVarImportance((\classPos,\classNeg)) \, \priorClass[\classPos] \\
                \randVarImportance((\classPos,\classPos)) \, \priorClass[\classPos]
                & \randVarImportance((\classNeg,\classNeg)) \, \priorClass[\classNeg] \\
            \end{array}\right|
            = 0 \\
        \Leftrightarrow &
            \left|\begin{array}{cc}
                \ifp \, \priorneg & \itn \, \priorneg \\
                \itp \, \priorpos & \itn \, \priorneg \\
            \end{array}\right|
            + 
            \left|\begin{array}{cc}
                \itp \, \priorpos & \ifn \, \priorpos \\
                \itp \, \priorpos & \itn \, \priorneg \\
            \end{array}\right|
            = 0 \\
        \Leftrightarrow &
            ( \ifp \, \itn \, \priorneg^2
            - \itn  \, \itp \, \priorneg \, \priorpos )
            + ( \itp \, \itn \, \priorneg \, \priorpos
            - \ifn \, \itp \, \priorpos^2 )
            = 0 \\
        \Leftrightarrow &
            \ifp \, \itn \, \priorneg^2 = \ifn \, \itp \, \priorpos^2
        \point
    \end{align*}
    This can be further transformed as follows.
    \begin{align*}
            & \ifp \, \itn \, \priorneg^2 = \ifn \, \itp \, \priorpos^2 \\
        \Leftrightarrow & 
            \frac{
                \ifp \, \itn \, \priorneg^2
            }{
                (\itn+\itp) (\ifp+\ifn)
            }
            = \frac{
                \ifn \, \itp \, \priorpos^2
            }{
                (\itn+\itp) (\ifp+\ifn)
            } \\
        \Leftrightarrow & 
            \frac{\ifp}{\ifp+\ifn}
            \, \frac{\itn}{\itn+\itp}
            \, \priorneg^2
            = \frac{\ifn}{\ifp+\ifn}
            \, \frac{\itp}{\itn+\itp}
            \, \priorpos^2 \\
        \Leftrightarrow & 
            (1-\paramAllB(\randVarImportance))
            \, (1-\paramAllA(\randVarImportance))
            \, \priorneg^2
            = \paramAllB(\randVarImportance)
            \, \paramAllA(\randVarImportance)
            \, \priorpos^2
        \point
    \end{align*}
\end{proof}

\subsubsection{Proof for \cref{coro:kappa-two-classes}}

\begin{proof}
    \Cref{thm:our-kappa-like-ranking-scores} gives:
    \begin{equation*}
        \begin{cases}
            \itn = k_1 \frac{1-\priorneg}{\priorneg} = k_1 \frac{\priorpos}{\priorneg} \\
            \ifp = k_0 \\
            \ifn = k_0 \\
            \itp = k_1 \frac{1-\priorpos}{\priorpos} = k_1 \frac{\priorneg}{\priorpos}
        \end{cases}
    \end{equation*}
    Thus,
    \begin{equation*}
        \paramAllA(\randVarImportance)
        = \frac{\itp}{\itn+\itp}
        = \frac{k_1 \frac{\priorneg}{\priorpos}}{k_1 \frac{\priorpos}{\priorneg} + k_1 \frac{\priorneg}{\priorpos}}
        = \frac{\priorneg^2}{\priorpos^2 + \priorneg^2}
        \comma
    \end{equation*}
    and
    \begin{equation*}
        \paramAllB(\randVarImportance)
        = \frac{\ifn}{\ifp+\ifn}
        = \frac{k_0}{k_0+k_0}
        = \frac12
        \point
    \end{equation*}
\end{proof}

\subsubsection{Study of the expected value ratio scores, with two classes and fixed priors}
\label{sec:expected-value-ratio-scores-as-linear-transformation-of-ranking-score}

\begin{theorem}
    With two classes and fixed priors, any expected value ratio score can be seen as a linear transformation of a ranking score (if one drops the constraint of positive importance values).
\end{theorem}

\long\def\coefa{k_a}
\long\def\coefb{k_b}
\long\def\coefc{k_c}
\long\def\coefd{k_d}
\long\def\coefe{k_e}
\long\def\coeff{k_f}

\begin{proof}
    An expected value score, parameterized by the random variable $X$, is by definition given by:
    \begin{align*}
        & X(\sampleTN) \, \ptn
        + X(\sampleFP) \, \pfp
        + X(\sampleFN) \, \pfn
        + X(\sampleTP) \, \ptp \\
        = & X(\sampleTN) \, \ptn
        + X(\sampleFP) \, (\priorneg-\ptn)
        + X(\sampleFN) \, (\priorpos-\ptp)
        + X(\sampleTP) \, \ptp \\
        = & [ X(\sampleTN)-X(\sampleFP) ] \, \ptn
        + [ X(\sampleTP)-X(\sampleFN) ] \, \ptp
        + [ X(\sampleFP) \, \priorneg + X(\sampleFN) \, \priorpos ]
        \point
    \end{align*}
    
    An expected value ratio score, parameterized by the random variables $X$ and $Y$, is by definition given by:
    \begin{equation*}
        \frac{
            \expectedValueSymbol_\aPerformance[X]
        }{
            \expectedValueSymbol_\aPerformance[Y]
        }
        = \frac{
            \coefa \, \ptn + \coefb \, \ptp + \coefc
        }{
            \coefd \, \ptn + \coefe \, \ptp + \coeff
        }
        \qquad
        \textrm{with}
        \qquad
        \begin{cases}
            \coefa = X(\sampleTN)-X(\sampleFP) \\
            \coefb = X(\sampleTP)-X(\sampleFN) \\
            \coefc = X(\sampleFP) \, \priorneg + X(\sampleFN) \, \priorpos \\
            \coefd = Y(\sampleTN)-Y(\sampleFP) \\
            \coefe = Y(\sampleTP)-Y(\sampleFN) \\
            \coeff = Y(\sampleFP) \, \priorneg + Y(\sampleFN) \, \priorpos \\
        \end{cases}
    \end{equation*}
    
    A ranking score is given by
    \begin{align*}
        \rankingScore
        & = \frac{
            \itn \, \ptn
            + \itp \, \ptp
        }{
            \itn \, \ptn
            + \ifp \, \pfp
            + \ifn \, \pfn
            + \itp \, \ptp
        } \\
        & = \frac{
            \itn \, \ptn
            + \itp \, \ptp
        }{
            \itn \, \ptn
            + \ifp \, (\priorneg-\ptn)
            + \ifn \, (\priorpos-\ptp)
            + \itp \, \ptp
        } \\
        & = \frac{
            \itn \, \ptn
            + \itp \, \ptp
        }{
            [\itn - \ifp] \ptn
            + [\itp - \ifn] \ptp
            + [\ifp \, \priorneg + \ifn \, \priorpos]
        } \\
    \end{align*}
    
    Thus, an expected value ratio score is a linear transformation of a ranking score when
    \begin{align*}
            & \frac{
                \expectedValueSymbol_\aPerformance[X]
            }{
                \expectedValueSymbol_\aPerformance[Y]
            }
            = \alpha \, \rankingScore + \beta \\
        \Leftrightarrow
            & \frac{
                \coefa \, \ptn + \coefb \, \ptp + \coefc
            }{
                \coefd \, \ptn + \coefe \, \ptp + \coeff
            }
            = \alpha \, \frac{
                \itn \, \ptn
                + \itp \, \ptp
            }{
                [\itn - \ifp] \ptn
                + [\itp - \ifn] \ptp
                + [\ifp \, \priorneg + \ifn \, \priorpos]
            } + \beta \\
        \Leftrightarrow
            & \begin{cases}
                \coefa = \alpha \, \itn 
                    + \beta \, [\itn - \ifp] \\
                \coefb = \alpha \, \itp
                    + \beta \, [\itp - \ifn] \\
                \coefc = \beta \, [\ifp \, \priorneg + \ifn \, \priorpos] \\
                \coefd = \itn - \ifp \\
                \coefe = \itp - \ifn \\
                \coeff = \ifp \, \priorneg + \ifn \, \priorpos \\
            \end{cases}
    \end{align*}
    For a given expected value ratio score, $\coefa$, $\coefb$, $\coefc$, $\coefd$, $\coefe$, and $\coeff$ are constants. The variables to determine are $\alpha$, $\beta$, $\itn$, $\ifp$, $\ifn$, and $\itp$.
    The solution is given by
    \begin{align*}
        \alpha & = \frac{
            ( \coefa \, \coeff - \coefc \, \coefd ) \priorneg + ( \coefb \, \coeff - \coefc \, \coefe ) \priorpos
        }{
            f \, ( \coefd \, \priorneg + \coefe \, \priorpos + \coeff )
        }
        & 
        \beta & = \frac{\coefc}{\coeff}
    \end{align*}
    and
    \begin{align*}
        \itn & = \frac{\coefa - \beta \, \coefd }{\alpha} 
        & \ifp & = \itn - \coefd \\
        \ifn & = \itp - \coefe
        & \itp & = \frac{\coefb - \beta \, \coefe}{\alpha}
    \end{align*}
    Note that it often is required to check that $\alpha>0$, $\itn\ge0$, $\ifp\ge0$, $\ifn\ge0$, and $\itp\ge0$.
\end{proof}

\subsection{Supplementary Material About \cref{sec:Cohen-kappa}}

\subsubsection{Proof for \cref{thm:twoclass-Cohen-kappa-suitable}}

\begin{proof}
    At fixed priors,
    \begin{align*}
        \scoreCohenKappa(\aPerformance)
        & = \frac{
            \scoreAccuracy(\aPerformance) - (\rateneg \priorneg + \ratepos \priorpos) )
        }{
            1 - (\rateneg \priorneg + \ratepos \priorpos) )
        } \\
        & = \frac{
            ( \ptn+\ptp ) - ( (\ptn+\pfn) \priorneg + (\pfp+\ptp) \priorpos )
        }{
            ( \ptn+\pfp+\pfn+\ptp ) - ( (\ptn+\pfn) \priorneg + (\pfp+\ptp) \priorpos )
        }
        \point
    \end{align*}
    Thus,
    \begin{equation*}
        \scoreCohenKappa(\aPerformance)
        = \frac{
            \expectedValueSymbol_\aPerformance[X]
        }{
            \expectedValueSymbol_\aPerformance[Y]
        }
        \qquad
        \textrm{with}
        \qquad
        \begin{cases}
            X(\sampleTN) = 1-\priorneg=\priorpos\\
            X(\sampleFP) = -\priorpos\\
            X(\sampleFN) = -\priorneg\\
            X(\sampleTP) = 1-\priorpos=\priorneg\\
        \end{cases}
        \qquad
        \textrm{and}
        \qquad
        \begin{cases}
            Y(\sampleTN) = 1-\priorneg=\priorpos\\
            Y(\sampleFP) = 1-\priorpos=\priorneg\\
            Y(\sampleFN) = 1-\priorneg=\priorpos\\
            Y(\sampleTP) = 1-\priorpos=\priorneg\\
        \end{cases}
    \end{equation*}
    We follow what has been done in \cref{sec:expected-value-ratio-scores-as-linear-transformation-of-ranking-score}. We find
    \begin{align*}
        \coefa & = 2 \priorpos \\
        \coefb & = 2 \priorneg \\
        \coefc & = - 2 \priorneg \priorpos\\
        \coefd & = \priorpos - \priorneg\\
        \coefe & = \priorneg - \priorpos\\
        \coeff & = \priorneg^2 + \priorpos^2 \\
    \end{align*}
    and thus
    \begin{align*}
        \alpha & = \frac{1}{\priorneg^2+\priorpos^2} \\
        \beta & = - \frac{2 \priorneg \priorpos}{\priorneg^2 + \priorpos^2} \\
        \itn & = 2 \priorpos^2\\
        \ifp & = 2 \priorpos^2-(\priorpos-\priorneg)=\priorneg^2+\priorpos^2\\
        \ifn & = 2 \priorneg^2-(\priorneg-\priorpos)=\priorneg^2+\priorpos^2\\
        \itp & = 2 \priorneg^2 \\
    \end{align*}
    Note that it was already shown in the supplementary material of \cite{Pierard2025Foundations} that
    \begin{quote}
        \emph{Cohen's $\scoreCohenKappa$ statistic increases linearly with a canonical ranking score when the priors are fixed. In two-class classification, let the priors of the negative and positive classes be fixed and denoted, respectively, by $\priorneg$ and $\priorpos$. In this case, $(\priorneg^{2}+\priorpos^{2})\scoreCohenKappa+2\priorneg\priorpos=\rankingScore$ with $\randVarImportance(\sampleTN)=\frac{\priorpos^{2}}{\priorneg^{2}+\priorpos^{2}}$,  $\randVarImportance(\sampleFP)=\frac{1}{2}$, $\randVarImportance(\sampleFN)=\frac{1}{2}$, and $\randVarImportance(\sampleTP)=\frac{\priorneg^{2}}{\priorneg^{2}+\priorpos^{2}}$.}
    \end{quote}
    Here, we indeed find the same:
    \begin{equation*}
        \scoreCohenKappa = \frac{1}{\priorneg^2+\priorpos^2} \rankingScore - \frac{2 \priorneg \priorpos}{\priorneg^2 + \priorpos^2}
        \qquad
        \textrm{with}
        \qquad
        \left(\begin{array}{c}
            \itn \\
            \ifp \\
            \ifn \\
            \itp \\
        \end{array}\right)
        = \left(\begin{array}{c}
            2 \priorpos^2 \\
            \priorneg^2+\priorpos^2 \\
            \priorneg^2+\priorpos^2 \\
            2 \priorneg^2 \\
        \end{array}\right)
        \propto
        \left(\begin{array}{c}
            \frac{\priorpos^{2}}{\priorneg^{2}+\priorpos^{2}} \\
            \nicefrac12 \\
            \nicefrac12 \\
            \frac{\priorneg^{2}}{\priorneg^{2}+\priorpos^{2}} \\
        \end{array}\right)
        \point
    \end{equation*}
\end{proof}

\subsubsection{Proof for \cref{thm:multiclass-Cohen-kappa-unsuitable}}

\begin{proof}
    Let us show that the second axiom of \cite{Pierard2025Foundations} is not satisfied. For that, we use the first corollary given for it in \cite{Pierard2025Foundations}. This corollary says that for any $s$, all performances $\aPerformance$ such that $\aPerformance(\randVarSatisfaction=s)=1$ should be either equivalent or incomparable. Let us consider the value $s=0$. The performances $\aPerformance$ such that $\aPerformance(\randVarSatisfaction=0)=1$ are the worst performances. Their accuracy is $\scoreAccuracy(\aPerformance)=0$. Thus, for these performances, Cohen's kappa is given by
    \begin{equation*}
        \scoreCohenKappa(\aPerformance)
        = \frac{
            0 - \sum_{\aClass\in\allClasses} \rateClass \, \priorClass
        }{
            1 - \sum_{\aClass\in\allClasses} \rateClass \, \priorClass
        }
        \point
    \end{equation*}
    When $\numClasses=2$, as we have $\rateneg=\priorpos$ and $\ratepos=\priorneg$, there is a single worst performance when the priors are fixed. But when $\numClasses=2$, there is an infinity of worst performances, even for fixed priors. In this case, $\scoreCohenKappa$ may change from one of the worst performances to another one as this value then depends on the prediction rates. So, it is clearly false to say that all performances $\aPerformance$ such that $\aPerformance(\randVarSatisfaction=s)=1$ are either equivalent or incomparable. As the corollary is not satisfied, the second axiom is not satisfied.
\end{proof}

\subsubsection{Proof for \cref{thm:two-class-Cohen-kappa-generalized}}

\begin{proof}
    We first demonstrate that $\scoreCohenKappa_\randVarImportance$ is monotonically increasing with a ranking score $\rankingScore[\randVarImportance']$. Then, we will show that $\priorpos^2 \paramAllA(\randVarImportance') \paramAllB(\randVarImportance') = \priorneg^2 [1-\paramAllA(\randVarImportance')] [1-\paramAllB(\randVarImportance')]$ and $\paramAllB(\randVarImportance')=\paramAllB(\randVarImportance)$.

    As all ranking scores leading to a common performance ordering $(\paramAllA,\paramAllB)$ are related by strictly increasing transformations, it is enough to establish that, for any given $(\paramAllA,\paramAllB)$, there is one arbitrarily chosen $\randVarImportance$ for which $\scoreCohenKappa_\randVarImportance$ is monotonically increasing with a ranking score $\rankingScore[\randVarImportance']$. We choose the canonical importance
    \begin{align*}
        \itn & = 1-\paramAllA &
        \ifp & = 1-\paramAllB &
        \ifn & = \paramAllB &
        \itp & = \paramAllA 
    \end{align*}
    because this choice simplifies the demonstration (we can use the developments of \cref{sec:expected-value-ratio-scores-as-linear-transformation-of-ranking-score}). We have thus
    \begin{align*}
        \rankingScore(\aPerformance)
        & = \frac{
            (1-\paramAllA) \ptn
            + \paramAllA \ptp
        }{
            (1-\paramAllA) \ptn
            (1-\paramAllB) \pfp
            + \paramAllB \pfn
            + \paramAllA \ptp
        } \\
        & = \frac{
            (1-\paramAllA) \ptn
            + \paramAllA \ptp
        }{
            (1-\paramAllA) \ptn
            (1-\paramAllB) [\priorneg-\ptn]
            + \paramAllB [\priorpos-\ptp]
            + \paramAllA \ptp
        } \\
        & = \frac{
            [1-\paramAllA] \ptn
            + [\paramAllA] \ptp
        }{
            [ \paramAllB - \paramAllA ] \ptn
            + [ \paramAllA - \paramAllB ] \ptp
            + [ (1-\paramAllB) \priorneg + \paramAllB \priorpos ]
        }
    \end{align*}
    and 
    \begin{align*}
        & \rankingScore(\opNoSkillCohen(\aPerformance)) \\
        = & \frac{
            (1-\paramAllA) \priorneg \rateneg 
            + \paramAllA \priorpos \ratepos 
        }{
            (1-\paramAllA) \priorneg \rateneg
            (1-\paramAllB) \priorneg \ratepos
            + \paramAllB \priorpos \rateneg
            + \paramAllA \priorpos \ratepos
        } \\
        = & \frac{
            (1-\paramAllA) \priorneg \rateneg 
            + \paramAllA \priorpos \ratepos 
        }{
            [(1-\paramAllA) \priorneg + \paramAllB \priorpos] \rateneg
            + [(1-\paramAllB) \priorneg + \paramAllA \priorpos] \ratepos
        } \\
        = & \frac{
            (1-\paramAllA) \priorneg [\ptn+\priorpos-\ptp]
            + \paramAllA \priorpos [\ptp+\priorneg-\ptn]
        }{
            [(1-\paramAllA) \priorneg + \paramAllB \priorpos] [\ptn+\priorpos-\ptp]
            + [(1-\paramAllB) \priorneg + \paramAllA \priorpos] [\ptp+\priorneg-\ptn]
        } \\
        = & \frac{
            [ \priorneg - \paramAllA ] \ptn
            + [ \paramAllA - \priorneg ] \ptp
            + [ \priorneg \priorpos ]
        }{
            [ \paramAllB - \paramAllA ] \ptn
            + [ \paramAllA - \paramAllB ] \ptp
            + [ \priorneg \priorpos + \paramAllB \priorpos^2 + (1-\paramAllB) \priorneg^2 ]
        } \\
        = & \frac{
            [ \priorneg - \paramAllA ] \ptn
            + [ \paramAllA - \priorneg ] \ptp
            + [ \priorneg \priorpos ]
        }{
            [ \paramAllB - \paramAllA ] \ptn
            + [ \paramAllA - \paramAllB ] \ptp
            + [ (1-\paramAllB)\priorneg+\paramAllB\priorpos ]
        }
    \end{align*}
    Note that (because we have chosen canonical scores), the denominators or $\rankingScore(\aPerformance)$ and $\rankingScore(\opNoSkillCohen(\aPerformance))$ are the same. 
    Thus,
    \begin{align*}
        \scoreCohenKappa_\randVarImportance(\aPerformance) & = \frac{
            \rankingScore(\aPerformance) - \rankingScore(\opNoSkillCohen(\aPerformance))
        }{
            1 - \rankingScore(\opNoSkillCohen(\aPerformance))
        } \\
        & = \frac{
            \left[
                [1-\paramAllA] \ptn
                + [\paramAllA] \ptp
            \right]
            -
            \left[
                [ \priorneg - \paramAllA ] \ptn
                + [ \paramAllA - \priorneg ] \ptp
                + [ \priorneg \priorpos ]
            \right]
        }{
            \left[
                [ \paramAllB - \paramAllA ] \ptn
                + [ \paramAllA - \paramAllB ] \ptp
                + [ (1-\paramAllB)\priorneg+\paramAllB\priorpos ]
            \right]
            -
            \left[
                [ \priorneg - \paramAllA ] \ptn
                + [ \paramAllA - \priorneg ] \ptp
                + [ \priorneg \priorpos ]
            \right]
        } \\
        & = \frac{
            \priorpos \ptn
            + \priorneg \ptp
            - \priorneg \priorpos
        }{
            [ \paramAllB - \priorneg ] \ptn
            + [ \priorneg - \paramAllB ] \ptp
            + [ (1-\paramAllB)\priorneg+\paramAllB\priorpos - \priorneg \priorpos ]
        } \\
        & = \frac{
            \priorpos \ptn
            + \priorneg \ptp
            - \priorneg \priorpos
        }{
            [ \paramAllB - \priorneg ] \ptn
            + [ \priorneg - \paramAllB ] \ptp
            + [ \paramAllB \priorpos^2 + (1-\paramAllB) \priorneg^2 ]
        }
    \end{align*}
    We now apply the method presented in \cref{sec:expected-value-ratio-scores-as-linear-transformation-of-ranking-score} with
    \begin{align*}
        \coefa & = \priorpos \\
        \coefb & = \priorneg \\
        \coefc & = - \priorneg \priorpos \\
        \coefd & = \paramAllB - \priorneg \\
        \coefe & = \priorneg - \paramAllB \\
        \coeff & = \paramAllB \priorpos^2 + (1-\paramAllB) \priorneg^2
    \end{align*}
    Let us pose
    \begin{align*}
        \lambda_1 & = \paramAllB \priorpos + (1-\paramAllB) \priorneg = \priorneg + \paramAllB (\priorpos-\priorneg) \comma \\
        \lambda_2 & = \paramAllB \priorpos^2 + (1-\paramAllB) \priorneg^2 = \priorneg^2 + \paramAllB (\priorpos-\priorneg) \point
    \end{align*}
    We find (details omitted here since we used Wolfram 14.2.1 for this step):
    \begin{equation*}
        \scoreCohenKappa_\randVarImportance = \frac{\lambda_1}{\lambda_2} \rankingScore[\randVarImportance'] + \frac{\lambda_2-\lambda_1}{\lambda_2}
        \qquad
        \textrm{with}
        \qquad
        \begin{cases}
            \randVarImportance'(\sampleTN) = \paramAllB \frac{\priorpos^2}{\lambda_1} \\
            \randVarImportance'(\sampleFP) = (1-\paramAllB)\frac{\lambda_2}{\lambda_1} \\
            \randVarImportance'(\sampleFN) = \paramAllB\frac{\lambda_2}{\lambda_1} \\
            \randVarImportance'(\sampleTP) = (1-\paramAllB)\frac{\priorneg^2}{\lambda_1} \\
        \end{cases}
    \end{equation*}
    Thus,
    \begin{align*}
        \paramAllA(\randVarImportance')
        & = \frac{
            \randVarImportance'(\sampleTP)
        }{
            \randVarImportance'(\sampleTN) + \randVarImportance'(\sampleTP)
        }
        = \frac{
            (1-\paramAllB) \priorneg^2
        }{
            \paramAllB \priorpos^2 + (1-\paramAllB) \priorneg^2
        }
        & \paramAllB(\randVarImportance')
        & = \frac{
            \randVarImportance'(\sampleFN)
        }{
            \randVarImportance'(\sampleFP) + \randVarImportance'(\sampleFN)
        }
        = \paramAllB
    \end{align*}
    We have $\priorpos^2 \paramAllA(\randVarImportance') \paramAllB(\randVarImportance') = \priorneg^2 [1-\paramAllA(\randVarImportance')] [1-\paramAllB(\randVarImportance')]$.
\end{proof}

\subsubsection{Proof for \cref{thm:two-class-Cohen-weighted-kappa}}

\begin{proof}
    \begin{align*}
        \scoreCohenWeightedKappaDisagreement ( \aPerformance ) 
        & = 1 - \frac{
            \expectedValueSymbol_\aPerformance [\randVarDisagreement]
        }{
            \expectedValueSymbol_{\opNoSkillCohen(\aPerformance)} [\randVarDisagreement]
        } \\
        & = 1 - \frac{
            \vtn \ptn 
            + \vfp \pfp 
            + \vfn \pfn 
            + \vtp \ptp
        }{
            \vtn \priorneg \rateneg 
            + \vfp \priorneg \ratepos
            + \vfn \priorpos \rateneg
            + \vtp \priorpos \ratepos
        } \\
        & = 1 - \frac{
            \vtn \ptn 
            + \vfp \pfp 
            + \vfn \pfn 
            + \vtp \ptp
        }{
            [ \vtn \priorneg + \vfn \priorpos ] \rateneg
            + [ \vfp \priorneg + \vtp \priorpos ] \ratepos
        } \\
        & = 1 - \frac{
            \vtn \ptn 
            + \vfp \pfp 
            + \vfn \pfn 
            + \vtp \ptp
        }{
            [ \vtn \priorneg + \vfn \priorpos ] [\ptn + \pfn]
            + [ \vfp \priorneg + \vtp \priorpos ] [\pfp + \ptp]
        } \\
        & = \frac{
            \expectedValueSymbol_\aPerformance[X]
        }{
            \expectedValueSymbol_\aPerformance[Y]
        }
    \end{align*}
    with
    \begin{equation*}
        \begin{cases}
            X(\sampleTN) 
            = \vtn \priorneg + \vfn \priorpos - \vtn 
            = \priorpos (\vfn-\vtn)  \\
            X(\sampleFP) 
            = \vfp \priorneg + \vtp \priorpos - \vfp 
            = \priorpos (\vtp-\vfp) \\
            X(\sampleFN) 
            = \vtn \priorneg + \vfn \priorpos - \vfn 
            = \priorneg (\vtn-\vfn) \\
            X(\sampleTP) 
            = \vfp \priorneg + \vtp \priorpos - \vtp 
            = \priorneg (\vfp-\vtp) \\
        \end{cases}
    \end{equation*}
    and
    \begin{equation*}
        \begin{cases}
            Y(\sampleTN) = \vtn \priorneg + \vfn \priorpos \\
            Y(\sampleFP) = \vfp \priorneg + \vtp \priorpos \\
            Y(\sampleFN) = \vtn \priorneg + \vfn \priorpos \\
            Y(\sampleTP) = \vfp \priorneg + \vtp \priorpos \\
        \end{cases}
    \end{equation*}
    Let us apply the method presented in \cref{sec:expected-value-ratio-scores-as-linear-transformation-of-ranking-score}. We find
    \begin{equation*}
        \begin{cases}
            \coefa = [\priorpos (\vfn-\vtn)] - [\priorpos (\vtp-\vfp)] \\
            \coefb = [\priorneg (\vfp-\vtp)] - [\priorneg (\vtn-\vfn)] \\
            \coefc = [\priorpos (\vtp-\vfp)] \priorneg + [\priorneg (\vtn-\vfn)] \priorpos \\
            \coefd = [\vtn \priorneg + \vfn \priorpos] - [\vfp \priorneg + \vtp \priorpos] \\
            \coefe = [\vfp \priorneg + \vtp \priorpos] - [\vtn \priorneg + \vfn \priorpos] \\
            \coeff = [\vfp \priorneg + \vtp \priorpos] \priorneg + [\vtn \priorneg + \vfn \priorpos] \priorpos \\
        \end{cases}
    \end{equation*}
    We find (details omitted here since we used Wolfram 14.2.1 for this step):
    \begin{align*}
        \paramAllA(\randVarImportance)
        & = \frac{\itp}{\itn+\itp}
        = \frac{\priorneg \xCohen}{\priorneg \xCohen + \priorpos \yCohen}
        & \paramAllB(\randVarImportance)
        & = \frac{\ifn}{\ifp+\ifn}
        = \frac{\priorneg \yCohen}{\priorneg \yCohen + \priorpos \xCohen}
    \end{align*}
    with
    \begin{align*}
        \xCohen & = \vfp \priorneg + \vtp \priorpos \comma \\
        \yCohen & = \vtn \priorneg + \vfn \priorpos \point
    \end{align*}
    Note that $\xCohen$ is between $\vfp$ and $\vtp$ and that $\yCohen$ is between $\vtn$ and $\vfn$. Thus, when $\randVarDisagreement>0$, we have $\paramAllA(\randVarImportance)\in[0,1]$ and $\paramAllB(\randVarImportance)\in[0,1]$. 
    The same performance ordering $(\paramAllA,\paramAllB)$ is obtained with the ranking scores $\rankingScore$ such that
    \begin{equation*}
        \begin{cases}
            \itn = k_1 \frac{\yCohen}{\priorneg} \\
            \ifp = k_0 \frac{\xCohen}{\priorneg} \\
            \ifn = k_0 \frac{\yCohen}{\priorpos} \\
            \itp = k_1 \frac{\xCohen}{\priorpos} \\
        \end{cases}
        \qquad
        \forall k_0>0, \forall k_1>0
        \point
    \end{equation*}
\end{proof}

\subsubsection{Proof for \cref{coro:two-class-Cohen-weighted-kappa}}

\begin{proof}
    It has already been shown in the proof for \cref{thm:two-class-Cohen-weighted-kappa} that
    \begin{align*}
        \paramAllA(\randVarImportance)
        & = \frac{\itp}{\itn+\itp}
        = \frac{\priorneg \xCohen}{\priorneg \xCohen + \priorpos \yCohen}
        & \paramAllB(\randVarImportance)
        & = \frac{\ifn}{\ifp+\ifn}
        = \frac{\priorneg \yCohen}{\priorneg \yCohen + \priorpos \xCohen}
    \end{align*}
    What remains to proof is that we have always $\priorpos^2 \paramAllA(\randVarImportance) \paramAllB(\randVarImportance) = \priorneg^2 [1-\paramAllA(\randVarImportance)] [1-\paramAllB(\randVarImportance)]$. And it is the case. In other words, all $\scoreCohenWeightedKappaDisagreement$ put on an equal footing all the non-informative performances corresponding to $(\priorneg,\priorpos)$.
\end{proof}

\subsubsection{Supplementary theoretical results}

\begin{proposition}
    The performance ordering corresponding to any given $(\paramAllA,\paramAllB)$ satisfying \cref{eq:curve-gamma-pi-a-b} is induced by all the weighed kappas satisfying $\lambda \, \yCohen = (1-\lambda) \, \xCohen$ with 
    \begin{equation*}
        \lambda
        = \frac{
            \paramAllA \priorpos
        }{
            (1-\paramAllA) \priorneg + \paramAllA \priorpos
        }
        = 1 - \frac{
            \paramAllB \priorpos
        }{
            (1-\paramAllB) \priorneg + \paramAllB \priorpos
        }
        \point
    \end{equation*}
\end{proposition}

\begin{proof}
    On the one hand, we have
    \begin{align*}
            \lambda \, \yCohen = (1-\lambda) \, \xCohen
        \Leftrightarrow & 
            \frac{
                \priorneg \xCohen
            }{
                \priorneg \xCohen + \priorpos \yCohen
            } 
            = \frac{
                \lambda \priorneg
            }{
                (1-\lambda)\priorpos+\lambda \priorneg
            }\\
        \Leftrightarrow &
            \paramAllA 
            = \frac{
                \lambda \priorneg
            }{
                (1-\lambda)\priorpos+\lambda \priorneg
            }\\
        \Leftrightarrow &
            \lambda
            = \frac{
                \paramAllA \priorpos
            }{
                (1-\paramAllA) \priorneg + \paramAllA \priorpos
            }
    \end{align*}
    On the other hand, we have also
    \begin{align*}
            \lambda \, \yCohen = (1-\lambda) \, \xCohen
        \Leftrightarrow & 
            \frac{
                \priorneg \yCohen
            }{
                \priorneg \yCohen + \priorpos \xCohen
            }
            = \frac{
                (1-\lambda) \priorneg
            }{
                \lambda \priorpos + (1-\lambda) \priorneg
            }\\
        \Leftrightarrow &
            \paramAllB 
            = \frac{
                (1-\lambda) \priorneg
            }{
                \lambda \priorpos + (1-\lambda) \priorneg
            }\\
        \Leftrightarrow &
            1 - \lambda
            = \frac{
                \paramAllB \priorpos
            }{
                (1-\paramAllB) \priorneg + \paramAllB \priorpos
            }
    \end{align*}
\end{proof}

\begin{proposition}
    The performance ordering induced by Cohen's unweighted kappa $\scoreCohenKappa$, corresponding to $(\paramAllA,\paramAllB)=(\frac{\priorneg^2}{\priorneg^2+\priorpos^2},\frac{1}{2})$, is induced by his weighed kappas satisfying 
    \begin{equation*}
        \priorneg^2 \vtn - \priorneg \priorpos \vfp + \priorneg \priorpos \vfn - \priorpos^2 \vtp = 0
        \point
    \end{equation*}
\end{proposition}

\begin{proof}
    No matter if we solve 
    $
    \paramAllA
    = \frac{\priorneg \xCohen}{\priorneg \xCohen + \priorpos \yCohen}
    = \frac{\priorneg^2}{\priorneg^2+\priorpos^2}
    $ 
    or 
    $
    \paramAllB
    = \frac{\priorneg \yCohen}{\priorneg \yCohen + \priorpos \xCohen}
    = \frac{1}{2}
    $,
    we find the solution $\priorpos \xCohen = \priorneg \yCohen$. By injecting in this solution the expressions for $\xCohen$ and $\yCohen$, we obtain the announced result.
\end{proof}

\begin{proposition}
    The performance ordering induced by the balanced accuracy $\scoreBalancedAccuracy$, Youden index \cite{Youden1950Index}, true skill statistic \cite{Armistead2013HLWagner}, informedness \cite{Powers2011Evaluation}, Peirce Skill Score \cite{Peirce1884TheNumerical}, Kuipers Skill Score, and determinant of the (normalized) confusion matrix \cite{Foulle2025Mathematical}, corresponding to $(\paramAllA,\paramAllB)=(\priorneg,\priorneg)$, is induced by the weighed kappas satisfying 
    \begin{equation*}
        \priorneg \vtn - \priorneg \vfp + \priorpos \vfn - \priorpos \vtp = 0
        \point
    \end{equation*}
\end{proposition}

\begin{proof}
    No matter if we solve 
    $
    \paramAllA
    = \frac{\priorneg \xCohen}{\priorneg \xCohen + \priorpos \yCohen}
    = \priorneg
    $ 
    or 
    $
    \paramAllB
    = \frac{\priorneg \yCohen}{\priorneg \yCohen + \priorpos \xCohen}
    = \priorneg
    $,
    we find the solution $\xCohen = \yCohen$. By injecting in this solution the expressions for $\xCohen$ and $\yCohen$, we obtain the announced result.
\end{proof}

\begin{proposition}
    The performance ordering induced by the negative predictive value $\scoreNPV$, its standardized version $\scoreSNPV$ \cite{Heston2011Standardizing}, and the opposite of the negative likelihood ratio, corresponding to $(\paramAllA,\paramAllB)=(0,1)$, is induced by the weighed kappas satisfying 
    \begin{equation*}
        \vfp = \vtp = 0
        \point
    \end{equation*}
\end{proposition}

\begin{proof}
    No matter if we solve 
    $
    \paramAllA
    = \frac{\priorneg \xCohen}{\priorneg \xCohen + \priorpos \yCohen}
    = 0
    $ 
    or 
    $
    \paramAllB
    = \frac{\priorneg \yCohen}{\priorneg \yCohen + \priorpos \xCohen}
    = 1
    $,
    we find the solution $\xCohen = 0$. Given the positivity of $\randVarDisagreement$, we obtain the announced result.
\end{proof}

\begin{proposition}
    The performance ordering induced by the positive predictive value $\scorePPV$, standardized positive predictive value $\scoreSPPV$ \cite{Heston2011Standardizing}, and positive likelihood ratio, corresponding to $(\paramAllA,\paramAllB)=(1,0)$, is induced by the weighed kappas satisfying 
    \begin{equation*}
        \vtn = \vfn
        \point
    \end{equation*}
\end{proposition}

\begin{proof}
    No matter if we solve 
    $
    \paramAllA
    = \frac{\priorneg \xCohen}{\priorneg \xCohen + \priorpos \yCohen}
    = 1
    $ 
    or 
    $
    \paramAllB
    = \frac{\priorneg \yCohen}{\priorneg \yCohen + \priorpos \xCohen}
    = 0
    $,
    we find the solution $\yCohen = 0$. Given the positivity of $\randVarDisagreement$, we obtain the announced result.
\end{proof}

\subsection{Supplementary Material About \cref{sec:our-skill-scores}}

\subsubsection{Visualizing our skill scores $\ourSkillScoreToReplaceAccuracy$, $\ourSkillScoreToReplaceBalancedAccuracy$, 
$\ourSkillScoreToReplaceCohenAndGilbert$, and $\ourSkillScoreToReplaceIoUAndFOne$ in ROC}

\begin{figure*}
    \centering
    \subfloat[
        $\ourSkillScoreToReplaceAccuracy$ (see \cref{def:ourSkillScoreToReplaceAccuracy}) induces the same performance ordering as the accuracy, Bennett's $S$~\cite{Bennett1954Communications}, and as the score of Brennan and Prediger~\cite{Brennan1981Coefficient}.
    ]{
        \begin{centering}
            \includegraphics[width=0.19\linewidth]{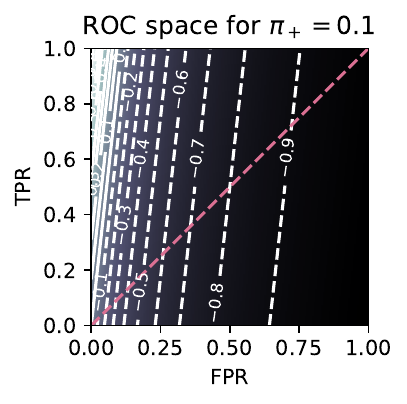}
            \hfill
            \includegraphics[width=0.19\linewidth]{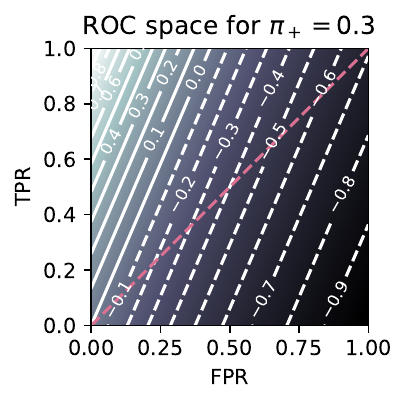}
            \hfill
            \includegraphics[width=0.19\linewidth]{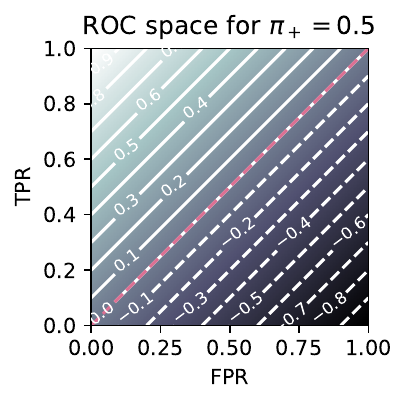}
            \hfill
            \includegraphics[width=0.19\linewidth]{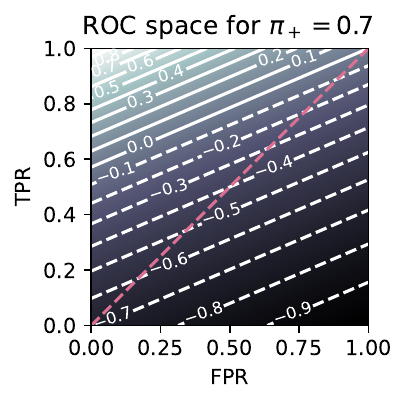}
            \hfill
            \includegraphics[width=0.19\linewidth]{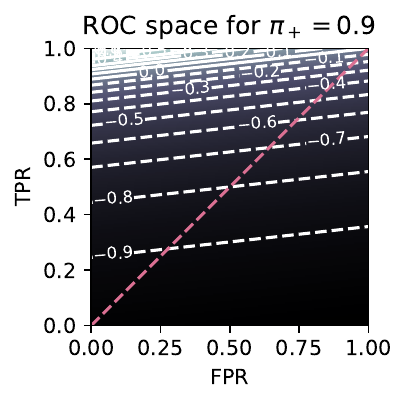}
        \par\end{centering}
    }
    
    \subfloat[
        $\ourSkillScoreToReplaceBalancedAccuracy$ (see \cref{def:ourSkillScoreToReplaceBalancedAccuracy}) induces the same performance ordering as the balanced accuracy.
    ]{
        \begin{centering}
            \includegraphics[width=0.19\linewidth]{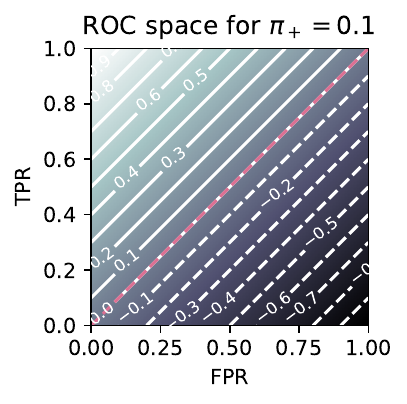}
            \hfill
            \includegraphics[width=0.19\linewidth]{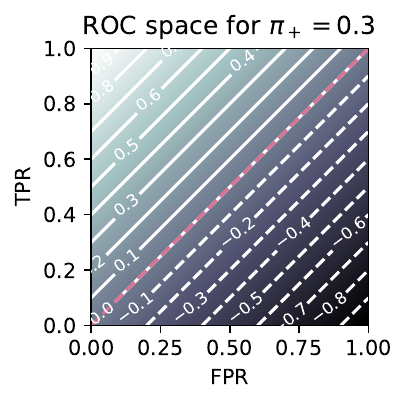}
            \hfill
            \includegraphics[width=0.19\linewidth]{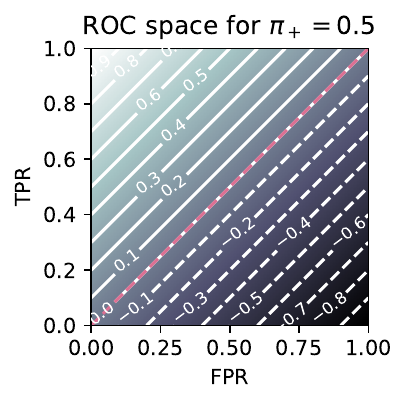}
            \hfill
            \includegraphics[width=0.19\linewidth]{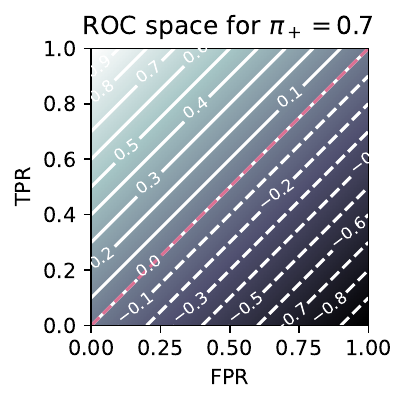}
            \hfill
            \includegraphics[width=0.19\linewidth]{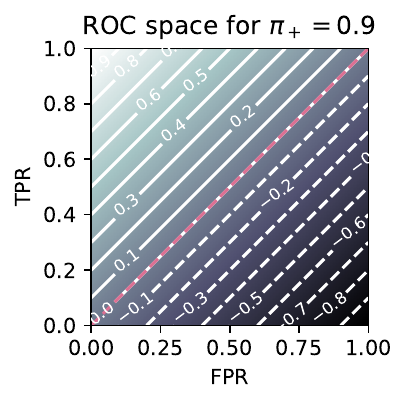}
        \par\end{centering}
    }
    
    \subfloat[
        $\ourSkillScoreToReplaceCohenAndGilbert$ (see \cref{def:ourSkillScoreToReplaceCohenAndGilbert}) induces the same performance ordering as Cohen's kappa \cite{Cohen1960ACoefficient} and Gilbert skill score \cite{Gilbert1884Finley} in the particular case of two classes.
    ]{
        \begin{centering}
            \includegraphics[width=0.19\linewidth]{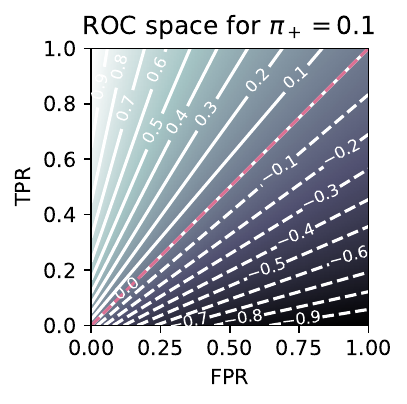}
            \hfill
            \includegraphics[width=0.19\linewidth]{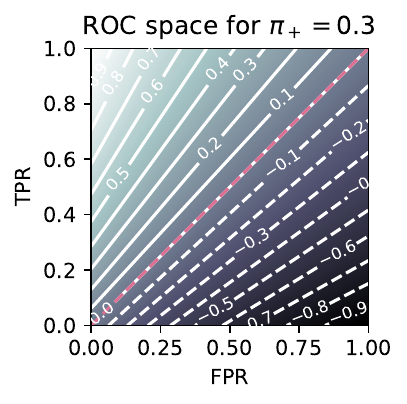}
            \hfill
            \includegraphics[width=0.19\linewidth]{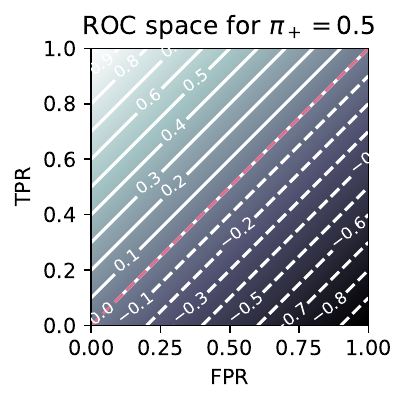}
            \hfill
            \includegraphics[width=0.19\linewidth]{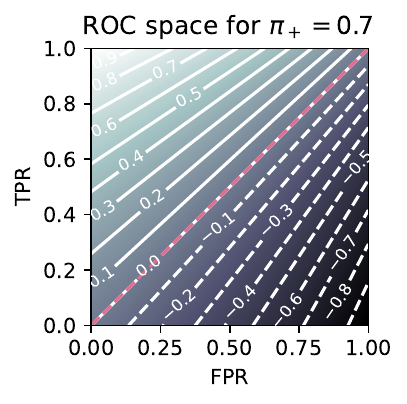}
            \hfill
            \includegraphics[width=0.19\linewidth]{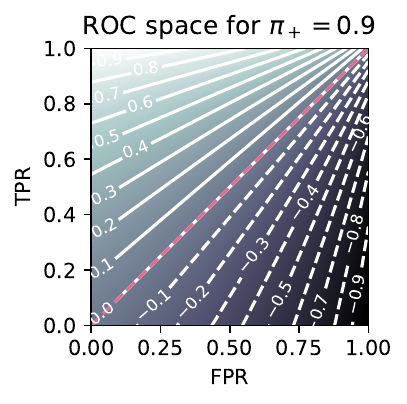}
        \par\end{centering}
    }
    
    \subfloat[
        $\ourSkillScoreToReplaceIoUAndFOne$ (see \cref{def:ourSkillScoreToReplaceIoUAndFOne}) induces the same performance ordering as the intersection-over-union $\scoreIoU$ \cite{Jaccard1908Nouvelles} and as the F-score $\scoreFOne$ \cite{vanRijsbergen1979Information}.
    ]{
        \begin{centering}
            \includegraphics[width=0.19\linewidth]{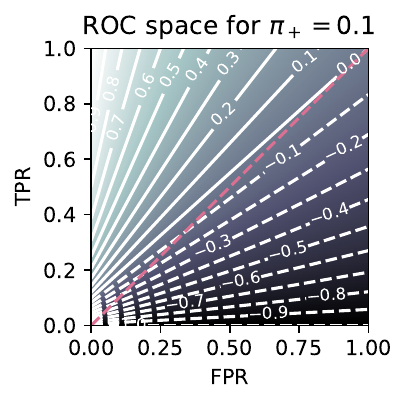}
            \hfill
            \includegraphics[width=0.19\linewidth]{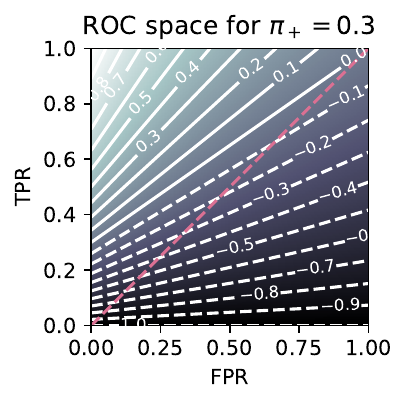}
            \hfill
            \includegraphics[width=0.19\linewidth]{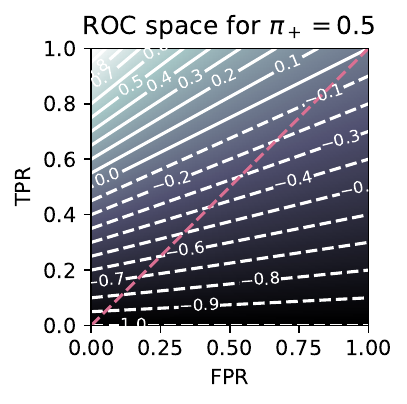}
            \hfill
            \includegraphics[width=0.19\linewidth]{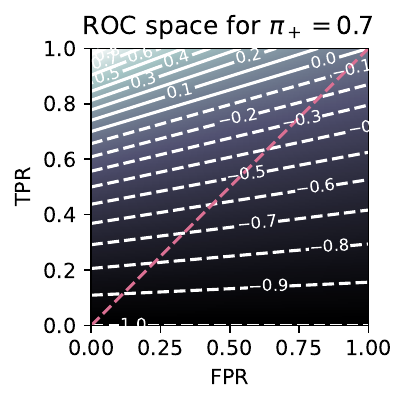}
            \hfill
            \includegraphics[width=0.19\linewidth]{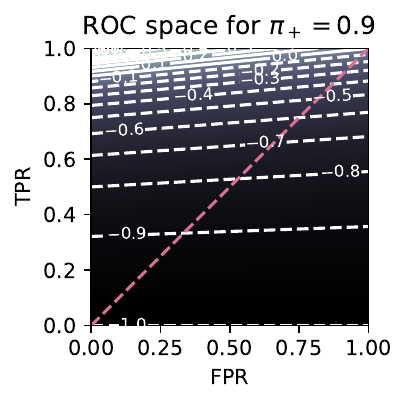}
        \par\end{centering}
    }

    \caption{
        Visualization of four particular skill scores in the ROC space in the particular case of two classes, for different priors. Their values are shown in false colors and the performance orderings induced by them are depicted with isometrics~\cite{Flach2003TheGeometry}.
        \label{fig:visualizing-four-skill-scores-in-roc}
    }

\end{figure*}

Our skill scores $\ourSkillScoreToReplaceAccuracy$, $\ourSkillScoreToReplaceBalancedAccuracy$, 
$\ourSkillScoreToReplaceCohenAndGilbert$, and $\ourSkillScoreToReplaceIoUAndFOne$ are depicted in \cref{fig:visualizing-four-skill-scores-in-roc}.

\subsubsection{Other expressions for $\skillScore$}

\begin{figure*}
    \centering
    \includegraphics[scale=0.44]{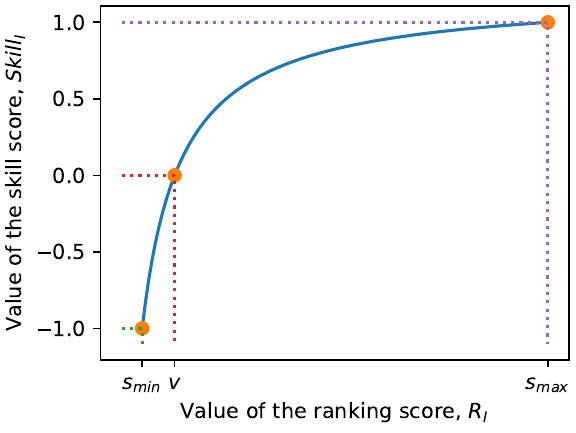}
    \includegraphics[scale=0.44]{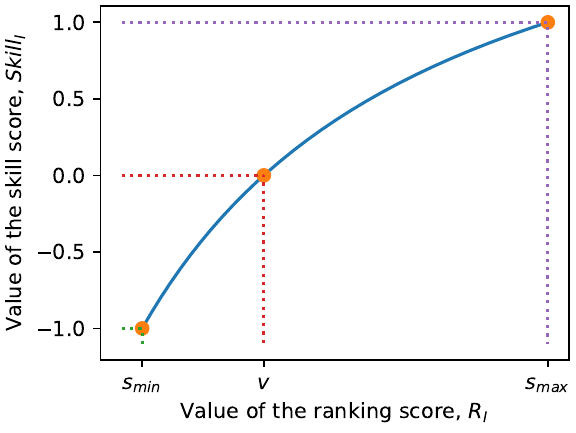}
    \includegraphics[scale=0.44]{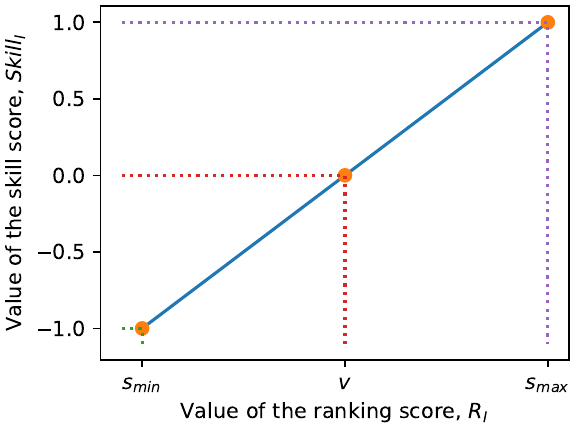}
    \includegraphics[scale=0.44]{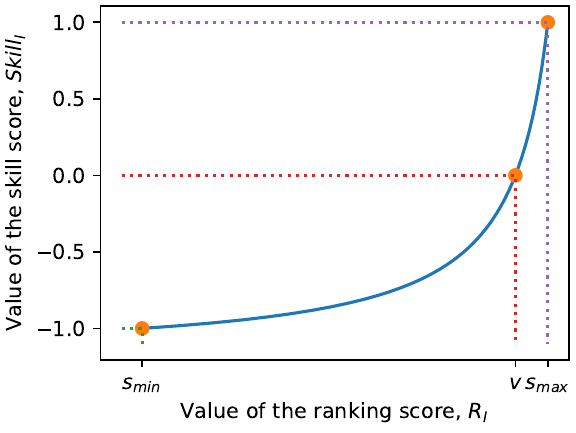}
    \caption{
        Our three-point correction (\ie the relationship between the ranking scores and our skill scores) depends on the reference value $\referenceValue$, which itself usually depend on the application-specific preferences $\randVarImportance$. It should be underlined that, to the contrary of Cohen's mechanism \cite{Cohen1960ACoefficient}, our correction never changes with the performance on which the scores are applied.
    }
    \label{fig:correction}
\end{figure*}

In the main text (\cref{eq:our-3-points-correction}), we have defined our skill score as
\begin{align}
    \skillScore(\aPerformance) & = \frac{
        ( s_{max} - \referenceValue ) ( \rankingScore(\aPerformance) - s_{min} ) - ( \referenceValue - s_{min} ) ( s_{max} - \rankingScore(\aPerformance) )
    }{
        ( s_{max} - \referenceValue ) ( \rankingScore(\aPerformance) - s_{min} ) + ( \referenceValue - s_{min} ) ( s_{max} - \rankingScore(\aPerformance) )
    } \nonumber \\
    & = 2 \frac{
        ( s_{max} - \referenceValue ) ( \rankingScore(\aPerformance) - s_{min} )
    }{
        ( s_{max} - \referenceValue ) ( \rankingScore(\aPerformance) - s_{min} ) + ( \referenceValue - s_{min} ) ( s_{max} - \rankingScore(\aPerformance) )
     } - 1
     \label{eq:our-3-points-correction-bis}
\end{align}
with the reference value $\referenceValue = \max_{\aPerformance' \in \allTrivialPerformances} \rankingScore(\aPerformance')$. 
As can be seen on \cref{fig:correction}, the larger this reference value is, the more the correction curve sinks. %
In other words, $\frac{\partial \skillScore}{\partial \referenceValue}<0$. 
Therefore, one can also use the following formula:
\begin{align*}
    \skillScore(\aPerformance) & = \min_{\aPerformance' \in \allTrivialPerformances} \frac{
        ( s_{max} - \rankingScore(\aPerformance') ) ( \rankingScore(\aPerformance) - s_{min} ) - ( \rankingScore(\aPerformance') - s_{min} ) ( s_{max} - \rankingScore(\aPerformance) )
    }{
        ( s_{max} - \rankingScore(\aPerformance') ) ( \rankingScore(\aPerformance) - s_{min} ) + ( \rankingScore(\aPerformance') - s_{min} ) ( s_{max} - \rankingScore(\aPerformance) )
    } \\
    & = 2 \min_{\aPerformance' \in \allTrivialPerformances} \frac{
        ( s_{max} - \rankingScore(\aPerformance') ) ( \rankingScore(\aPerformance) - s_{min} )
    }{
        ( s_{max} - \rankingScore(\aPerformance') ) ( \rankingScore(\aPerformance) - s_{min} ) + ( \rankingScore(\aPerformance') - s_{min} ) ( s_{max} - \rankingScore(\aPerformance) )
     } - 1
\end{align*}
In the particular case of a binary satisfaction, we have thus
\begin{equation}
    \skillScore(\aPerformance) = 2 \frac{
        ( 1 - \referenceValue ) \rankingScore(\aPerformance)
    }{
        ( 1 - \referenceValue ) \rankingScore(\aPerformance) + \referenceValue ( 1 - \rankingScore(\aPerformance) )
     } - 1
     = 2 \min_{\aPerformance' \in \allTrivialPerformances} \frac{
        ( 1 - \rankingScore(\aPerformance') ) \rankingScore(\aPerformance)
    }{
        ( 1 - \rankingScore(\aPerformance') ) \rankingScore(\aPerformance) + \rankingScore(\aPerformance') ( 1 - \rankingScore(\aPerformance) )
     } - 1
     \point
\end{equation}
And, in the particular case of classifications with the binary satisfaction $\randVarSatisfaction=1\Leftrightarrow\randVarGroundtruthClass=\randVarPredictedClass$ and $\allTrivialPerformances=\allNonInformativeFixedClassPriorsPerfomances$,
\begin{equation}
    \skillScore(\aPerformance) = 2 \min_{\aClass \in \allClasses} \frac{
        ( 1 - \rankingScore(\performanceOfClassifierAlwaysPredictingClass) ) \rankingScore(\aPerformance)
    }{
        ( 1 - \rankingScore(\performanceOfClassifierAlwaysPredictingClass) ) \rankingScore(\aPerformance) + \rankingScore(\performanceOfClassifierAlwaysPredictingClass) ( 1 - \rankingScore(\aPerformance) )
     } - 1
     \point
    \label{eq:our-3-points-correction-for-classification}
\end{equation}
This can be more concisely rewritten as
\begin{equation}
    \skillScore = \min_{\aClass \in \allClasses} \skillScore^{(\aClass)}
    \quad
    \textrm{with}
    \quad
    \skillScore^{(\aClass)} = 2 \frac{
        ( 1 - \referenceValue^{(\aClass)} ) \rankingScore
    }{
        ( 1 - \referenceValue^{(\aClass)} ) \rankingScore + \referenceValue^{(\aClass)} ( 1 - \rankingScore )
    } - 1
    \quad
    \textrm{and}
    \quad
    \referenceValue^{(\aClass)} = \rankingScore(\performanceOfClassifierAlwaysPredictingClass)
    \point
    \label{eq:our-3-points-correction-for-classification-bis}
\end{equation}
Here, $\referenceValue^{(\aClass)}$ can be interpreted as the reference value regarding class $\aClass$ and $\skillScore^{(\aClass)}$ as the skill with respect to the same class. These can be derived rigorously simply by considering $\allTrivialPerformances=\{\performanceOfClassifierAlwaysPredictingClass\}$.

\subsubsection{Proof for \cref{thm:skill-scores-vs-ranking-scores}}

\begin{proof}
    Let us put aside the pathological cases and thus consider that
    \begin{equation*}
        s_{min} < \rankingScore < s_{max}
        \comma
    \end{equation*}
    and
    \begin{equation*}
        s_{min} < \referenceValue < s_{max}
        \point
    \end{equation*}
    Let us pose
    \begin{align*}
        x & = ( s_{max} - \referenceValue ) ( \rankingScore - s_{min} ) > 0
        \comma \\
        y & = ( \referenceValue - s_{min} ) ( s_{max} - \rankingScore ) > 0
        \point
    \end{align*}
    By definition of our skill scores, we have
    \begin{equation*}
        \skillScore
        = \frac{
            ( s_{max} - \referenceValue ) ( \rankingScore - s_{min} ) - ( \referenceValue - s_{min} ) ( s_{max} - \rankingScore )
        }{
            ( s_{max} - \referenceValue ) ( \rankingScore - s_{min} ) + ( \referenceValue - s_{min} ) ( s_{max} - \rankingScore )
        }
        = \frac{
            x - y
        }{
            x + y
        }
    \end{equation*}
    Thus,
    \begin{align*}
        \frac{\partial \skillScore}{\partial \rankingScore}
        & = \frac{
            \frac{\partial}{\partial \rankingScore} ( x - y ) ( x + y )
            - \frac{\partial}{\partial \rankingScore} ( x + y ) ( x - y )
        }{
            ( x + y )^2
        } \\
        & = \frac{
            ( s_{max} - s_{min} ) ( x + y )
            - ( s_{min} + s_{max} - 2 \referenceValue ) ( x - y )
        }{
            ( x + y )^2
        } \\
        & = \frac{
            2 ( \referenceValue - s_{min} ) x + 2 ( s_{max} - \referenceValue ) y
        }{
            ( x + y )^2
        } \\
        & > 0
    \end{align*}
    as $\referenceValue - s_{min} > 0$, $x>0$,  $s_{max} - \referenceValue > 0$, $y>0$, and $x + y > 0$.
\end{proof}

\subsubsection{Proof for \cref{thm:unique-skill-score}}

\begin{proof}
    Let us consider any performance $\aPerformance^*$ such that
    \begin{equation*}
        \rankingScore(\aPerformance^*) = \referenceValue = \max_{\aPerformance \in \allTrivialPerformances} \rankingScore(\aPerformance)
        \point    
    \end{equation*}
    With a binary satisfaction, the ranking scores become
    \begin{equation*}
        \rankingScore
        = \frac{ok}{ok+ko}
        \qquad
        \textrm{with}
        \qquad
        \begin{cases}
            ko(\aPerformance) & = \expectedValueSymbol_\aPerformance[(1-\randVarSatisfaction)\randVarImportance] = \sum_{\aSample\in\randVarSatisfaction^{-1}(0)} \aPerformance(\{\aSample\}) \randVarImportance(\aSample)\\
            ok(\aPerformance) & = \expectedValueSymbol_\aPerformance[\randVarSatisfaction\randVarImportance] = \sum_{\aSample\in\randVarSatisfaction^{-1}(1)} \aPerformance(\{\aSample\}) \randVarImportance(\aSample)
        \end{cases}
    \end{equation*}
    and our skill scores become
    \begin{align}
        \skillScore(\aPerformance)
        & = \frac{
            ( 1 - \referenceValue ) \rankingScore(\aPerformance) - \referenceValue ( 1 - \rankingScore(\aPerformance) )
        }{
            ( 1 - \referenceValue ) \rankingScore(\aPerformance) + \referenceValue ( 1 - \rankingScore(\aPerformance) )
        } \nonumber \\
        & = \frac{
            ( 1 - \rankingScore(\aPerformance^*) ) \rankingScore(\aPerformance) - \rankingScore(\aPerformance^*) ( 1 - \rankingScore(\aPerformance) )
        }{
            ( 1 - \rankingScore(\aPerformance^*)) \rankingScore(\aPerformance) + \rankingScore(\aPerformance^*) ( 1 - \rankingScore(\aPerformance) )
        } \nonumber \\
        & = \frac{
            ( 1 - \frac{ok(\aPerformance^*)}{ok(\aPerformance^*)+ko(\aPerformance^*)} ) \frac{ok(\aPerformance)}{ok(\aPerformance)+ko(\aPerformance)} - \frac{ok(\aPerformance^*)}{ok(\aPerformance^*)+ko(\aPerformance^*)} ( 1 - \frac{ok(\aPerformance)}{ok(\aPerformance)+ko(\aPerformance)} )
        }{
            ( 1 - \frac{ok(\aPerformance^*)}{ok(\aPerformance^*)+ko(\aPerformance^*)}) \frac{ok(\aPerformance)}{ok(\aPerformance)+ko(\aPerformance)} + \frac{ok(\aPerformance^*)}{ok(\aPerformance^*)+ko(\aPerformance^*)} ( 1 - \frac{ok(\aPerformance)}{ok(\aPerformance)+ko(\aPerformance)} )
        } \nonumber \\
        & = \frac{
            \frac{ko(\aPerformance^*)}{ok(\aPerformance^*)+ko(\aPerformance^*)} \frac{ok(\aPerformance)}{ok(\aPerformance)+ko(\aPerformance)} - \frac{ok(\aPerformance^*)}{ok(\aPerformance^*)+ko(\aPerformance^*)} \frac{ko(\aPerformance)}{ok(\aPerformance)+ko(\aPerformance)}
        }{
            \frac{ko(\aPerformance^*)}{ok(\aPerformance^*)+ko(\aPerformance^*)} \frac{ok(\aPerformance)}{ok(\aPerformance)+ko(\aPerformance)} + \frac{ok(\aPerformance^*)}{ok(\aPerformance^*)+ko(\aPerformance^*)} \frac{ko(\aPerformance)}{ok(\aPerformance)+ko(\aPerformance)}
        } \nonumber \\
        & = \frac{
            ko(\aPerformance^*) ok(\aPerformance) - ok(\aPerformance^*) ko(\aPerformance)
        }{
            ko(\aPerformance^*) ok(\aPerformance) + ok(\aPerformance^*) ko(\aPerformance)
        } \label{eq:skill-score-value-binary-satisfaction-ok-ko}
    \end{align}
    For any $\randVarImportance$ corresponding to some given $\pointInSatisfyingSimplex$ and $\pointInUnsatisfyingSimplex$, there exists some $c(\randVarImportance)\in(0,1)$ such that $\randVarImportance(\aSample)=(1-c(\randVarImportance))\pointInUnsatisfyingSimplex_\aSample(\randVarImportance)$ for all unsatisfying samples and $\randVarImportance(\aSample)=c(\randVarImportance)\pointInSatisfyingSimplex_\aSample(\randVarImportance)$ for all satisfying samples. Thus,
    \begin{align*}
        ko & 
        = \expectedValueSymbol_\aPerformance[(1-\randVarSatisfaction)\randVarImportance] 
        = \sum_{\aSample\in\randVarSatisfaction^{-1}(0)} \aPerformance(\{\aSample\}) \randVarImportance(\aSample)
        = \sum_{\aSample\in\randVarSatisfaction^{-1}(0)} \aPerformance(\{\aSample\}) (1-c(\randVarImportance))\pointInUnsatisfyingSimplex_\aSample(\randVarImportance)
        = (1-c(\randVarImportance)) \sum_{\aSample\in\randVarSatisfaction^{-1}(0)} \aPerformance(\{\aSample\}) \pointInUnsatisfyingSimplex_\aSample(\randVarImportance)\\
        ok & 
        = \expectedValueSymbol_\aPerformance[\randVarSatisfaction\randVarImportance] 
        = \sum_{\aSample\in\randVarSatisfaction^{-1}(1)} \aPerformance(\{\aSample\}) \randVarImportance(\aSample)
        = \sum_{\aSample\in\randVarSatisfaction^{-1}(1)} \aPerformance(\{\aSample\}) c(\randVarImportance)\pointInSatisfyingSimplex_\aSample(\randVarImportance)
        = c(\randVarImportance) \sum_{\aSample\in\randVarSatisfaction^{-1}(1)} \aPerformance(\{\aSample\}) \pointInSatisfyingSimplex_\aSample(\randVarImportance)
    \end{align*}
    Obviously, both $ok(\aPerformance^*)$ and $ok(\aPerformance)$ are proportional to $c(\randVarImportance)$, and both $ko(\aPerformance^*)$ and $ko(\aPerformance)$ are proportional to $1-c(\randVarImportance)$. Therefore, all terms in the numerator and denominator of \cref{eq:skill-score-value-binary-satisfaction-ok-ko} are proportional to $c(\randVarImportance)(1-c(\randVarImportance))$, and the value of $\skillScore(\aPerformance)$ does not depend on $c(\randVarImportance)$.
\end{proof}

\subsubsection{Proof for \cref{thm:per-class-no-skill}}

\begin{proof}
    First, let us consider some class $\aClass$ and the classifier predicting always this class as the only trivial method, \ie $\allTrivialPerformances=\{\performanceOfClassifierAlwaysPredictingClass\}$. In this case, the reference value is $\referenceValue^{(\aClass)} = \max_{\aPerformance\in\allTrivialPerformances} \rankingScore(\aPerformance) = \rankingScore(\performanceOfClassifierAlwaysPredictingClass)$ and $\aPerformance$ is no-skill with respect to the class $\aClass$ when $\skillScore(\aPerformance)=0 \Leftrightarrow \rankingScore(\aPerformance)=\referenceValue^{(c)} \Leftrightarrow \rankingScore(\aPerformance)=\rankingScore(\performanceOfClassifierAlwaysPredictingClass)$.

    Then, let us consider $\allTrivialPerformances=\allNonInformativeFixedClassPriorsPerfomances$. The reference value is $\referenceValue = \max_{\aPerformance\in\allTrivialPerformances} \rankingScore(\aPerformance) = \max_{\aClass' \in \allClasses} \rankingScore(\performanceOfClassifierAlwaysPredictingClass[\aClass'])$. For some given importances $\randVarImportance$, there exists always at least one class $\aClass$ such that $\rankingScore(\performanceOfClassifierAlwaysPredictingClass)\ge \rankingScore(\performanceOfClassifierAlwaysPredictingClass[\aClass']) \, \forall\aClass'\in\allClasses$. We have $\referenceValue=\rankingScore(\performanceOfClassifierAlwaysPredictingClass)$ and thus $\aPerformance$ is no-skill if and only if $\skillScore(\aPerformance)=0 \Leftrightarrow \rankingScore(\aPerformance)=\referenceValue \Leftrightarrow \rankingScore(\aPerformance)=\rankingScore(\performanceOfClassifierAlwaysPredictingClass)$. So, there exists always a class $\aClass$ such that $\aPerformance$ no-skill with respect to it.
\end{proof}

\subsubsection{Proof for \cref{def:ourSkillScoreToReplaceAccuracy}}

\begin{proof}
    In order to determine the skill score for which the same importance is given to all erroneous outcomes ($\randVarSatisfaction^{-1}(0)$) and to all correct outcomes  ($\randVarSatisfaction^{-1}(1)$), we can correct any arbitrarily chosen ranking score that gives the same importance to all erroneous outcomes as well as to all correct outcomes. The accuracy $\scoreAccuracy$ is one of them. With $\rankingScore=\scoreAccuracy$, the reference value for class $\aClass$ is $\referenceValue^{(\aClass)}=\scoreAccuracy(\performanceOfClassifierAlwaysPredictingClass)=\priorClass$. Injecting it into \cref{eq:our-3-points-correction-for-classification}, we found
    \begin{equation*}
    \skillScore = 2 \min_{\aClass \in \allClasses} \frac{
        ( 1 - \priorClass ) \scoreAccuracy
    }{
        ( 1 - \priorClass ) \scoreAccuracy + \priorClass ( 1 - \scoreAccuracy )
     } - 1
     \point
    \end{equation*}
\end{proof}
Alternatively, we can also write
\begin{equation}
    \skillScore = \frac{
        ( 1 - \pi_{max} ) \scoreAccuracy - \pi_{max} ( 1 - \scoreAccuracy )
    }{
        ( 1 - \pi_{max} ) \scoreAccuracy + \pi_{max} ( 1 - \scoreAccuracy )
    }
    \qquad
    \textrm{with}
    \qquad
    \pi_{max} = \max_{\aClass \in \allClasses} \priorClass
    \point
\end{equation}

\subsubsection{Proof for \cref{def:ourSkillScoreToReplaceBalancedAccuracy}}

\begin{proof}
    The ranking score for which the importance is inversely proportional to the class priors is the balanced accuracy $\scoreBalancedAccuracy$. With $\rankingScore=\scoreBalancedAccuracy$, the reference value is $\referenceValue=\frac{1}{\numClasses}$. Injecting it into \cref{eq:our-3-points-correction-bis}, we have
    \begin{equation*}
        \skillScore
        = 2 \frac{
            ( 1 - \referenceValue ) \rankingScore
        }{
            ( 1 - \referenceValue ) \rankingScore + \referenceValue ( 1 - \rankingScore )
         } - 1
         = 2 \frac{
            ( 1 - \frac{1}{\numClasses} ) \scoreBalancedAccuracy
        }{
            ( 1 - \frac{1}{\numClasses} ) \scoreBalancedAccuracy + \frac{1}{\numClasses} ( 1 - \scoreBalancedAccuracy )
         } - 1
         = 2 \frac{
            ( \numClasses - 1 ) \scoreBalancedAccuracy
        }{
            ( \numClasses - 2 ) \scoreBalancedAccuracy + 1
         } - 1
         \point
    \end{equation*}
\end{proof}

\subsubsection{Proof for \cref{def:ourSkillScoreToReplaceCohenAndGilbert}}

\begin{proof}
    In order to determine the skill score for which the same importance is given to all erroneous outcomes and that put all non-informative performances corresponding to some given class priors on an equal footing, we can correct any of the ranking scores given in \cref{thm:our-kappa-like-ranking-scores}. Let us take $k_0 = k_1 = 1$. We have $\randVarImportance((\theGroundtruthClass,\thePredictedClass))=1 \, \forall \theGroundtruthClass \ne \thePredictedClass$ and $\randVarImportance((\aClass,\aClass))= \frac{1 - \priorClass}{\priorClass} \, \forall \aClass\in\allClasses$. In order to use \cref{eq:skill-score-value-binary-satisfaction-ok-ko}, we have first to compute:
    \begin{align*}
        ko(\aPerformance) & 
        = \expectedValueSymbol_\aPerformance[(1-\randVarSatisfaction)\randVarImportance] 
        = \sum_{\aSample\in\randVarSatisfaction^{-1}(0)} \aPerformance(\{\aSample\}) \randVarImportance(\aSample)
        = \sum_{\begin{array}{c}\theGroundtruthClass, \thePredictedClass\in\allClasses \\ \theGroundtruthClass\ne\thePredictedClass\end{array}} \aPerformance(\{(\theGroundtruthClass,\thePredictedClass)\}) \randVarImportance((\theGroundtruthClass,\thePredictedClass))
        = \sum_{\begin{array}{c}\theGroundtruthClass, \thePredictedClass\in\allClasses \\ \theGroundtruthClass\ne\thePredictedClass\end{array}} \aPerformance(\{(\theGroundtruthClass,\thePredictedClass)\})
        = 1 - \scoreAccuracy \\
        ok(\aPerformance) & 
        = \expectedValueSymbol_\aPerformance[\randVarSatisfaction\randVarImportance] 
        = \sum_{\aSample\in\randVarSatisfaction^{-1}(1)} \aPerformance(\{\aSample\}) \randVarImportance(\aSample)
        = \sum_{\aClass \in \allClasses} \aPerformance(\{(\aClass,\aClass)\}) \randVarImportance((\aClass,\aClass)) 
        = \sum_{\aClass \in \allClasses} \aPerformance(\{(\aClass,\aClass)\}) \frac{1 - \priorClass}{\priorClass}
    \end{align*}
    For any non-informative performance $\aPerformance^*$, $\aPerformance^*(\{(\aClass,\aClass)\}) = \priorClass \rateClass$. Thus,
    \begin{equation*}
        ko(\aPerformance^*)
        = 1 - \scoreAccuracy(\aPerformance^*)
        = 1 - \sum_{\aClass\in\allClasses} \aPerformance^*(\{(\aClass,\aClass)\})
        = 1 - \sum_{\aClass\in\allClasses} \priorClass \rateClass
    \end{equation*}
    and
    \begin{equation*}
        ok(\aPerformance^*) 
        = \sum_{\aClass \in \allClasses} \aPerformance^*(\{(\aClass,\aClass)\}) \frac{1 - \priorClass}{\priorClass} 
        = \sum_{\aClass \in \allClasses} \rateClass (1 - \priorClass)
        = \sum_{\aClass \in \allClasses} \rateClass - \sum_{\aClass \in \allClasses} \rateClass \priorClass
        = 1 - \sum_{\aClass \in \allClasses} \rateClass \priorClass
        \point
    \end{equation*}
    As $ko(\aPerformance^*)=ok(\aPerformance^*)$, \cref{eq:skill-score-value-binary-satisfaction-ok-ko} becomes
    \begin{align*}
        \skillScore(\aPerformance)
        & = \frac{
            ko(\aPerformance^*) ok(\aPerformance) - ok(\aPerformance^*) ko(\aPerformance)
        }{
            ko(\aPerformance^*) ok(\aPerformance) + ok(\aPerformance^*) ko(\aPerformance)
        } \\
        & = \frac{
            ok(\aPerformance) - ko(\aPerformance)
        }{
            ok(\aPerformance) + ko(\aPerformance)
        } \\ 
        & = \frac{
            \sum_{\aClass \in \allClasses} \aPerformance(\{(\aClass,\aClass)\}) \frac{1 - \priorClass}{\priorClass} - (1 - \scoreAccuracy(\aPerformance))
        }{
            \sum_{\aClass \in \allClasses} \aPerformance(\{(\aClass,\aClass)\}) \frac{1 - \priorClass}{\priorClass} + (1 - \scoreAccuracy(\aPerformance))
        } \\
        & = \frac{
            \sum_{\aClass \in \allClasses} \aPerformance(\{(\aClass,\aClass)\}) \frac{1}{\priorClass} - \sum_{\aClass \in \allClasses} \aPerformance(\{(\aClass,\aClass)\}) - (1 - \scoreAccuracy(\aPerformance))
        }{
            \sum_{\aClass \in \allClasses} \aPerformance(\{(\aClass,\aClass)\}) \frac{1}{\priorClass} - \sum_{\aClass \in \allClasses} \aPerformance(\{(\aClass,\aClass)\}) + (1 - \scoreAccuracy(\aPerformance))
        } \\
        & = \frac{
            \sum_{\aClass \in \allClasses} \scoreRecallClass(\aPerformance) - \scoreAccuracy(\aPerformance) - (1 - \scoreAccuracy(\aPerformance))
        }{
            \sum_{\aClass \in \allClasses} \scoreRecallClass(\aPerformance) - \scoreAccuracy(\aPerformance) + (1 - \scoreAccuracy(\aPerformance))
        } \\
        & = \frac{
            \numClasses \scoreBalancedAccuracy(\aPerformance) - \scoreAccuracy(\aPerformance) - (1 - \scoreAccuracy(\aPerformance))
        }{
            \numClasses \scoreBalancedAccuracy(\aPerformance) - \scoreAccuracy(\aPerformance) + (1 - \scoreAccuracy(\aPerformance))
        } \\
        & = \frac{
            \numClasses \scoreBalancedAccuracy(\aPerformance) -  1
        }{
            \numClasses \scoreBalancedAccuracy(\aPerformance) - 2 \scoreAccuracy(\aPerformance) + 1 
        } \\
        & = \frac{
            J(\aPerformance)
        }{
            J(\aPerformance) + 2 (1- \scoreAccuracy(\aPerformance))
        } \quad \textrm{with} \quad J = \numClasses \, \scoreBalancedAccuracy - 1
        \point
    \end{align*}
\end{proof}

We chose the symbol $J$ for $\numClasses \, \scoreBalancedAccuracy - 1$ because this score can be seen as a ``natural'' extension of Youden's index~\cite{Youden1950Index}, often denoted by $J$, from two-class to multi-class. However, it does not correspond to the extension already proposed in \cite{Nakas2013Generalization}.

\subsubsection{Proof for \cref{thm:tile-two-parts}}

\begin{proof}
    In two-class classification, the ranking scores are given by
    \begin{equation*}
        \rankingScore
        = \frac{ok}{ok+ko}
        \qquad
        \textrm{with}
        \qquad
        \begin{cases}
            ko(\aPerformance) & = \pfp \ifp + \pfn \ifn \\
            ok(\aPerformance) & = \ptn \itn + \ptp \itp
        \end{cases}
    \end{equation*}
    Let us remark that a ranking score $\rankingScore$ corresponds to the performance ordering located on the tile at $(\paramAllA,\paramAllB)$ if and only if
    \begin{equation*}
        \left( \begin{array}{c}
            \itn \\
            \ifp \\
            \ifn \\
            \itp
        \end{array} \right)
        =
        \left( \begin{array}{c}
            k \, (1-a) \, c\\
            k \, (1-b) \, (1-c) \\
            k \, b \, (1-c) \\
            k \, a \, c
        \end{array} \right)
    \end{equation*}
    for some $k>0$ and $c(\randVarImportance)\in(0,1)$. Furthermore, for any non-informative performance $\aPerformance$, we have
    $\ptn = \priorneg \rateneg$,
    $\pfp = \priorneg \ratepos$,
    $\pfn = \priorpos \rateneg$,
    and $\ptp = \priorpos \ratepos$.
    Thus,
    \begin{equation*}
        \begin{cases}
            ko & 
            = \priorneg \ratepos k (1-b) (1-c) 
            + \priorpos (1-\ratepos) k b (1-c)
            = k (1-c) \left( \priorneg \ratepos (1-b) + \priorpos (1-\ratepos) b \right) \\
            ok & 
            = \priorneg (1-\ratepos) k (1-a) c
            + \priorpos \ratepos k a c
            = k c \left( \priorneg (1-\ratepos) (1-a) + \priorpos \ratepos a \right)
        \end{cases}
    \end{equation*}
    and
    \begin{equation*}
        \begin{cases}
            \frac{\partial}{\partial \ratepos} ko & 
            = k (1-c) \left( \priorneg (1-b) - \priorpos b \right) \\
            \frac{\partial}{\partial \ratepos} ok & 
            = - k c \left( \priorneg (1-a) - \priorpos a \right)
        \end{cases}
    \end{equation*}
    The sign of $\frac{\partial}{\partial \ratepos} \rankingScore$ is the same as the sign of
    \begin{align*}
        & (ok+ko) \frac{\partial}{\partial \ratepos} ok 
        - ok \frac{\partial}{\partial \ratepos} (ok+ko) \\
        & = ko \frac{\partial}{\partial \ratepos} ok 
        - ok \frac{\partial}{\partial \ratepos} ko \\
        & = - k^2 c (1-c) \left[
            \left( \priorneg \ratepos (1-b) + \priorpos (1-\ratepos) b \right) 
                \left( \priorneg (1-a) - \priorpos a \right) 
            + \left( \priorneg (1-\ratepos) (1-a) + \priorpos \ratepos a \right) 
                \left( \priorneg (1-b) - \priorpos b \right)
        \right] \\
        & = k^2 c (1-c) \left[
            \priorpos^2  \, a \, b - \priorneg^2 \, (1-a) \, (1-b)
        \right]
    \end{align*}
    Thus,
    \begin{equation*}
        \begin{cases}
            \priorpos^2  \, a \, b < \priorneg^2 \, (1-a) \, (1-b)
            \Leftrightarrow
            \frac{\partial}{\partial \ratepos} \rankingScore < 0 \\
            \priorpos^2  \, a \, b = \priorneg^2 \, (1-a) \, (1-b)
            \Leftrightarrow
            \frac{\partial}{\partial \ratepos} \rankingScore = 0 \\
            \priorpos^2  \, a \, b > \priorneg^2 \, (1-a) \, (1-b)
            \Leftrightarrow
            \frac{\partial}{\partial \ratepos} \rankingScore > 0
        \end{cases}
    \end{equation*}
\end{proof}

\subsubsection{Proof for \cref{def:ourSkillScoreToReplaceIoUAndFOne}}

\begin{proof}
    The midpoint on the right border of the tile is at $(\paramAllA,\paramAllB)=(1,\nicefrac12)$, or in other words where $\ifp=\ifn$ and $\itn=0$. For any class priors $(\priorneg,\priorpos)$, we have $\priorpos^2  \, a \, b \ge \priorneg^2 \, (1-a) \, (1-b)$. \Cref{thm:tile-two-parts} implies that $\aPerformance^*=\performanceOfClassifierAlwaysPredictingClass[\classPos]$ and so that the reference value $\referenceValue=\max_{\aClass\in\{\classNeg,\classPos\}} \rankingScore(\performanceOfClassifierAlwaysPredictingClass)=\rankingScore(\performanceOfClassifierAlwaysPredictingClass[\classPos])$. The ranking scores at this point are given by 
    \begin{equation*}
        \rankingScore
        = \frac{ok}{ok+ko}
        \qquad
        \textrm{with}
        \qquad
        \begin{cases}
            ko(\aPerformance) & = k_0 \, \aPerformance(\{\sampleFP,\sampleFN\}) \\
            ok(\aPerformance) & = k_1 \, \ptp
        \end{cases}
    \end{equation*}
    with $k_0>0$ and $k_1>0$. We have $ko(\performanceOfClassifierAlwaysPredictingClass[\classPos]) = k_0 \, \priorneg$ and $ok(\performanceOfClassifierAlwaysPredictingClass[\classPos]) = k_1 \, \priorpos$. Using \cref{eq:skill-score-value-binary-satisfaction-ok-ko}, we find
    \begin{align*}
        \skillScore(\aPerformance)
        & = \frac{
            ko(\aPerformance^*) ok(\aPerformance) - ok(\aPerformance^*) ko(\aPerformance)
        }{
            ko(\aPerformance^*) ok(\aPerformance) + ok(\aPerformance^*) ko(\aPerformance)
        } \\
        & = \frac{
            ( k_0 \, \priorneg ) ( k_1 \, \ptp ) - ( k_1 \, \priorpos ) ( k_0 \, \aPerformance(\{\sampleFP,\sampleFN\}) )
        }{
            ( k_0 \, \priorneg ) ( k_1 \, \ptp ) + ( k_1 \, \priorpos ) ( k_0 \, \aPerformance(\{\sampleFP,\sampleFN\}) )
        } \\
        & = \frac{
            \priorneg \, \ptp - \priorpos \, \aPerformance(\{\sampleFP,\sampleFN\})
        }{
            \priorneg \, \ptp + \priorpos \,  \aPerformance(\{\sampleFP,\sampleFN\})
        } \\
        & = 2 \frac{
            \priorneg \, \ptp
        }{
            \priorneg \, \ptp + \priorpos \,  \aPerformance(\{\sampleFP,\sampleFN\})
        } - 1 \\
        & = 2 \frac{
            \priorneg \, \ptp
        }{
            \priorpos \, \pfp + \priorpos \, \pfn + \priorneg \, \ptp
        } - 1
    \end{align*}
\end{proof}

\subsubsection{Visualization of the relationship between our skill score $\ourSkillScoreToReplaceCohenAndGilbert$ and Cohen's kappa $\scoreCohenKappa$}

\begin{figure*}
    \centering
    \includegraphics[scale=0.75]{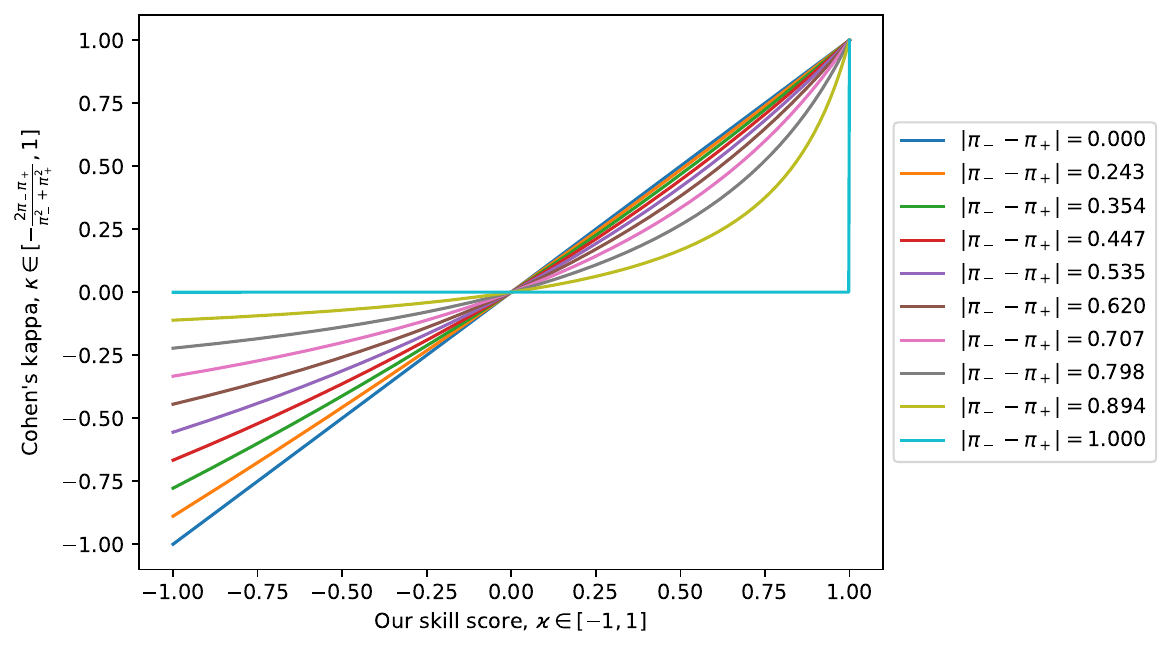}
    \caption{
        The relationship between our skill score $\ourSkillScoreToReplaceCohenAndGilbert$ and Cohen's kappa $\scoreCohenKappa$ with two-class classifications (see \cref{thm:our-kappa-vs-Cohen-kappa}. Note that the range of values achievable with $\scoreCohenKappa$ depends on the priors, while the range of values achievable with our skill score is always the same.
    }
    \label{fig:plot-relationship-our-kappa-Cohen-kappa}
\end{figure*}

See \cref{fig:plot-relationship-our-kappa-Cohen-kappa}.

\subsubsection{Proof for \cref{thm:our-kappa-vs-Cohen-kappa}}

\begin{proof}    
    One the one hand, at two classes, $\ourSkillScoreToReplaceCohenAndGilbert$ becomes
    \begin{align*}
        \ourSkillScoreToReplaceCohenAndGilbert(\aPerformance)
        & = \frac{
            J(\aPerformance)
        }{
            J(\aPerformance) + 2 ( 1 - \scoreAccuracy(\aPerformance) )
        } \\
        & = 2 \frac{
            J(\aPerformance) + ( 1 - \scoreAccuracy(\aPerformance) )
        }{
            J(\aPerformance) + 2 ( 1 - \scoreAccuracy(\aPerformance) )
        } - 1 \\
        & = 2 \frac{
            ( \scoreTNR(\aPerformance) + \scoreTPR(\aPerformance) - 1 ) + ( 1 - \scoreAccuracy(\aPerformance) )
        }{
             ( \scoreTNR(\aPerformance) + \scoreTPR(\aPerformance) - 1 ) + 2 ( 1 - \scoreAccuracy(\aPerformance) )
        } - 1 \\
        & = 2 \frac{
            \scoreTNR(\aPerformance) + \scoreTPR(\aPerformance) - \scoreAccuracy(\aPerformance)
        }{
             \scoreTNR(\aPerformance) + \scoreTPR(\aPerformance) + 1 - 2 \scoreAccuracy(\aPerformance)
        } - 1 \\
        & = 2 \frac{
            \frac{\ptn}{\priorneg} + \frac{\ptp}{\priorpos} - (\ptn+\ptp)
        }{
             \frac{\ptn}{\priorneg} + \frac{\ptp}{\priorpos} + (\ptn+\pfp+\pfn+\ptp) - 2 (\ptn+\ptp)
        } - 1 \\
        & = 2 \frac{
            \frac{\ptn}{\priorneg} + \frac{\ptp}{\priorpos} - (\ptn+\ptp)
        }{
             \frac{\ptn}{\priorneg} + \frac{\ptp}{\priorpos} + (\ptn+\pfp+\pfn+\ptp) - 2 (\ptn+\ptp)
        } - 1 \\
        & = 2 \frac{
            (\frac{1}{\priorneg}-1) \ptn 
            + (\frac{1}{\priorpos}-1) \ptp 
        }{
            (\frac{1}{\priorneg}-1) \ptn 
            + \pfp 
            + \pfn 
            + (\frac{1}{\priorpos}-1) \ptp
        } - 1 \\
        & = 2 \frac{
            \frac{\priorpos}{\priorneg} \ptn 
            + \frac{\priorneg}{\priorpos} \ptp 
        }{
            \frac{\priorpos}{\priorneg} \ptn 
            + \pfp 
            + \pfn + \frac{\priorneg}{\priorpos} \ptp
        } - 1 \\
        & = 2 \frac{
            \priorpos^2 \ptn 
            + \priorneg^2 \ptp 
        }{
            \priorpos^2 \ptn 
            + \priorneg \priorpos \pfp 
            + \priorneg \priorpos \pfn 
            + \priorneg^2 \ptp
        } - 1 \\
    \end{align*}
    
    On the other hand, it is known (see supplementary material of~\cite{Pierard2024TheTile-arxiv}) that, at two classes, $(\priorneg^2+\priorpos^2)\scoreCohenKappa+2\priorneg\priorpos=\rankingScore$ with 
    $\itn=\frac{\priorpos^2}{\priorneg^2+\priorpos^2}$, 
    $\ifp=\frac{1}{2}$, 
    $\ifn=\frac{1}{2}$, 
    and $\itp=\frac{\priorneg^2}{\priorneg^2+\priorpos^2}$. Thus,
    \begin{align*}
        \scoreCohenKappa(\aPerformance) 
        & = \frac{1}{\priorneg^2+\priorpos^2} \rankingScore - \frac{2\priorneg\priorpos}{\priorneg^2+\priorpos^2} \\
        & = \frac{1}{\priorneg^2+\priorpos^2} \frac{
            \frac{\priorpos^2}{\priorneg^2+\priorpos^2} \ptn 
            + \frac{\priorneg^2}{\priorneg^2+\priorpos^2} \ptp
        }{
            \frac{\priorpos^2}{\priorneg^2+\priorpos^2} \ptn 
            + \frac{1}{2} \pfp
            + \frac{1}{2} \pfn
            + \frac{\priorneg^2}{\priorneg^2+\priorpos^2} \ptp
        } - \frac{2\priorneg\priorpos}{\priorneg^2+\priorpos^2} \\
        & = \frac{1}{\priorneg^2+\priorpos^2} \frac{
            \priorpos^2 \ptn 
            + \priorneg^2 \ptp
        }{
            \priorpos^2 \ptn 
            + \frac{\priorneg^2+\priorpos^2}{2} \pfp
            + \frac{\priorneg^2+\priorpos^2}{2} \pfn
            + \priorneg^2 \ptp
        } - \frac{2\priorneg\priorpos}{\priorneg^2+\priorpos^2}
    \end{align*}
    
    Let us pose
    \begin{equation*}
        \zeta = \frac{
            \pfp + \pfn
        }{
            \priorpos^2 \ptn + \priorneg^2 \ptp
        }
        \point
    \end{equation*}
    
    We have
    \begin{equation*}
        \ourSkillScoreToReplaceCohenAndGilbert(\aPerformance)
        = 2 \frac{
            1
        }{
            1 + \priorneg \priorpos \zeta
        } - 1
    \end{equation*}
    and
    \begin{equation*}
        \scoreCohenKappa(\aPerformance) 
        = \frac{1}{\priorneg^2+\priorpos^2} \frac{
            1
        }{
            1 + \frac{\priorneg^2+\priorpos^2}{2} \zeta
        } - \frac{2\priorneg\priorpos}{\priorneg^2+\priorpos^2}
    \end{equation*}
    After a few algebraic manipulations, we finally obtain
    \begin{equation*}
        \scoreCohenKappa = \frac{
            (\eta-1) \, \ourSkillScoreToReplaceCohenAndGilbert
        }{
            \eta \, \ourSkillScoreToReplaceCohenAndGilbert - 1
        }
        \Leftrightarrow
        \ourSkillScoreToReplaceCohenAndGilbert = \frac{
            \scoreCohenKappa
        }{
            \eta \, \scoreCohenKappa + (1-\eta)
        }
        \point
    \end{equation*}
\end{proof}

\subsubsection{The skill scores on the curve where all non-informative performances corresponding to some given priors are put on an equal footing}

\begin{lemma}
    \label{lemma:parametric-equation}
    In two-class classification, the curve on the tile where the scores put all non-informative performances corresponding to some given priors on an equal footing has the parametric equation
    \begin{equation}
        \begin{cases}
            \paramAllA = \frac{
                \lambda \priorneg
            }{
                (1-\lambda) \priorpos + \lambda \priorneg
            } \\
            \paramAllB = \frac{
                (1-\lambda) \priorneg
            }{
                \lambda \priorpos + (1-\lambda) \priorneg
            }
        \end{cases}
        \qquad
        \textrm{with}
        \qquad
        \lambda\in[0,1]
        \point
    \end{equation}
\end{lemma}
\begin{proof}
    It is trivial to show that $\priorpos^2 \, \paramAllA \, \paramAllB = \priorneg^2 \, (1-\paramAllA) \, (1-\paramAllB)$.
\end{proof}
\begin{example}
    \begin{itemize}
        \item With $\lambda=0$, we obtain the performance ordering induced by the negative predictive value $\scoreNPV$ and its standardized variant $\scoreSNPV$~\cite{Heston2011Standardizing}.
        \item With $\lambda=\nicefrac12$, we obtain the performance ordering induced by the balanced accuracy $\scoreBalancedAccuracy$.
        \item With $\lambda=\priorneg$, we obtain the performance ordering induced by $\scoreCohenKappa$.
        \item With $\lambda=1$, we obtain the performance ordering induced by the positive predictive value $\scorePPV$ and its standardized variant $\scoreSPPV$~\cite{Heston2011Standardizing}.
    \end{itemize}
\end{example}
\begin{lemma}
    \label{lemma:skill-scores-on-curve}
    In two-class classification, the skill scores on the curve where all non-informative performances corresponding to given priors are put on an equal footing are given by
    \begin{equation}
        \skillScore = 2 \rankingScore - 1
        \qquad
        \textrm{with}
        \qquad
        \left(\begin{array}{c}
            \itn \\
            \ifp \\
            \ifn \\
            \itp \\
        \end{array}\right)
        = \lambda \left(\begin{array}{c}
            0 \\
            \priorpos \\
            0 \\
            \priorneg \\
        \end{array}\right)
        + (1-\lambda) \left(\begin{array}{c}
            \priorpos \\
            0 \\
            \priorneg \\
            0 \\
        \end{array}\right)
        \point
    \end{equation}
\end{lemma}
\begin{proof}
    With the given importances, it is trivial to show that the values of $\paramAllA=\frac{\itp}{\itn+\itp}$ and $\paramAllB=\frac{\ifn}{\ifp+\ifn}$ correspond to those given in \cref{lemma:parametric-equation}. Thus, $\rankingScore$ considers that all non-informative performances corresponding to the priors $(\priorneg,\priorpos)$ are equivalent.

    Consider the performance of the classifier predicting always the negative class. We have 
    $\performanceOfClassifierAlwaysPredictingClass[\classNeg](\eventTN)=\priorneg$, 
    $\performanceOfClassifierAlwaysPredictingClass[\classNeg](\eventFP)=0$, 
    $\performanceOfClassifierAlwaysPredictingClass[\classNeg](\eventFN)=\priorpos$, 
    and $\performanceOfClassifierAlwaysPredictingClass[\classNeg](\eventTP)=0$. 
    Thus,
    \begin{align*}
        \rankingScore(\performanceOfClassifierAlwaysPredictingClass[\classNeg])
        & = \frac{
            (1-\lambda) \priorpos \performanceOfClassifierAlwaysPredictingClass[\classNeg](\eventTN)
            + \lambda \priorneg \performanceOfClassifierAlwaysPredictingClass[\classNeg](\eventTP)
        }{
            (1-\lambda) \priorpos \performanceOfClassifierAlwaysPredictingClass[\classNeg](\eventTN)
            + \lambda \priorpos \performanceOfClassifierAlwaysPredictingClass[\classNeg](\eventFP)
            + (1-\lambda) \priorneg \performanceOfClassifierAlwaysPredictingClass[\classNeg](\eventFN)
            + \lambda \priorneg \performanceOfClassifierAlwaysPredictingClass[\classNeg](\eventTP)
        } \\
        & = \frac{
            (1-\lambda) \priorpos \priorneg
            + \lambda \priorneg 0
        }{
            (1-\lambda) \priorpos \priorneg
            + \lambda \priorpos 0
            + (1-\lambda) \priorneg \priorpos
            + \lambda \priorneg 0
        } \\
        & = \frac12
        \point
    \end{align*}

    Consider the performance of the classifier predicting always the positive class. We have 
    $\performanceOfClassifierAlwaysPredictingClass[\classPos](\eventTN)=0$, 
    $\performanceOfClassifierAlwaysPredictingClass[\classPos](\eventFP)=\priorneg$, 
    $\performanceOfClassifierAlwaysPredictingClass[\classPos](\eventFN)=0$, 
    and $\performanceOfClassifierAlwaysPredictingClass[\classPos](\eventTP)=\priorpos$. 
    Thus,
    \begin{align*}
        \rankingScore(\performanceOfClassifierAlwaysPredictingClass[\classPos])
        & = \frac{
            (1-\lambda) \priorpos \performanceOfClassifierAlwaysPredictingClass[\classPos](\eventTN)
            + \lambda \priorneg \performanceOfClassifierAlwaysPredictingClass[\classPos](\eventTP)
        }{
            (1-\lambda) \priorpos \performanceOfClassifierAlwaysPredictingClass[\classPos](\eventTN)
            + \lambda \priorpos \performanceOfClassifierAlwaysPredictingClass[\classPos](\eventFP)
            + (1-\lambda) \priorneg \performanceOfClassifierAlwaysPredictingClass[\classPos](\eventFN)
            + \lambda \priorneg \performanceOfClassifierAlwaysPredictingClass[\classPos](\eventTP)
        } \\
        & = \frac{
            (1-\lambda) \priorpos 0
            + \lambda \priorneg \priorpos
        }{
            (1-\lambda) \priorpos 0
            + \lambda \priorpos \priorneg
            + (1-\lambda) \priorneg 0
            + \lambda \priorneg \priorpos
        } \\
        & = \frac12
        \point
    \end{align*}

    So, $\referenceValue = \max(
        \rankingScore(\performanceOfClassifierAlwaysPredictingClass[\classNeg]),
        \rankingScore(\performanceOfClassifierAlwaysPredictingClass[\classPos])
    ) = \frac12$ and $\skillScore = 2 \rankingScore - 1$.

    The attentive reader will have noticed a subtlety in the specific case of the upper-left and lower-right corners of the tile. We will discuss only the latter here, since the former is symmetrical. On both sides of the curve, the reference value is continuous. If we approach the lower-right corner from the region above the curve, the reference value is well-defined. However, if we approach it from the region below the curve, the reference value appears to be undefined (the expression given above for $\rankingScore(\performanceOfClassifierAlwaysPredictingClass[\classNeg])$ is indeterminate when $\lambda=1$). There are two equivalent ways to address this problem. 
    \begin{itemize}
        \item Since, everywhere else on the curve, the values taken by the classifiers always predicting the same class are equal, we can consider the reference value at the lower-right corner to be the reference value on the well-defined side, \ie, $\nicefrac12$.
        \item The other way to proceed is to approach the lower-right corner while remaining on the curve. In fact, the limit of $\rankingScore(\performanceOfClassifierAlwaysPredictingClass[\classNeg])$ as $\lambda\rightarrow1$ is also $\nicefrac12$.
    \end{itemize}
    Thus, the result $\skillScore = 2 \rankingScore - 1$ also holds for the upper-left ($\lambda=0$) and lower-right ($\lambda=1$) corners of the tile.
\end{proof}

\subsubsection{Proof for \cref{thm:standardized-predictive-values-reinterpreted}}

\begin{proof}
    From \cref{lemma:skill-scores-on-curve}, we have
    \begin{equation*}
        \skillScore(\aPerformance)
        = 2 \frac{
            (1-\lambda) \priorpos \ptn
            + \lambda \priorneg \ptp
        }{
            (1-\lambda) \priorpos \ptn
            + \lambda \priorpos \pfp
            + (1-\lambda) \priorneg \pfn
            + \lambda \priorneg \ptp
        } - 1
        \point
    \end{equation*}

    For the new interpretation of the standardized negative predictive value~\cite{Heston2011Standardizing}, consider $\lambda=0$:
    \begin{align*}
        \skillScore(\aPerformance)
        & = 2 \frac{
            \priorpos \ptn
        }{
            \priorpos \ptn + \priorneg \pfn
        } - 1 \\
        & = 2 \frac{
            \scoreTNR(\aPerformance)
        }{
            \scoreTNR(\aPerformance) + \scoreFNR(\aPerformance)
        } - 1 \\
        & = 2 \scoreSNPV(\aPerformance) - 1
        \point
    \end{align*}
    Thus, $\scoreSNPV=\frac{\skillScore+1}{2}$ with any $\randVarImportance$ such that $\lambda=0$, \ie, $\paramAllA(\randVarImportance)=0$ and $\paramAllB(\randVarImportance)=1$.

    For the new interpretation of the standardized positive predictive value~\cite{Heston2011Standardizing}, consider $\lambda=1$:
    \begin{align*}
        \skillScore(\aPerformance)
        & = 2 \frac{
            \priorneg \ptp
        }{
            \priorpos \pfp + \priorneg \ptp
        } - 1 \\
        & = 2 \frac{
            \scoreTPR(\aPerformance)
        }{
            \scoreFPR(\aPerformance) + \scoreTPR(\aPerformance)
        } - 1 \\
        & = 2 \scoreSPPV(\aPerformance) - 1
        \point
    \end{align*}
    Thus, $\scoreSPPV=\frac{\skillScore+1}{2}$ with any $\randVarImportance$ such that $\lambda=1$, \ie, $\paramAllA(\randVarImportance)=1$ and $\paramAllB(\randVarImportance)=0$.
    
\end{proof}

\subsection{Supplementary Material About \cref{sec:experiments}}

\subsubsection{Supplementary experiment in multiclass: correlations between $\scoreAccuracy$, $\scoreCohenKappa$, and $\ourSkillScoreToReplaceCohenAndGilbert$}

\begin{figure*}
    \centering
    \subfloat[Correlations between our skill score $\ourSkillScoreToReplaceCohenAndGilbert$ and our skill score $\ourSkillScoreToReplaceAccuracy$ correcting the accuracy.]{
        \includegraphics[scale=0.58]{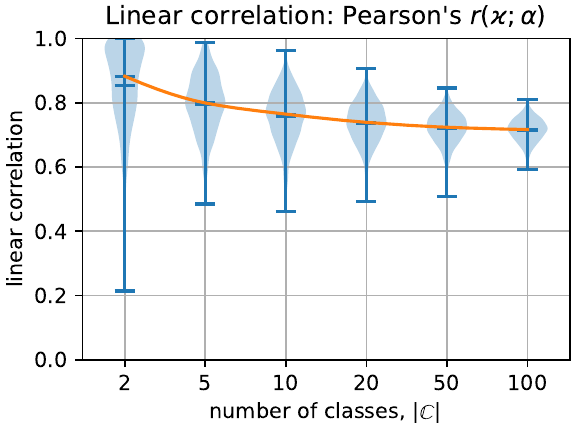}
        \includegraphics[scale=0.58]{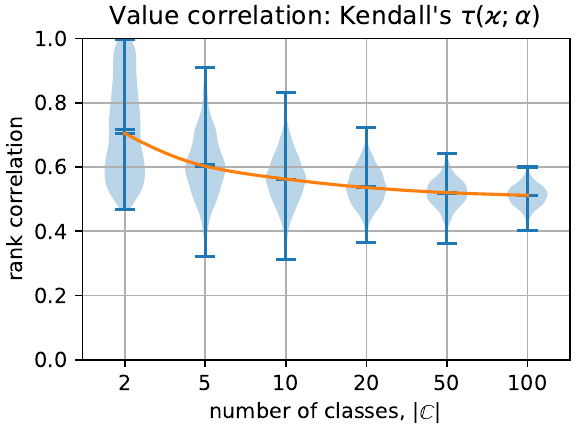}
        \includegraphics[scale=0.58]{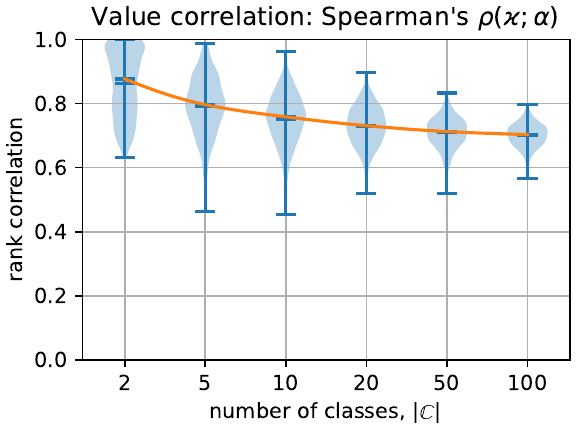}
    }
    
    \subfloat[Correlations between our skill score $\ourSkillScoreToReplaceAccuracy$ correcting the accuracy and Cohen's kappa $\scoreCohenKappa$.]{
        \includegraphics[scale=0.58]{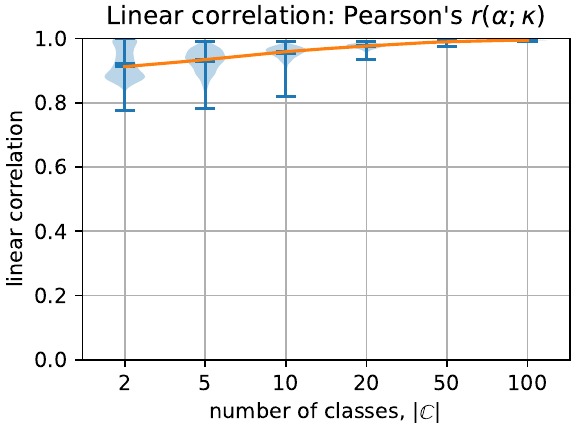}
        \includegraphics[scale=0.58]{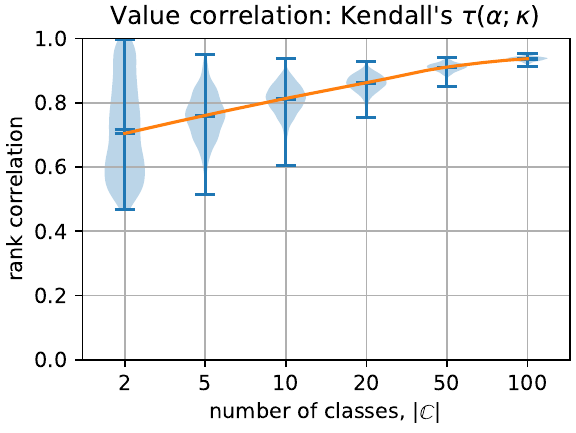}
        \includegraphics[scale=0.58]{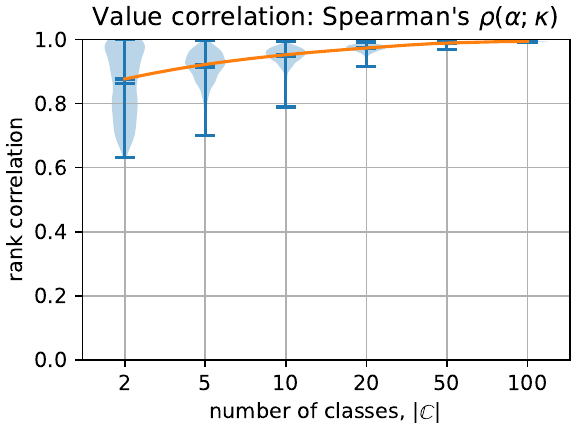}
    }
    
    \subfloat[Correlations between our skill score $\ourSkillScoreToReplaceCohenAndGilbert$ and Cohen's kappa $\scoreCohenKappa$. Note that, for $\numClasses=2$, $\ourSkillScoreToReplaceCohenAndGilbert$ and $\scoreCohenKappa$ induce the same performance ordering at fixed priors. So, all rank correlations computed are equal to one. This is why two violin plots are degenerated.]{
        \includegraphics[scale=0.58]{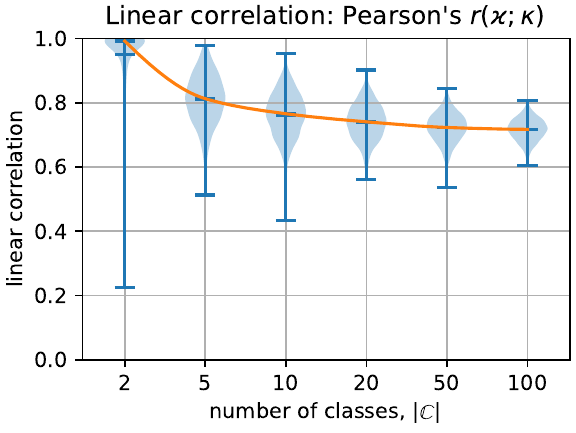}
        \includegraphics[scale=0.58]{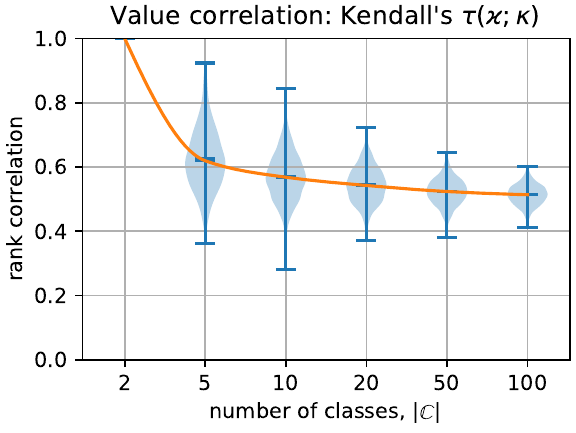}
        \includegraphics[scale=0.58]{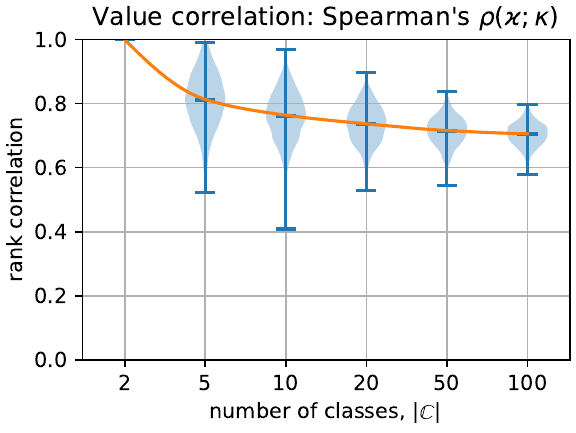}
    }
    \caption{
        Empirical correlations (Person's $r$, Kendall's $\tau$, and Spearman's $\rho$) between our skill score $\ourSkillScoreToReplaceCohenAndGilbert$, our skill score correcting the accuracy $\ourSkillScoreToReplaceAccuracy$, and Cohen's kappa $\scoreCohenKappa$, depending on the number of classes. Each violin plot shows the empirical distribution of correlation values, for $1000$ tests. In each test, the priors have been drawn at random following a uniform distribution in the simplex $\Delta^{\numClasses-1}$, then $1000$ confusion matrices have been drawn at random following a uniform distribution in the part of the simplex $\Delta^{\numClasses^2-1}$ corresponding to the previously chosen priors, and finally both scores have been applied to these performances and the correlations have been computed from the two vectors of $1000$ values. The curve shows the pchip-interpolated median correlation with respect to the number of classes. 
    }
    \label{fig:correlations-between-varkappa-alpha-kappa}
\end{figure*}

We have depicted, for various amounts of classes, the relationship between $\ourSkillScoreToReplaceCohenAndGilbert$, $\ourSkillScoreToReplaceAccuracy$, and Cohen's kappa $\scoreCohenKappa$ at \cref{fig:correlations-between-varkappa-alpha-kappa}.

No matter how many classes there are, our skill scores $\ourSkillScoreToReplaceCohenAndGilbert$ and $\ourSkillScoreToReplaceAccuracy$ correspond to different application-specific preferences. This is why we observe that the correlations between them are never close to $1$. We can also see that these scores are drifting apart (the correlations decrease) when the number of classes increases.

We observe that Cohen's kappa $\scoreCohenKappa$ is perfectly correlated with $\ourSkillScoreToReplaceCohenAndGilbert$ when $\numClasses=2$ and that is seems to become better and better correlated with $\ourSkillScoreToReplaceAccuracy$ when $\numClasses\rightarrow\infty$. In other words, when the number of classes increases, $\scoreCohenKappa$ moves away from $\ourSkillScoreToReplaceCohenAndGilbert$ towards $\ourSkillScoreToReplaceAccuracy$.

However, we know that between the two extreme cases, the performance ordering induced $\scoreCohenKappa$ does not satisfy the axioms of \cite{Pierard2025Foundations} and thus that the corresponding application-specific preferences are undefined. So, Cohen's $\scoreCohenKappa$ does not interpolate the preferences between those of $\ourSkillScoreToReplaceCohenAndGilbert$ and $\ourSkillScoreToReplaceAccuracy$.

\subsubsection{Supplementary experiment with illegal waste detection methods}

\begin{figure*}
    \centering
    \includegraphics[scale=0.46]{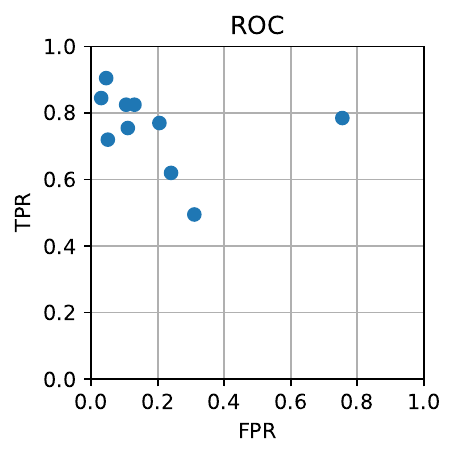}
    \includegraphics[scale=0.46]{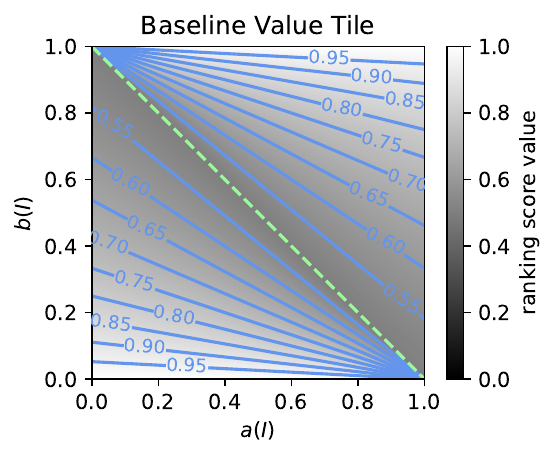}
    \includegraphics[scale=0.46]{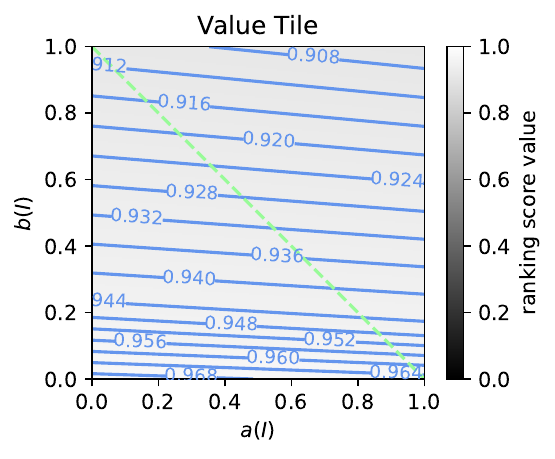}
    \includegraphics[scale=0.46]{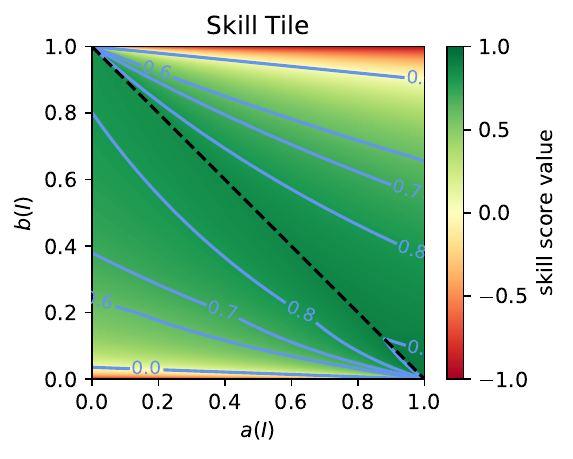}
    \caption{
        Tile-based analysis of the skill of the $10$ methods of the IWDD 2026 challenge~\cite{Bouwmans2026Illegal}, for the evaluation on the learning set (to be compared with the evaluation on the test set, see \cref{fig:example-IWDD-eval-on-TS}). From left to right: 
        (a) the $10$ performances shown in the ROC space;
        (b) the \emph{baseline tile} shows the largest value of $\rankingScore$ (with $\itn + \itp  = \ifp + \ifn$) achievable by a non-informative classifier (\ie, the reference value $\referenceValue$);
        (c) the \emph{(state-of-the-art) value tile} shows the largest value of $\rankingScore$ (also with $\itn + \itp  = \ifp + \ifn$) achieved by the participants;
        (d) the \emph{skill tile}.
        Note that the learning set of IWDD 2026 contains the same amount of negative and positive test cases. Thus, $\priorneg=\priorpos$ and the curve where all non-informative classifiers are put on an equal footing becomes a line. In this very particular case, $\ourSkillScoreToReplaceAccuracy=\ourSkillScoreToReplaceBalancedAccuracy=\ourSkillScoreToReplaceCohenAndGilbert$ is read at the center of the skill tile.
    }
    \label{fig:example-IWDD-eval-on-LS}
\end{figure*}

Two sets of $10$ performances have been reported in \citet{Bouwmans2026Illegal} regarding the results of the Illegal Waste Dumping Detection (IWDD) challenge 2026. The authors reported the performances measured on the learning set (LS) and on the test set (TS) to highlight the discrepancy between the two (overfitting).
Both LS and TS are balanced ($\priorneg=\priorpos$).
We have already examined the TS case in \cref{fig:example-IWDD-eval-on-TS}. As a supplementary result, we examine the LS case in \cref{fig:example-IWDD-eval-on-LS}.

\subsubsection{Supplementary experiment with semantic segmentation models}

\begin{figure*}
    \centering
    \includegraphics[scale=0.46]{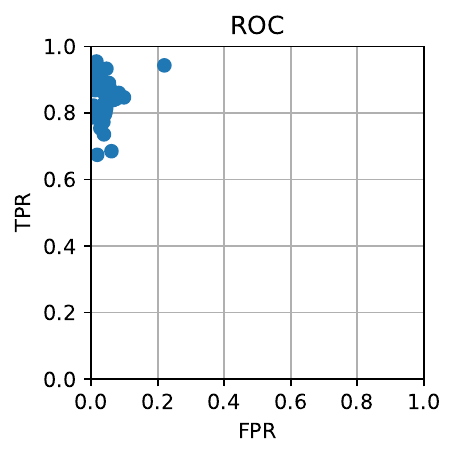}
    \includegraphics[scale=0.46]{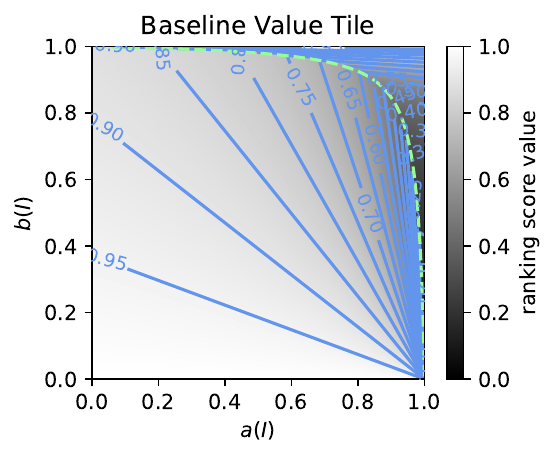}
    \includegraphics[scale=0.46]{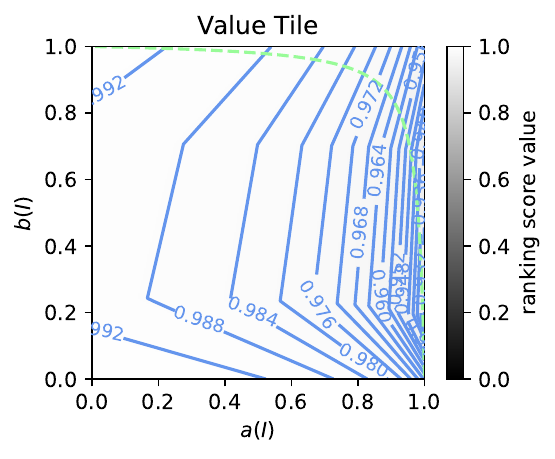}
    \includegraphics[scale=0.46]{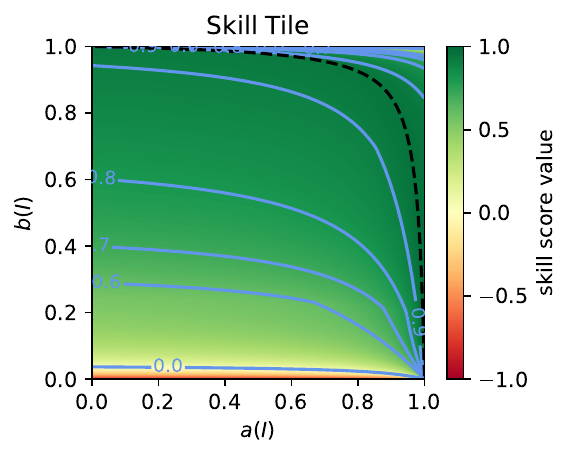}
    \caption{
        Tile-based analysis of the skill for the performances given in \citet{Halin2024AHitchhikers-arxiv} for $74$ semantic segmentation models from \emph{MMSegmentation}~\citep{Mmsegmentation2020}. From left to right: 
        (a) the performances shown in the ROC space;
        (b) the \emph{baseline tile} shows the largest value of $\rankingScore$ (with $\itn + \itp  = \ifp + \ifn$) achievable by a non-informative classifier (\ie, the reference value $\referenceValue$);
        (c) the \emph{(state-of-the-art) value tile} shows the largest value of $\rankingScore$ (also with $\itn + \itp  = \ifp + \ifn$) achieved by the participants;
        (d) the \emph{skill tile}.
    }
    \label{fig:example-MMsegmentation-Halin}
\end{figure*}

\Cref{fig:example-MMsegmentation-Halin} presents the results for the performances reported by \citet{Halin2024AHitchhikers-arxiv} for $74$ semantic segmentation models from \emph{MMSegmentation}~\citep{Mmsegmentation2020}, evaluated on BDD100K~\citep{Yu2020BDD100K} after grouping the semantic labels into two classes (that grouping was done to account for differences between the training and testing classes). The priors are $\priorpos \simeq 0.124$.

\subsubsection{Supplementary experiment with background subtraction methods}

\begin{figure*}
    \centering
    \includegraphics[scale=0.46]{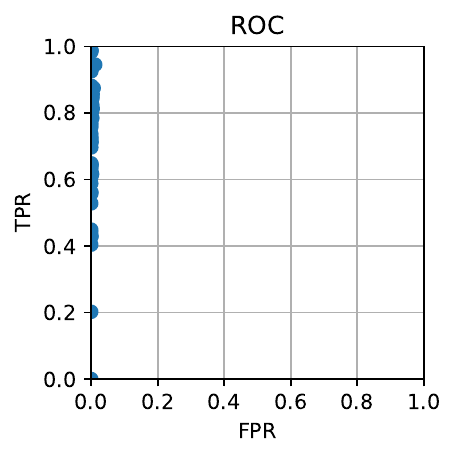}
    \includegraphics[scale=0.46]{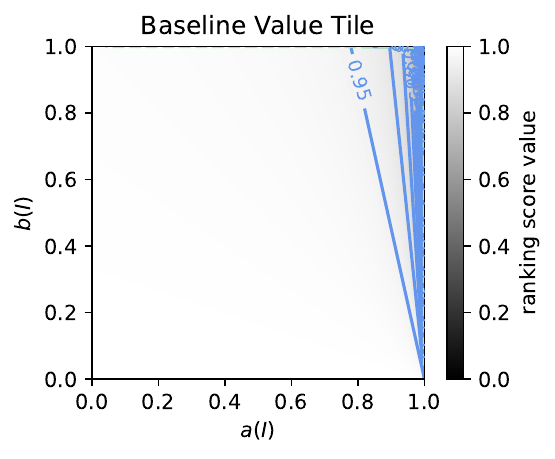}
    \includegraphics[scale=0.46]{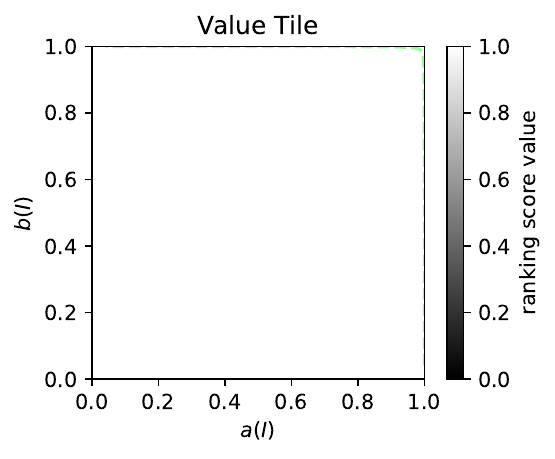}
    \includegraphics[scale=0.46]{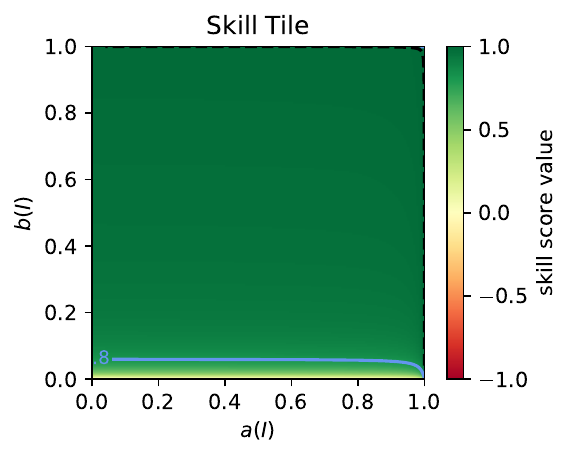}
    \caption{
        Tile-based analysis of the skill for $57$ background subtraction methods reported on \href{https://changedetection.net}{changedetection.net} (CDnet 2014~\citep{Wang2014CDnet}) for the \emph{blizzard} video.
        From left to right: 
        (a) the performances shown in the ROC space;
        (b) the \emph{baseline tile} shows the largest value of $\rankingScore$ (with $\itn + \itp  = \ifp + \ifn$) achievable by a non-informative classifier (\ie, the reference value $\referenceValue$);
        (c) the \emph{(state-of-the-art) value tile} shows the largest value of $\rankingScore$ (also with $\itn + \itp  = \ifp + \ifn$) achieved by the participants;
        (d) the \emph{skill tile}.
    }
    \label{fig:example-CDnet-blizzard}
\end{figure*}

\Cref{fig:example-CDnet-blizzard} presents the results for the performances provided at \url{https://changedetection.net} for $57$ background subtraction methods\footnote{
    These methods aim at classifying pixels as background (considered as the negative class, $\classNeg$) or foreground (considered as the positive class, $\classPos$). For more information about background subtraction, see \citet{Bouwmans2019Deep,Bouwmans2019VisualHuman,Bouwmans2019VisualNatural}.
} evaluated on the video ``blizzard'' \citep{Goyette2012Changedetection,Wang2014CDnet}. The priors are $\priorpos \simeq 0.012$. As there is no split between a learning set and a test set in CDnet, we cannot rule out the possibility that certain methods are overfitted, particularly those based on deep learning. That put aside, the reported performance seems very good (\ie, close to the upper-left corner of the ROC curve) for certain methods. It is therefore not surprising to observe that the largest skill achieved by the background subtraction community is high across a very large portion of the tile or, in other words, for a wide variety of application-specific preferences\footnote{
    This conclusion could be different for other videos. If we wanted to get a big-picture view, we could use the theoretical tools presented in this paper in conjunction with the \emph{summarization} technique~\cite{Pierard2020Summarizing,Pierard2025Multidomain-arxiv}.
}.

\stopcontents[mytoc]

\clearpage

\end{document}